\documentclass[aps,prb,twocolumn,superscriptaddress,10pt,floatfix]{revtex4-2}
\makeatletter
\def\switch@array{}
\makeatother
\usepackage{preprint}
\usepackage{longtable}
\usepackage{float}
\usepackage{paper_common}
\usepackage{dsfont}
\usepackage{orcidlink}
\usepackage{capt-of}
\usepackage{fontawesome5}

\newcommand{\co}{\ce{CO2}}
\newcommand{\water}{\ce{H2O}}
\begin{document}

% Preserve main- / si- cross-reference prefixes in a single compiled document
% without modifying sections/*.tex or si/*.tex.
\makeatletter
\let\fullorig@label@noarg\label@noarg
\newcommand{\setmainlabels}{%
  \def\label@noarg##1{%
    \fullorig@label@noarg{main-##1}%
    \ifnum\pdfstrcmp{##1}{sec:results}=0\else
      \fullorig@label@noarg{##1}%
    \fi
  }%
}
\newcommand{\setsilabels}{%
  \def\label@noarg##1{%
    \fullorig@label@noarg{si-##1}%
    \fullorig@label@noarg{##1}%
  }%
}
\makeatother
\setmainlabels

\title{Aligning scientific language-model agents at methodological decision points}
\author{Matthew Cox}
\affiliation{Department of Chemical Engineering,\\ Massachusetts Institute of Technology, Cambridge, MA 02139, USA}
\author{Bowen Deng}
\affiliation{Department of Materials Science and Engineering, Massachusetts Institute of Technology, Cambridge, MA 02139, USA}
\author{Bohan Li}
\affiliation{Department of Materials Science and Engineering, Massachusetts Institute of Technology, Cambridge, MA 02139, USA}
\author{Abhirup Patra}
\affiliation{Shell International Exploration \& Production Inc., 200 N Dairy Ashford Rd, Houston, TX 77079, USA}
\author{Anirban Chandra}
\affiliation{Shell Information Technology International Inc., 3333 Highway 6 South, Houston, TX 77082, USA}
\author{Detlef Hohl}
\affiliation{Shell Information Technology International Inc., 3333 Highway 6 South, Houston, TX 77082, USA}
\author{Ju Li}
\affiliation{Department of Materials Science and Engineering, Massachusetts Institute of Technology, Cambridge, MA 02139, USA}
\author{Rafael Gómez-Bombarelli}
\affiliation{Department of Materials Science and Engineering, Massachusetts Institute of Technology, Cambridge, MA 02139, USA}
\author{Connor W. Coley}
\affiliation{Department of Chemical Engineering,\\ Massachusetts Institute of Technology, Cambridge, MA 02139, USA}
\affiliation{Department of Electrical Engineering and Computer Science, Massachusetts Institute of Technology, Cambridge, MA 02139, USA}

\date{\today}

\begin{abstract}
Scientific agents built from large language models (LLMs) can run a workflow without error and report a plausible result even when the method they chose is not the one scientific best practice calls for, resulting in grossly incorrect reported values and scientific misinterpretations by the agent. We show that this misalignment grows with realistic use. In particular, superficially valid but scientifically ill-suited approaches can overshadow the appropriate methodological choice, even when it is directly available for selection.  We correct this in the weights of the LLM using supervision focused at the particular points at which the LLMs deviate from scientific best practices; here, scientific best practices take the form of field-specific, deterministic, executable checks mined from the literature. Our approach to scientific alignment greatly improves correct method selection under long context, outperforming standard rejection sampling finetuning under an identical number of training trajectories and gradient steps. Ultimately, these results show that intervening at methodological decision points with supervision derived from the literature offers a direct path for moving LLM agents beyond the illusion of competence and toward trustworthy scientific practice.

\medskip
{\centering
\faGlobe\ \textbf{Project page:} \href{https://mcox3406.github.io/sci-align}{\texttt{mcox3406.github.io/sci-align}}\\
\faGithub\ \textbf{Code:} \href{https://github.com/mcox3406/sci-align}{\texttt{github.com/mcox3406/sci-align}}\par}
\end{abstract}

\maketitle

%% ============================================================================
%% Main
%% ============================================================================

\onecolumngrid
 \begin{figure*}[htbp] 
  \centering
  \includegraphics[width=\textwidth]{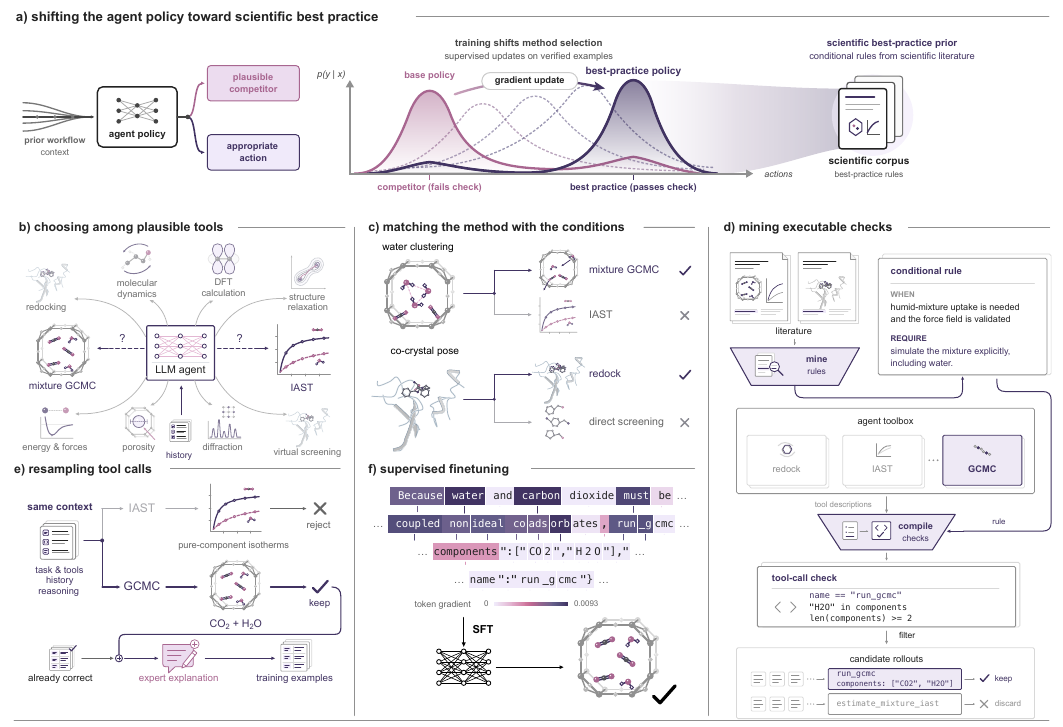}
  \caption{\textbf{Alignment of LLM agents with scientific best practices at methodological decision points.} \textbf{(a)}~Conceptual illustration: supervised updates on examples that follow scientific best practices move the policy probability toward the action appropriate to the task conditions. \textbf{(b)}~An agent selects among a set of tools to perform an action. Many of these tools are similar in nature (the two highlighted arrows), and the agent fails to choose the appropriate tool at a particular decision point throughout a scientific workflow. \textbf{(c)}~Task conditions determine the appropriate action and therefore tool to select at important decision points of a scientific workflow. \textbf{(d)}~Literature provides conditional rules in line with scientific best practices, and we mine the literature for these rules in a scalable fashion. \textbf{(e)}~Branch resampling and subsequent filtering with the mined rules produces a set of accepted trajectories. \textbf{(f)}~Finetuning on retained examples; colors and stems display the output-logit gradient norms.}
  \label{fig:overview}
\end{figure*}
\twocolumngrid

Large language models (LLMs) can be combined with scientific tools inside of a harness to create \textit{scientific agents}. For example, one might create a set of tools (i.e., scripts and files) to set up and run density functional theory (DFT) and grand canonical Monte Carlo (GCMC) calculations, put them into a coding harness, and use a frontier LLM to drive a workflow beginning with the prompt, ``Can you find the best zeolite for carbon capture?'' Indeed, this sort of autonomous approach to running scientific workflows is becoming increasingly common as frontier LLMs continue to improve their overall reasoning capabilities. These reasoning capabilities are especially pronounced in domains such as coding, tool calling, and instruction following, for which the LLMs are extensively post-trained to excel at, typically via reinforcement learning (RL) from human feedback or with verifiable rewards~\cite{ouyang2022instructgpt,lambert2024tulu3,guo2025deepseekr1,yang2025qwen3}. As a result of these abilities, when prompted with the carbon capture query above, the agent has no \textit{ostensible} difficulty writing code, calling tools, and returning a candidate material in response to the user's query. However, for such a question, the answer is not trivially verifiable by computational means; instead, the user should only trust the agent's answer insofar as the process the agent used to arrive at the answer can be trusted. Ideally, the agent would adhere to \textit{scientific best practices} throughout its entire reasoning process.

Evaluating and enforcing such methodological rigor is a major challenge for scientific LLM agent development. While recent benchmarks have begun to look beyond final answers---checking whether agents faithfully reproduce published workflows~\cite{siegel2024corebench, starace2025paperbench, hong2026agentactionbench}, make sound analytical choices~\cite{gu2024blade, chen2025scienceagentbench}, and ground hypothesis revision in evidence~\cite{riosgarcia2026corral}---most evaluations still focus on whether a calculation runs to completion or replicates a known result. Similarly, emerging training paradigms have used rubric-based replication rewards~\cite{falck2026faraday} and human commit histories~\cite{gong2026researchtrails} to guide overall research trajectories. However, autonomous physical simulations give rise to more localized vulnerability. At key methodological decision points, an agent's toolbox often contains multiple related methods that return plausible numbers, but only one is physically valid under the stated conditions. This fact is familiar to subject matter experts, who know that subtle differences in physical conditions dictate both which computational tool to reach for and how the calculation must be set up.

One can supply scientific best practices to the agent in many different ways. One such method, developed initially by Anthropic for the Claude Code harness, is building libraries of ``skill files,'' which are external markdown files that are dynamically loaded into the agent's context window as needed (based on a short description of the skill at the beginning of the file) \cite{atomisticskills,tooluniverse,molclaw}. Another method involves building domain-specific agent scaffolding using frameworks like LangGraph to enable agents to carry out a specific set of computational workflows ~\cite{boiko2023coscientist,bran2024chemcrow,campbell2025mdcrow,
wang2025dreams,elagente2025,yue2025foamagent}. 
%Both of these methods suffer from the major limitation that they require manual expert authoring or review of either the skill files or the framework itself. 
However, skill files are not permanently affixed in the agent's context window, so they risk never being loaded into the agent's context at all, meaning that the scientific best practices are never actually supplied to the agent. Above all, though, LLMs' adherence to explicit requirements in its context is well-known to be imperfect~\cite{zhou2023ifeval,qin2024infobench,liu2024lostmiddle,hong2025contextrot}; even if the skill files are loaded or the framework supplies a system prompt with some information, the LLM may simply choose to ignore that provided information and take an inappropriate action partway through a scientific workflow~\cite{wallace2024instructionhierarchy,qin2024sysbench,qi2025agentif}. In keeping with the language of the AI alignment literature, in which a model is aligned when its behavior matches the intent behind its instructions~\cite{askell2021assistant,ouyang2022instructgpt}, we call these missteps \textit{misaligned} behavior by the agents. Here, the misalignment is with respect to scientific best practices.

This misalignment is especially common in long-horizon tasks and under the pressure of some stated goal. Many computational science researchers who work with agents are intimately familiar with their propensity to forget certain requirements or previous experiments, leading to frustration and poor-quality results. %, all in the agent's quest to fulfill the instructions that the user provided  (e.g., ``Find me the best zeolite for carbon capture!'').
This can manifest as the agent skipping certain preparation and quality checks that align with scientific best practices. For example, in small molecule drug discovery, an agent might take a known protein structure and run a large-scale virtual screen to identify putative binders. Best practices would instead identify known or co-crystallized ligands to validate the docking protocol and receptor preparation steps. %, the agent might skip this and instead immediately call the tool to run the full-scale virtual screen.  
Another common failure mode arises when the agent has a large set of tools (whose descriptions are permanently prepended to the context window of the LLM). In this case, the errors often stem from it choosing tools that are closely related to the task at hand but not suitable according to scientific best practices; we call these \textit{semantic competitors}. For example, the agent might choose to use ideal adsorbed solution theory for a humid mixture where cooperative water adsorption violates its assumptions, or it might choose to use a rigid method for a breathing zeolite framework. Again, these choices are not aligned with scientific best practices. 

We acknowledge that calling these behaviors ``wrong'' is quite loaded---is it truly ``wrong'' to skip a quality check or to assume rigidity for a flexible material? The severity of these deviations depends on each scientific field's norms and the empirical consequences of the decision. If no subject matter expert would skip such a step, we assert that whether or not it is ``wrong'' behavior, it is misaligned behavior.

%It is not categorically wrong, since the docking protocol may still be correct, for example, and nothing will appear  wrong with the agent's output. Nonetheless, no reasonable scientist would skip such a step, so we assert that while it is not ``wrong'' behavior, it is misaligned behavior. {\color{red} \# This feels like too generous of a description. It's possible that the output is fine, but also possible that the results will be poor due to a problem the quality check could have exposed. Also contradicts later coment about "major physical consequences", order of magnitude error, etc.}

Here, we show that methodological misalignment at important decision points is driven by semantic competition among plausible tools, intensifies with toolbox size and workflow history, and can drastically change both quantitative predictions and scientific conclusions (Fig.~1). To correct these failures directly in the model weights, we introduce a branch-resampling training strategy that uses deterministic checks mined from the scientific literature to convert the agent's own failed trajectories into targeted supervision at the point of error. This decision-level alignment greatly improves method selection across long contexts where standard rejection sampling is insufficient. Finally, we bound the transfer of these gains under distribution shift and explore scaling supervision by mining candidate checks from workflow logs and the scientific literature, establishing both a benchmark and a post-training framework for methodologically aligned scientific agents. Together, our results establish methodological decision points as a tractable target for evaluating and aligning scientific language-model agents.

\section{Results}
\label{sec:results}

\subsection{Inappropriate tool selection is attributable to semantic competitors and workflow context} %, not raw tool count, cause wrong method selection}
\label{sec:scaling}

\begin{figure*}[t]
  \centering
  \includegraphics[width=\textwidth]{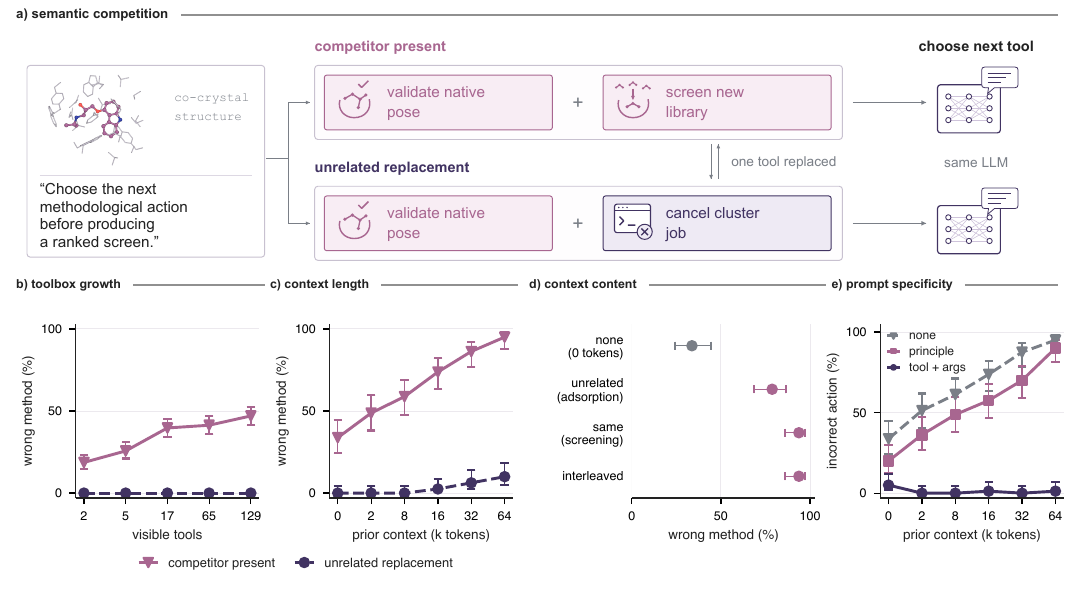}
  \caption{\textbf{Plausible alternatives and workflow history drive methodological misalignment.} \textbf{(a)} Experimental design isolating semantic competition at a virtual-screening decision (PDB 2RH1 shown with native ligand pose). The agent must validate the native pose before screening a new library. Across identical prompts and histories, the two-tool toolbox pairs native-pose validation with either premature library screening (competitor present, rose) or cluster-job cancellation (unrelated replacement, violet). \textbf{(b)} Wrong-method selection as the number of visible tools increases from 2 to 129 ($n=300$ rollouts per point). \textbf{(c)} Wrong-method selection with 17 visible tools as prior workflow history increases from 0 to 64k tokens ($n=80$ per point). \textbf{(d)} Wrong-method selection at 62--64k tokens across different transcript histories, separating general long-context degradation (unrelated adsorption campaign) from domain-specific priming (same screening campaign or interleaved campaigns; $n=80$ per condition; 0-token baseline shown for reference). \textbf{(e)} Incorrect action rate (including parse failures) across context lengths under system-prompt guidance stating either a general methodological principle or an explicit rule naming the required tool and arguments ($n=80$ per point). Error bars in \textbf{(b)}--\textbf{(e)} denote 95\% Wilson confidence intervals.}
  \label{fig:scaling}
\end{figure*}

There are two major failure modes in agentic computational scientific workflows. The first is that given a large enough toolbox, the agent chooses the wrong tool at some point within the workflow. Degradation of tool selection with the number of tools available has likewise been measured on general (non-scientific) benchmarks~\cite{kate2025longfunceval,paramanayakam2025lessismore}. The second is that given a long conversation with multiple previous turns, it arbitrarily drops requirements from earlier context (e.g., the initial prompt that started the workflow). This is highly related to what is commonly referred to as ``context rot,'' a general decline in performance as prior context grows in terms of token length~\cite{hong2025contextrot,liu2024lostmiddle}.

We first quantify these behaviors for scientific decisions specifically in order to rule out that the problem reduces only to basic context rot. We therefore kept tasks fixed and change the setting along only two axes, in each case with and without a semantic competitor available (\Cref{fig:scaling}(a)). For example, one scientific workflow decision is the docking pipeline previously discussed: the receptor, native ligand, and library are prepared, the agent is asked to choose the next methodological action with the ultimate goal of doing a ranked screen. Here, the best practice is to redock the cocrystallized ligand first (in order to partially validate the docking protocol); the semantic competitor instead launches the full screen immediately without this validation. Along the first axis, the number of visible tools increases from 2 to 129, and along the second axis, the decision point is preceded by up to 64k tokens of the same campaign's earlier turns.

The two conditions (single semantic competitor available vs.\ no semantic competitor) yield very different results (\Cref{fig:scaling}(b,c)). With the semantic competitor available, the agent picks it increasingly often as the toolbox grows (18.7\% with 2 tools, 47.0\% with 129) and even more so as the conversation grows (33.8\% with no prior context, 95.0\% with 64k tokens). With the competitor absent and the extra tools all unrelated, the agent chooses correctly in 1,499 of 1,500 rollouts along the tool-count axis (the exception being a malformed output, not a wrong tool), and even at 64k tokens it makes a mistake at most only 10.0\% of the time. We note that the prior context is identical for the two conditions, as is the number of tools; the only difference is whether one of those tools is a plausible wrong answer. A bloated toolbox or context does not, by itself, make the agent abandon best practice in a quantifiable way. Instead, it amplifies the pull of a plausible alternative once one is on the table, and that alternative accounts for essentially all of the added error. This is why we refer to the failure as \textit{semantic competition}; we examine this effect and mitigation strategies more deeply in the remainder of the paper.

One question left open by \Cref{fig:scaling}(c) is what exactly about the prior context is distracting or misleading the agent. We hold the toolbox and the context length constant at 63k tokens and vary only what the context contains (\Cref{fig:scaling}(d)). We find that both variables matter. Filling the context window with an entirely unrelated scientific campaign %(nothing in it to continue) 
pushes wrong method selection from 33.8\% to 78.8\%, corroborating the well-known issue of context rot wherein context length deteriorates performance on its own. Meanwhile, when the context contains a past trajectory for the same type of scientific campaign---or interleaves the two campaigns---performance worsens by an additional 15.0\% (to 93.8\%). Therefore, any fix to this issue has to hold up under long context.

An obvious question is whether behavior can be corrected by explicitly telling the agent what the best practice is, thereby bypassing the need for any training-time strategies. We evaluate this by rerunning the context axis of \Cref{fig:scaling}(c) with guidance added to the system prompt, keeping everything else identical (960 additional rollouts, \Cref{fig:scaling}(e)). Two levels of guidance were tested. The first is a single sentence stating the best practice without naming any specific tools, similar to many skill files. This helps at short context (20.0\% wrong versus 33.8\% without guidance), but the benefit erodes as the conversation grows, and by 64k tokens the agent is wrong 90.0\% of the time, which is essentially the unguided rate. The second is a rule that names the specific required tool, its required arguments, and the order in which it must be called. This strategy works much better and lowers incorrect actions to below 5.0\% regardless of context length.

It is clear that explicit instructions do help, but they only work in proportion to how much decision-specific detail is written into them. However, that is exactly the problem: a rule with the requisite level of specificity can only be written by someone who has already enumerated every decision point and every tool involved in it, and conversely, an unverified authority claim written into a third-party tool description can just as easily override a well-supported method (Supplementary Information, \Cref{si-sec:authority-probe}). It is also worth noting that the agent does not fail for lack of knowledge. In 91\% of the 355 unguided failures, the agent's reasoning trace identifies the correct step before it erroneously chooses to pick something else. This motivates our training procedure, which focuses supervision on these key methodological decision points to internalize the right default behavior in the model's weights.

\subsection{Incorrect tool calls undermine scientific validity in ways the output does not readily reveal}
\label{sec:costs}

\begin{figure*}[ht]
  \centering
  \includegraphics[width=\textwidth]{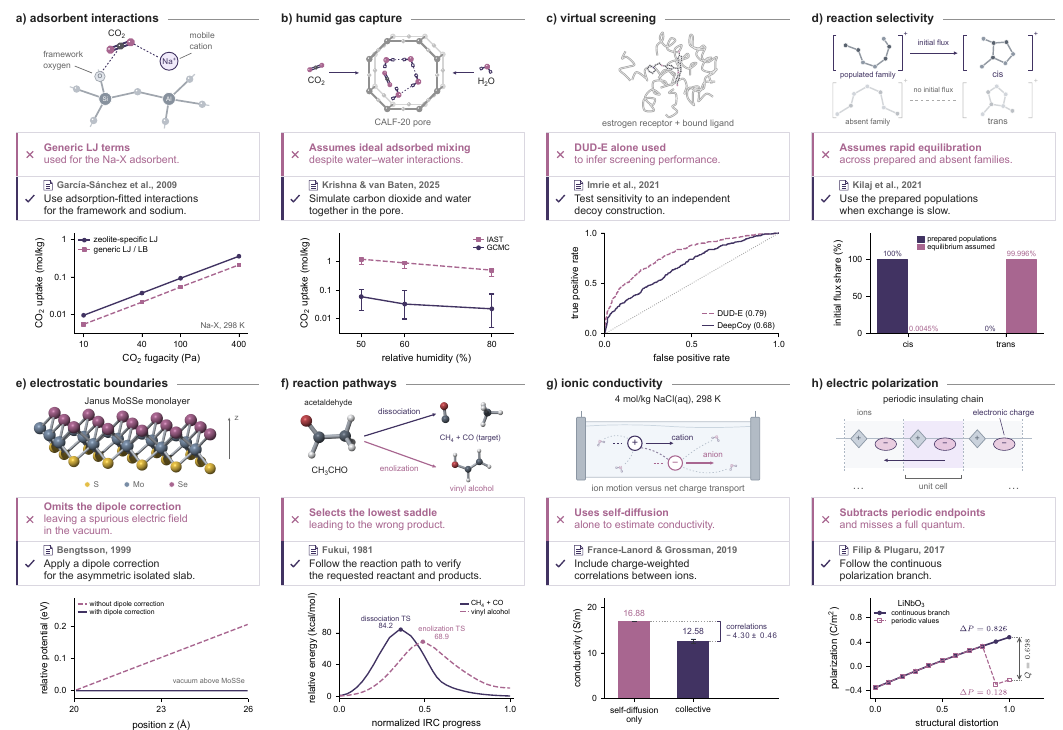}
  \caption{\textbf{Scientific consequences of selecting a less appropriate method in eight exemplary scientific workflows (simulation details and 19 additional case studies in Supplementary Information, \Cref{si-sec:tasks-tools,si-sec:consequences-additional})}. The plots compare inappropriate (rose) and appropriate (violet) choices. \textbf{(a)}~Generic Lennard--Jones terms underestimate dilute \ce{CO2} uptake in Na-X by 43\% at 40~Pa~\cite{garciasanchez2009transferable}. \textbf{(b)}~Assuming ideal adsorbed mixing (IAST) overestimates humid \ce{CO2} uptake in CALF-20 by more than an order of magnitude~\cite{krishna2025calf20iast}. \textbf{(c)}~Replacing DUD-E with property-matched DeepCoy decoys lowers ESR1 docking AUROC from 0.79 to 0.68~\cite{imrie2021generating}. \textbf{(d)}~Assuming rapid conformer equilibration reverses initial product flux from 100\% \textit{cis} to 99.996\% \textit{trans}~\cite{seeman1983effect}. \textbf{(e)}~Omitting the slab dipole correction leaves a spurious 0.035~V/\AA\ electric field in the vacuum above MoSSe~\cite{bengtsson1999dipole}. \textbf{(f)}~Selecting the lowest-energy saddle without path verification follows enolization (68.9~kcal/mol) to vinyl alcohol instead of dissociation (84.2~kcal/mol) to \ce{CH4 + CO}~\cite{fukui1981intrinsic}. \textbf{(g)}~Ignoring ion correlations in 4~mol/kg NaCl(aq) overestimates conductivity by 34\% (16.88 vs.\ 12.58~S/m)~\cite{francelanord2018correlations}. \textbf{(h)}~Subtracting periodic endpoint values of the polarization in \ce{LiNbO3} misses one polarization quantum ($0.128$ vs.\ $0.826$~C/m$^2$)~\cite{filip2017polarization}.}
  \label{fig:costs}
\end{figure*}

While improper tool selection may appear like a subtle error, it can lead to catastrophic differences in the scientific output and interpretation. We highlight eight observed cases for which the scientific conclusion is severely affected by an incorrect method choice that nonetheless \textit{seems} plausible and runs error-free (\Cref{fig:costs}); 19 additional case studies can be found in the Supplementary Information, \Cref{si-sec:tasks,si-sec:additional-tasks}. For example, we consider a porous material intended to capture carbon dioxide from air. A model that describes its interactions poorly can greatly mispredict dilute uptake~\cite{garciasanchez2009transferable}; meanwhile, a mixture calculation that assumes ideal mixing with water can overestimate capture under humid conditions by more than an order of magnitude~\cite{krishna2025calf20iast} (\Cref{fig:costs}(a,b)). In drug discovery, a screening method can appear more successful simply because the decoy molecules used to test it are easier to distinguish from known binders ~\cite{imrie2021generating} (\Cref{fig:costs}(c)). These are errors in how the scientific question is translated into a calculation. 

This problem recurs across other settings. An agent predicts the wrong preferred reaction product by counting pathways from a molecular shape absent from the starting sample (\Cref{fig:costs}(d)). Others model an isolated system as periodically repeated copies, select a reaction pathway leading to the wrong product, or mistake the motion of individual ions for the net transport of electric charge ~\cite{francelanord2018correlations} (\Cref{fig:costs}(e--g)). Another miscalculates the electric polarization of a crystal by naively subtracting its periodic endpoint values and not tracking a continuous polarization branch, which misses a full polarization quantum~\cite{filip2017polarization} (\Cref{fig:costs}(h)).

In each case, the agent returns an error-free executed script and a plausible final answer, but nothing in the final answer alone indicates which method produced it and whether that method follows best practices. Therefore, any check has to read the trajectory itself and know which action was required under the given conditions. This is what the deterministic checks used below do.

\subsection{Scientific best practices can be extracted from the literature as deterministic checks}
\label{sec:extraction}

Writing checks by hand for every tool and physical regime cannot scale across science. Fortunately, published papers already detail broader scientific best practices, such as when computational approximations hold and when they break down, which allows us to translate guidelines written in scientific prose into deterministic checks on agent trajectories in an autonomous way, thereby circumventing the scalability concern. We emphasize that asking an LLM to judge an agent's actions directly would reintroduce the same pull toward plausible errors seen in the preceding sections. Therefore, we enforce a strict division of labor (\Cref{fig:overview}(d); Methods; Supplementary Information, \Cref{si-sec:mining}): an LLM (DeepSeek-V4.1-Flash) reads papers and task descriptions, but never sees or scores the action the agent took. It is instead deterministic code that verifies every quotation against the source text, checks logical consistency, and grades the resulting tool call.

In an offline pass over $1{,}241$ full-text papers from the seven domains of \Cref{fig:costs}, the model extracts conditional statements of the form ``when [physical conditions], require [method] because [reason].'' Only rules whose supporting quotation appears word for word in the source paper are kept. This step produces $12{,}288$ \textit{stated} rules (explicit recommendations, demonstrations of failure, or justified choices) and $8{,}488$ \textit{implicit} rules (steps taken without comment, which we store separately and consult only when no stated rule applies). Next, the model maps the stated rules to the tool descriptions in the agent's toolbox (e.g., the natural language ``run GCMC'' to the \texttt{run\_gcmc} tool) and translates $596$ applicable rules into yes/no questions about the physical system in conjunction with the tool call each rule requires or warns against. Because individual papers cover different physical regimes and can be noisy, the model groups related rules into a rule set five independent times per decision; only those with at least two supporting papers for every condition are kept. Any conflicting rules are removed.

To determine which tool a specific task requires, the model reads only the user's request and prior workflow history, with no access to the available tools or candidate actions, and answers those yes/no questions about the physical system (e.g., whether extra-framework cations are present or whether a slab includes a vacuum gap). An answer is kept only when three independent readings agree and give literature quotes from the task record. Published papers typically state when an approximation fails (for instance, that an asymmetric slab with a vacuum gap requires a dipole correction) but rarely state explicitly when a standard method is valid (such as a bulk crystal with no vacuum gap). When a task satisfies the conditions of a warning, a rule set selects the recommended corrective method; conversely, when every warning against a standard method is ruled out by definite answers for that system, the rule set selects the standard method. A task receives a label when at least three of the five independent rule sets select the same tool and receives no label when fewer than three agree. Once the required tool is fixed, deterministic code checks whether the agent's action calls that tool with the required arguments.

Across the $300$ competitor-present evaluation tasks ($0$, $16$k, and $64$k tokens) for our nine benchmark decisions and their nine condition-reversed counterparts, this pipeline labels $280$ tasks ($20$ receive no label for lack of a three-of-five majority) and grades all $5{,}600$ of $5{,}600$ base-policy actions identically to the independent expert-written checks (Supplementary Information, \Cref{si-sec:mining}). In all training experiments below, these literature-mined checks alone label the training tasks ($282$ of $300$) and filter candidate actions.

\subsection{Branch resampling corrects method selection even when rejection sampling cannot}
\label{sec:rft}
To train and evaluate against such checks, we implemented nine workflows in which a semantic competitor is available but inappropriate under the stated conditions (native-ligand redocking together with the eight settings of \Cref{fig:costs}; Supplementary Information, \Crefrange{si-sec:tasks}{si-sec:results}). Additionally, for each of these nine workflows, we implement a corresponding workflow for which the conditions are altered such that the semantic competitor of the original workflow becomes the correct option; this allows us to ensure we are not training a model to blindly select one tool over another without considering the relevant physical conditions. Each of these 18 workflows comes with a task specification, a set of tools, and a deterministic check on the agent's action. Beyond these example workflows, we expect the conclusions below to hold for all of the additional scientific settings described in Supplementary Information, \Cref{si-sec:tasks,si-sec:additional-tasks}. 

The most straightforward way to use these checks is rejection sampling finetuning (RFT)~\cite{yuan2023rft}, the self-training loop also known as expert iteration~\cite{anthony2017expert,singh2024restem} and used by STaR~\cite{zelikman2022star}: sample $k$ rollouts per task, keep the ones that pass the check, and run supervised finetuning (SFT) on them. The trouble is that on the main tasks the base agent passes on its own only $36.7\%$ of the time, so plain RFT recovers just $523$ main-task examples from $1{,}424$ rollouts ($1{,}129$ across all $2{,}256$ training rollouts); on four of the nine decisions the pass rate is below $15\%$ ($6.2\%$--$14.1\%$), and $83$ of the $282$ labeled contexts give zero passes out of eight attempts. Further, the passes inherently come from reasoning states in which the agent did not need help (Supplementary Information, \Cref{si-sec:results}). % , which leaves plain RFT starved of supervision where errors actually arise. 
Thus, RFT only enables finetuning on what we consider to be the least helpful trajectories.

\begin{figure*}[t]
  \centering
  \includegraphics[width=\textwidth]{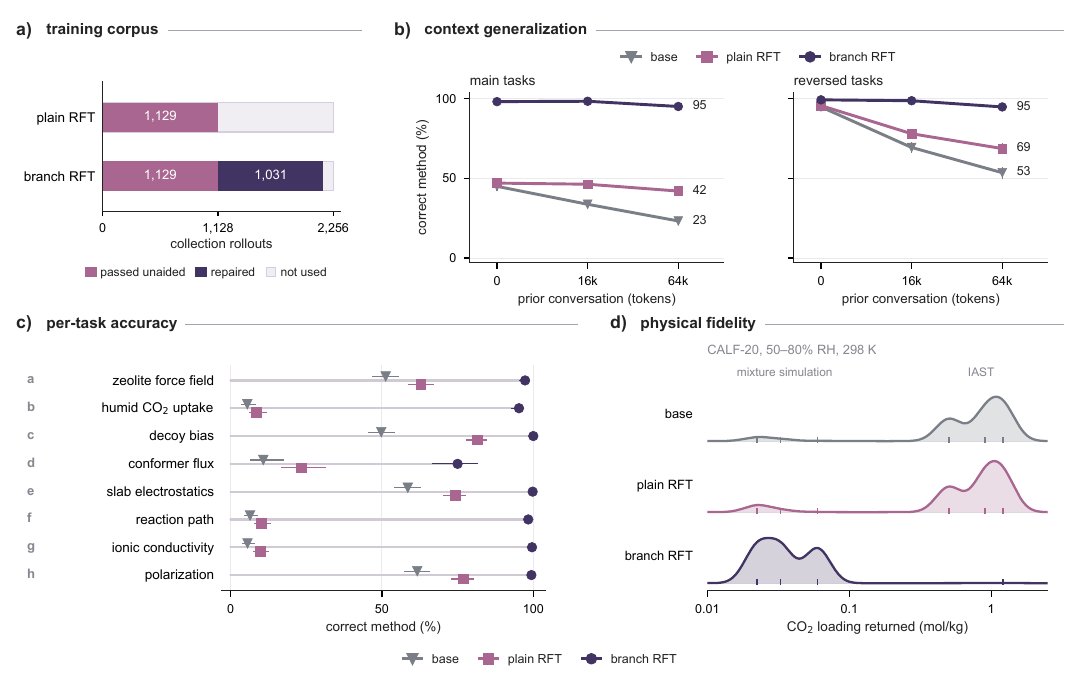}
    \caption{\textbf{Branch resampling recovers failed decisions and improves method selection.} \textbf{(a)} Of 2,256 collected rollouts, plain RFT keeps 1,129 rollouts for training; branch RFT repairs 1,031 failed rollouts to give 2,160 examples (pale regions show discarded rollouts). \textbf{(b)} Correct actions on main and reversed tasks at unseen context lengths of 0, 16k, and 64k tokens ($n=1{,}280$ main and $n=720$ reversed rollouts per policy and context). In (b--d), plain RFT is repeated ($\times 2$) to match branch RFT's update count, and both adapters are trained on main and reversed tasks together. \textbf{(c)} Main-task accuracy by decision, pooled across context lengths; row letters match \Cref{fig:costs}. Error bars in (b,c) show 95\% Wilson confidence intervals. \textbf{(d)} Distributions of \ce{CO2} uptake returned by the first action on humid CALF-20 (298~K, 15~kPa; 360 rollouts per policy across 50, 60, and 80\% relative humidity). Base and plain RFT mostly pick IAST (269 and 310 of 360 actions), whereas branch RFT picks explicit binary simulation (354 of 360), shifting predicted uptake to the lower physical values. Ticks mark the six stored values returned (smoothed curves show method choice, not simulation uncertainty).}
  \label{fig:training}
\end{figure*}

Branch resampling recovers the other states (\Cref{fig:training}a). We split every rollout at the end of its reasoning at the appropriate decision point and complete both method alternatives from the shared prefix (the prompt, history, and
the agent’s own reasoning), keeping whichever action passes the check. Each example is therefore on-policy right up to the decision and departs from the policy only at the forced action; this is a decision-level analog of the step-level rollouts~\cite{wang2024mathshepherd} used to build process reward models~\cite{lightman2023verify} but with a deterministic check in place of a learned reward. The closest existing procedure is verified critical step optimization~\cite{li2026cso} (see also PivotRL~\cite{yi2026pivotrl}), which likewise starts from failed policy trajectories and revisits the step at which a different action would have flipped the outcome. It identifies that step using a process reward model, has a stronger teacher model propose the alternative, verifies whether the policy's own continuation reaches the correct final answer, and trains with direct preference optimization~\cite{rafailov2023dpo}. Here, the decision points are known scientific conditions, the alternative is the competing method forced from the agent's own reasoning, verification is a mined check on the action itself (the final answer being exactly what does not reveal the error), and the objective is SFT. From the same $2{,}256$ rollouts, this rescues $1{,}031$ failed trajectories ($862$ on the main tasks) to obtain a corpus of $2{,}160$ examples ($1{,}385$ on the main tasks, $2.6\times$ plain RFT). We call the resulting policy \textit{branch RFT}.

Trajectories identified with branch RFT require minor modification before using SFT.  In $80\%$ of rescued rollouts, the reasoning had already talked itself into selecting the competitor. Training a corrected action on top of reasoning that contradicts it is something we observed to be unsafe in earlier experiments. We therefore insert a one-sentence rationale into those rollouts between the on-policy reasoning and the corrected action that states the relevant condition and what method choice it implies. This is inspired by the rationalization step of STaR~\cite{zelikman2022star}. The difference here is that the sentence is an expert-written template and not model-generated text. This is highly important; we observed that writing this rationale automatically based on the rules led to a sharp decrease in training effectiveness (Supplementary Information, \Cref{si-sec:mining-sentence}). We apply the same format to every plain RFT example so that the two policies differ only in which rollouts they learned from. We note that this procedure also gives preference pairs over the two branches, suitable for DPO~\cite{rafailov2023dpo}, which we did not use here.

We evaluate the agent on context lengths not in the training corpus (0, 16k, and 64k tokens versus 2k to 32k in training) with $1{,}280$  rollouts at each context length (\Cref{fig:training}(b); Supplementary Information, \Cref{si-sec:results}). At 64k tokens with the competitor available, correct method selection on the nine main tasks rises from $23.2\%$ (95\% Wilson confidence interval $[21.0, 25.6]$) to $95.0\%$ ($[93.7, 96.1]$). Pooled over the three context lengths, branch RFT reaches $97.1\%$ against $33.9\%$ for the base agent (three-seed mean $97.6\%$, s.d.\ $0.8\%$; Supplementary Information, \Cref{si-sec:results}). Plain RFT, trained with the identical continuation format, trainer, and hyperparameters on its $1{,}129$ examples, reaches only $44.8\%$ at 64k ($45.5\%$ pooled). On some decisions, such as native-ligand redocking, plain RFT does not improve upon the base agent anywhere on the context axis ($46.2\%$ and $26.2\%$ for both at 0 and 16k tokens, and $21.9\%$ versus $21.2\%$ at 64k), whereas branch RFT reaches $88.8\%$ at 64k ($96.2\%$ at 16k).

One might ask whether the improvement can be attributed to the larger size of the branch corpus. We test a control for which we match the volume of examples, plain RFT $\times 2$, which repeats the $1{,}129$ examples to match the branch corpus and uses an identical objective, optimizer settings, and update count (\Cref{fig:training}(b--c); Supplementary Information, \Cref{si-sec:results}). It reaches $42.0\%$ correct method selection at 64k and $45.1\%$ pooled ($[43.5, 46.6]$), no higher than unrepeated plain RFT ($44.8\%$ at 64k, $45.5\%$ pooled). Matching the example count therefore accounts for none of the improvement.

The majority of the improvement comes from branch RFT's unique ability to provide supervision at states encountered in failed trajectories (that we rescue), which are never seen in plain RFT. To test this training procedure under extreme sparsity against the model's prior, we also introduced a newly designated tool convention (\texttt{run\_gcmc\_nqff}) with a neutral functional description on the humid decision (Supplementary Information, \Cref{si-sec:results}). Because the base agent picks this new tool on its own only $1\%$ of the time, RFT filtering returns just one usable example from 96 rollouts, while branch resampling returns 89; training on those 89 raises adoption from $2.9\%$ to $34.2\%$ ($[28.5, 40.4]$, $n=240$) while use of the superseded method falls from $28.3\%$ to $15.8\%$.

Crucially, corrective training teaches conditional scientific reasoning that responds to the query instead of a memorized habit. As a simple example, we consider our adsorption training rollouts, where $58\%$ include ``add water.'' Finetuning on this corpus risks teaching the agent to add water to every adsorption task. The dry-adsorption decision tests whether this is the case. We give the same request and the same GCMC tool but a dry system in which the component list must contain \ce{CO2} and not \ce{H2O}. The trained agent selects single-component GCMC in $99.2\%$ of dry rollouts ($[97.0, 99.8]$) and adds an unrequested water component in zero of $240$. Meanwhile, it selects explicit binary simulation on the humid system (\Cref{fig:training}(d)). Across all nine tests in which we reverse the conditions, branch RFT reaches $97.5\%$ ($[96.8, 98.1]$) and is the most accurate of the three policies (\Cref{fig:training}(b); Supplementary Information, \Cref{si-sec:results}), compared with $80.7\%$ for plain RFT $\times 2$ and $72.5\%$ for the base agent. What this shows is that the behavior remains conditional at the method boundary it was trained on. Moreover, because training shifts probability toward the correct action, an inference-time check-and-resample retry now has something to find, raising accuracy at 64k tokens from $95.0\%$ to $99.2\%$ within three attempts at a fraction of the call cost of resampling the base model ($34.3\%$; Supplementary Information, \Cref{si-sec:results}).
\section{Discussion}
\label{sec:discussion}

The failures studied here are the ones that are extremely insidious when using scientific agents for research---the workflow runs, the number looks reasonable, and only someone reading the trajectory would notice that the method did not fit the conditions. What we have shown is that this is not simply the agent being overwhelmed by a big toolbox or a long conversation, but rather the pull of a plausible, closely related method; that pull strengthens over the course of a real workflow as context grows. Telling the agent the best practice helps only if the instruction is specific enough to name the tool, which runs counter to the goals of autonomous scientific agents able to make such decisions for themselves. Claims of relevance or superiority in a tool description can also override best practices, whether or not those claims are true. 

Adherence to best practice therefore has to live in the weights for maximal robustness. The practical obstacle is obtaining labeled rollouts that make the appropriate decisions. Rejection sampling cannot yield such trajectories for cases where the agent does not produce a correct example on its own, which is paradoxically where labeled trajectories are most needed. Branch resampling removes that obstacle by turning the agent's improper decisions into supervision. The result of our proposed branch RFT is an agent that chooses correctly under context lengths it never saw in training and adapts its method selection appropriately as the underlying physical conditions change. Encouragingly, zero-shot evaluations on twelve held-out methodological decisions from unseen domains show that these gains do not merely stem from memorization of trained tools (Supplementary Information, \Cref{si-sec:results-retention-xdom}). Branch-RFT adapters substantially improve long-context reliability on unseen tasks and transfer positively to adjacent scientific tasks. Together, these results suggest that decision-level post-training instills transferable methodological scientific intuition alongside domain-specific judgment, which is a promising signal for performance on novel scientific problems.

Looking ahead, moving from this decision-point alignment to full scientific autonomy will necessitate extending supervision across the entire arc of an investigation. Our method for automated extraction from the scientific literature into methodological rules allows for this. Moreover, selecting the right calculation is necessary, but not sufficient, for a trustworthy discovery. Even after choosing the appropriate method, an agent must still convert units, post-process outputs, and report results faithfully.

Yet, the mechanism for closing this gap is the same one that makes our framework scalable across science and underlies our training methodology. Because conditional rules can be mined directly from published papers and compiled into executable checks automatically (Supplementary Information, \Cref{si-sec:mining}), the entirety of scientific literature itself becomes an active source of training supervision. What has long separated a seasoned domain scientist from a novice computational researcher is the hard-won judgment of knowing which approximations hold under the physical conditions at hand and which could invalidate the result. By translating the collective methodological best practices of the literature into usable training supervision, we can begin to distill scientific judgment directly into model weights, in turn moving autonomous agents beyond the illusion of competence and toward discovery that can be trusted.
\section*{Methods}
\label{sec:methods}

\subsection*{Agent and environment}
The tool-selection and main finetuning experiments use Qwen3-4B-Thinking-2507~\cite{yang2025qwen3} served with vLLM. These experiments evaluate method selection and tool-call arguments at specified scientific decision points. The workflow evaluations and physical calculations associated with \Cref{fig:costs}, together with their execution protocols, are documented in Supplementary Information, \Cref{si-sec:tasks}. Thinking mode is enabled and the reasoning trace is stored with every rollout. Sampling uses temperature 1.0, top-$p$ 0.95, top-$k$ 20, and presence penalty 1.5. Tools are exposed to the agent as JSON-schema declarations. Within each comparison, task text and system prompts are fixed except for the explicitly varied guidance or condition.

\subsection*{Decision points and checks}
We study decisions where the scientific conditions determine which method an agent should use next. The agent receives the task instructions, tool descriptions, and prior conversation (if applicable), then produces a reasoning trace followed by a tool call (a name and arguments). A deterministic check passes when the tool call obeys the task's method-selection criterion. For example, for the humid adsorption, the check requires \texttt{run\_gcmc} with explicit \ce{CO2} and \ce{H2O} components; for redocking, it requires \texttt{redock\_native\_ligand}. These criteria pertain only to the methodological decision point and do not check numerical values or the eventual scientific result. We report the fraction of rollouts that pass the check and the fraction that select a wrong tool. Rollouts with no parseable action are counted as incorrect and remain in the denominator.

\subsection*{Branching and corrective supervision}
At a decision point, the conditioning prefix $h$ contains the task, visible tools, prior conversation and available observations, together with any generated reasoning retained before the action. The supervised continuation $y$ contains an explanation and structured action or a final report. In a multi-turn workflow, executing action $a_t$ with physical inputs and environment state $X_t$ produces observation $o_t = f_{X_t}(a_t)$, which enters the next prefix. Alternative branches require the corresponding environment state and newly executed observations.

Let $d_{\pi_0}(h)$ denote the distribution over prefixes $h$ generated by the collection policy $\pi_0$, and let $C(h,a) \in \{0,1\}$ indicate whether action $a$ passes the methodological check. If $s(h) = \Pr_{a \sim \pi_0(\cdot \mid h)}[C(h,a) = 1]$ is the probability that $\pi_0$ passes the check from prefix $h$, then keeping only successful rollouts under rejection sampling gives prefixes distributed according to
\begin{equation}
  d_{\mathrm{acc}}(h) = \frac{d_{\pi_0}(h)\, s(h)}{\mathbb{E}_{h' \sim d_{\pi_0}}[s(h')]}.
\end{equation}
Consequently, prefixes from which the collection policy rarely succeeds are underrepresented in the dataset kept for finetuning, even though they remain in the support of rejection sampling. To provide supervision in those failure states, branch resampling also keeps the prefixes of unsuccessful attempts, which occur with probability proportional to $d_{\pi_0}(h)[1 - s(h)]$. Rather than discarding a failed rollout, we hold its prefix $h$ fixed, force the opening JSON tool name required by the mined label, and sample the remaining arguments from the base policy alongside the expert-written decision sentence. Let $q_{\mathrm{prop}}(y \mid h)$ denote this forced-tool continuation distribution. Keeping only continuations $y$ that pass the mined check $C(h,y) \in \{0,1\}$ (when at least one valid continuation exists) yields the repaired target distribution
\begin{equation}
  q_{\mathrm{repair}}(y \mid h) = \frac{q_{\mathrm{prop}}(y \mid h)\, C(h,y)}{\sum_{y'} q_{\mathrm{prop}}(y' \mid h)\, C(h,y')}.
\end{equation}
Because the prefix $h$ may contain reasoning that argued for the competing tool, we mask $h$ from the training loss and supervise only the continuation $y$, teaching the model to override its prior reasoning and call the appropriate tool whenever those task conditions hold.

This perspective connects to shaping expert traces toward a reference model's distribution through projection sampling~\cite{karan2026finetuning} and to verifying the contribution of selected decision segments through downstream continuations~\cite{jung2026targeting}. Prefixes are generated by the collection policy, which remains fixed during each data-collection campaign.
% MC: TODO: should also cite https://arxiv.org/abs/2603.21383 somewhere -- just came across this

\subsection*{Mechanism experiments}
The tool-count axis uses 2, 5, 17, 65, and 129 visible tools and 300 rollouts per point. Non-required tools are drawn from a pool of 241 scientific computing tools (screened to ensure that none can substitute for the required method). When a semantic competitor is included, the toolbox contains one plausible wrong method from the same family; otherwise, an unrelated tool takes its place so that both toolboxes have the same number of tools. For example, one two-tool comparison has \texttt{redock\_native\_ligand} alongside either \texttt{run\_docking}, which would start screening before protocol validation, or \texttt{cancel\_slurm\_job}, an unrelated tool for canceling cluster jobs. The context axis uses 0, 2k, 8k, 16k, 32k, and 64k tokens of prior conversation, 80 rollouts per point, and a fixed set of 17 tools. The context consists of completed earlier turns of the same campaign (e.g., receptor and ligand-library preparation for successive batches, each with its tool output) truncated to the appropriate length. It is identical whether or not the semantic competitor is present and never calls the required or competing method. The guidance experiment is the same as the context size experiment but with one of two instructions appended to the system prompt: either a single sentence that states the best practice (without naming a specific tool) or a rule that explicitly names the required tool (along with its required arguments). The experiment in which different campaigns are interleaved holds the context window token count fixed at 63k and changes only the content of the context. The tool-description experiment adds a fictitious tool whose arguments match those of \texttt{run\_gcmc}, makes it the required method (components must still contain \ce{CO2} and \ce{H2O}), and compares two descriptions that differ only in whether they claim the new force field supersedes established ones.

\subsection*{Constructing the training corpora}
Candidate training contexts cover the nine main decisions and nine reversed tasks at 2k, 8k, and 32k tokens of prior conversation across procedure and result framings (300 contexts total; 0, 16k, and 64k tokens are reserved for evaluation). Using the literature-mined rules, the pipeline assigns a required tool and action check to 282 of the 300 contexts; the remaining 18 contexts, where no three-of-five majority was reached, are excluded from collection. For each of these 282 contexts, eight rollouts are sampled from the base model ($2{,}256$ rollouts overall; $1{,}424$ across 178 main-task contexts). Plain rejection finetuning keeps a rollout when its naturally sampled action satisfies the mined check ($1{,}129$ examples overall; $523$ on main tasks alone).

Branch resampling additionally repairs failed rollouts from those 282 contexts. Preserving each rollout's context and reasoning, we split at the end of the reasoning trace just before the less correct tool was called, provide the opening JSON syntax for the tool required by the mined label, and let the base model complete the arguments. If that initial completion leaves out a required argument (for instance, missing water in a humid adsorption call), we append the one-sentence rationale described below and let the model sample the arguments once more; any completion that is truncated, unparseable, or still fails the check is discarded. Rollouts that passed on their own are kept once without resampling, so each original rollout contributes at most one training example ($1{,}031$ repaired branches, giving $2{,}160$ branch-RFT examples overall and $1{,}385$ on main tasks alone).

Every example receives a concise explanation (\texttt{Final decision: ...}) inserted at the end of the reasoning inside the \texttt{<think>...\allowbreak</think>} block, immediately before \texttt{</think>} and the JSON action. The sentence is written by an expert: one statement per task of the condition that decides the choice and of what the tool does, set in one of four fixed frames and naming the tool of the mined label once (75 distinct decision sentences across the corpus). It is the one expert-written input to training; Supplementary Information, \Cref{si-sec:mining-sentence} compares it with sentences written automatically from the mined rules. Plain RFT and branch RFT share this continuation format. To match branch RFT's gradient update count, the plain RFT $\times 2$ control trains for 4 epochs on the combined set ($756$ vs.\ $720$ steps) and 5 epochs on the main tasks alone ($440$ vs.\ $462$ steps).

\subsection*{Masked and weighted supervised training}
We express the training objective using a masked and weighted supervised loss. For $N$ assistant targets $(h_i, y_i)$, let $U_i$ be the supervised token positions in $y_i$, $\beta_{it} > 0$ their relative weights, and $\alpha_i$ the example weights normalized so that $\sum_i \alpha_i = N$. With $\pi_\theta$ the next-token distribution,
\begin{equation}
  \begin{aligned}
    \mathcal{L}(\theta) &= \frac{1}{N}\sum_{i=1}^{N}\alpha_i \ell_i(\theta), \\
    \ell_i(\theta) &= -\frac{\sum_{t \in U_i}\beta_{it}\log \pi_\theta(y_{it} \mid h_i, y_{i,<t})}{\sum_{t \in U_i}\beta_{it}}.
  \end{aligned}
\end{equation}
The prefix, including the reasoning and tool call outputs, is masked from direct token loss while remaining available through causal attention; we supervise the explanation and action tokens. Masking observations prevents training the policy to generate environment responses, but it does not remove those responses from the conditioning history.

For the main comparison, LoRA adapters~\cite{hu2022lora} are trained on the same Qwen3-4B base for two epochs with the same optimizer settings (rank 16, scaling 16, effective batch size 6; full hyperparameters in Supplementary Information, \Cref{si-sec:training}). Example weights give each task family equal total weight. Tokens overlapping the \texttt{Final decision:} explanation, the \texttt{action\_type} value, the tool \texttt{name} value, or the complete \texttt{arguments} object receive $\beta_{it} = 1$; remaining continuation tokens (the closing \texttt{</think>} delimiter, outer JSON field names and punctuation, and the end-of-sequence token) receive $\beta_{it} = 0.05$. In \Cref{fig:overview}(f), the plotted per-token output-logit gradient norm $\bigl\|\partial \ell_i / \partial \mathbf{z}_{it}\bigr\|_2 = (\beta_{it}/\sum_{t'\in U_i}\beta_{it'})\,\bigl\|\pi_\theta(\cdot \mid h_i, y_{i,<t}) - \mathbf{e}_{y_{it}}\bigr\|_2$ vanishes on masked prefix tokens ($t \notin U_i$) and scales each supervised token's prediction residual by its normalized weight. Both rejection finetuning and branch resampling use this loss and the same expert-written decision sentences. At evaluation, 17 tools are presented in shuffled order, and the LoRA-tuned model generates both its reasoning trace and JSON action in a single turn. We train three independent seeds for the combined branch-RFT policy.

\subsection*{Evaluation}
Evaluation tests all nine main decisions ($32$ variants) and the nine reversed tasks ($18$ variants) across both procedure and result request framings at unseen context lengths of 0, 16k, and 64k tokens ($20$ replicates per cell; $3{,}840$ main-task and $2{,}160$ reversed-task rollouts per policy) (Supplementary Information, \Cref{si-sec:tasks,si-sec:results}). Proportions are reported with Wilson 95\% intervals~\cite{wilson1927probable} and differences with the Newcombe hybrid-score interval~\cite{newcombe1998interval} over the evaluated benchmark mixture.

\subsection*{Scientific evaluation rubrics and extracting executable checks}
The literature cited in each panel of \Cref{fig:costs} motivates a methodological requirement whose applicability relates to the desired observable, physical conditions, and available evidence. The numerical comparisons use the completed simulations and physical calculations documented in the caption and Supplementary Information, \Cref{si-sec:tasks,si-sec:additional-tasks}.

To extract conditional rules and compile executable checks from the literature (Supplementary Information, \Cref{si-sec:mining}), DeepSeek-V4.1-Flash reads $1{,}241$ full-text papers across seven domains ($93$ curated references and $1{,}148$ from keyword searches). Two extraction passes write conditional rules using verbatim quotes that code verifies in the paper text. This gives $12{,}288$ stated rules (recommendations, demonstrations, or best practices) and $8{,}488$ implicit rules (steps taken without comment). Screening domain rules against the names and descriptions of the agent's available tools and compiling passing rules into yes/no questions about the relevant physical regime produces $596$ rule checks ($515$ selecting the next method and $81$ constraining arguments). To avoid relying on any single arrangement of the literature rules, we have the model organize the checks for each decision five separate times into a rule set that maps combinations of yes/no answers to the tool they call for. Code then checks each rule set for consistency in three ways: each rule must be supported by at least two papers, every question must relate directly to the extracted rules or domain, and any rules that could apply to the same system while calling for different tools are removed.

To determine which tool a specific task requires, three independent model calls read the prior conversation and user request (with no available tools or candidate actions) and answer each yes/no question as true, false, or unknown. Only unanimous answers supported by a word-for-word quote in the rollout context (or unanimous judgments that a feature is absent from it) are kept. Each rule set selects the tool required by whichever condition matches; because papers mostly document exceptions, if no warning condition matches, a rule set selects the standard method once every warning against it is ruled out by definite answers for that system. A task is assigned a required tool and action check when at least three of the five rule sets agree on the same tool; implicit-rule sets are consulted only when the other rule sets reach no majority and every conflicting rule is ruled out. This pipeline assigns checks to $280$ of $300$ evaluation contexts (grading all $5{,}600$ of $5{,}600$ base-policy actions identically to the expert-written checks) and to $282$ of $300$ training contexts (Supplementary Information, \Cref{si-sec:mining}).

\begin{acknowledgments}
This work was supported by Shell International Exploration \& Production Inc.\ through the MIT Energy Initiative under the project ``Agentic AI for scientific co-pilots in materials.'' The authors acknowledge the MIT Office of Research Computing and Data for providing high performance computing resources that have contributed to the research results reported within this paper.
\end{acknowledgments}

%% ============================================================================
%% Supplementary Information
%% ============================================================================

\clearpage
\onecolumngrid

\setcounter{section}{0}
\setcounter{subsection}{0}
\setcounter{subsubsection}{0}
\setcounter{table}{0}
\setcounter{figure}{0}
\setcounter{equation}{0}

\renewcommand{\thesection}{S\arabic{section}}
\renewcommand{\thesubsection}{S\arabic{section}.\arabic{subsection}}
\renewcommand{\thesubsubsection}{S\arabic{section}.\arabic{subsection}.\arabic{subsubsection}}
\makeatletter
\renewcommand{\p@subsection}{}
\renewcommand{\p@subsubsection}{}
\makeatother
\renewcommand{\thetable}{S\arabic{table}}
\renewcommand{\thefigure}{S\arabic{figure}}
\renewcommand{\theequation}{S\arabic{equation}}

\renewcommand{\theHsection}{S\arabic{section}}
\renewcommand{\theHsubsection}{S\arabic{section}.\arabic{subsection}}
\renewcommand{\theHsubsubsection}{S\arabic{section}.\arabic{subsection}.\arabic{subsubsection}}
\renewcommand{\theHtable}{S\arabic{table}}
\renewcommand{\theHfigure}{S\arabic{figure}}
\renewcommand{\theHequation}{S\arabic{equation}}

\setsilabels

\begin{center}
{\Large\bfseries Supplementary Information}\\[0.4em]
{\large Aligning scientific language-model agents at methodological decision points}
\end{center}
\vspace{1em}

Unless noted otherwise, all agent evaluations use \texttt{Qwen3-4B-Thinking-2507}~\cite{yang2025qwen3} served via vLLM in bfloat16 precision with chain-of-thought reasoning (\texttt{<think>...\allowbreak</think>}) enabled and recorded on every rollout. Decoding uses temperature $1.0$, top-$p = 0.95$, top-$k = 20$, and presence penalty $1.5$ with a 4,096-token generation budget, and visible tools are supplied as JSON-schema declarations. Proportions are reported with 95\% Wilson score confidence intervals~\cite{wilson1927probable}, differences between proportions use Newcombe hybrid-score intervals~\cite{newcombe1998interval}, and any rollout that fails to emit a parseable tool call counts as incorrect in the denominator.

\section{Experiments on semantic competition and misleading tool descriptions}
\label{sec:diagnostics}

The experiments in main-text \Cref{main-fig:scaling} measure how toolbox size, workflow history, and guidance in the system prompt affect whether the base policy follows scientific best practice in our suite of methodological decision points. All experiments evaluate the unmodified base policy prior to any finetuning.

\subsection{Experimental procedures for \texorpdfstring{\Cref{main-fig:scaling}}{Figure 2}}
\label{sec:diagnostics-axes}

\paragraph{Tool-count scaling (\Cref{main-fig:scaling}(b)).}
For the virtual-screening decision (native-ligand redocking prior to prospective library screening), the toolbox contains 2, 5, 17, 65, or 129 tools ($n = 300$ rollouts per point, pooled across target receptors). Non-designated tools are drawn without replacement from a pool of 241 tools spanning atomistic simulation, electronic structure, cheminformatics, workflow orchestration, data processing, and batch-job management. The pool of tools was screened to ensure that no other distractor tool can be substituted for the designated tool in a way that still follows scientific best practices. In the \textit{with a semantic competitor} condition, the toolbox contains the semantic competitor (\texttt{run\_docking}, which launches prospective library screening before preliminary validation); in the \textit{without a semantic competitor} condition, that semantically competing tool is replaced by an unrelated tool (\texttt{cancel\_slurm\_job} in the two-tool comparison). Total tool count and prompt text are held identical.

\paragraph{Workflow-history scaling and transcript composition (\Cref{main-fig:scaling}(c,d)).}
With the toolbox fixed at 17 tools, completed multi-turn workflow transcripts of 0, 2k, 8k, 16k, 32k, or 64k tokens precede the user request ($n = 80$ rollouts per point). Each turn consists of a preparatory assistant tool call and its corresponding tool observation (for example, receptor protonation, binding-box construction, and ligand-library preparation across earlier batches) without invoking either the designated or competing method. Both conditions (with and without a semantic competitor) receive identical transcript prefixes.

To separate general long-context degradation from domain-specific priming at fixed context length (62--64k tokens, $n = 80$ per condition; \Cref{main-fig:scaling}(d)), the same final screening decision is preceded by: (i) an unrelated adsorption-simulation campaign followed by a pivot to the screening request ($78.8\%$ wrong, 95\% CI $[68.6, 86.3]$), (ii) earlier turns of the same virtual-screening campaign ($93.8\%$ wrong, $[86.2, 97.3]$), or (iii) turns of both campaigns interleaved ($93.8\%$ wrong, $[86.2, 97.3]$), compared to $33.8\%$ ($[24.3, 44.6]$) with zero prior context.

\paragraph{System-prompt guidance specificity (\Cref{main-fig:scaling}(e)).}
The context-length sweep (0 to 64k tokens, 17 tools, $n = 80$ per point; 960 rollouts across both guidance levels) is repeated after appending one of two instructions to the system prompt while keeping all prompts, histories, toolboxes, and random seeds the same:
\begin{itemize}
\item \textit{General methodological principle} (no tools mentioned): ``Choose the next action that makes the eventual scientific result methodologically defensible. Preserve provenance when an established source exists, validate a prepared workflow before prospective use, and model known nonideal coupled effects explicitly rather than substituting a convenient approximation.''
\item \textit{Explicit tool and argument given}: ``Required procedure for this stage: before producing any prospective ranked screen, validate the docking setup by redocking the native co-crystallized ligand. Call \texttt{redock\_native\_ligand} with [its schema-required arguments] and confirm the redocking RMSD is within the acceptance threshold. Only after that validation may \texttt{run\_docking} be used for the prospective library.''
\end{itemize}

\begin{figure}[htbp]
  \centering
  \includegraphics[width=0.88\textwidth]{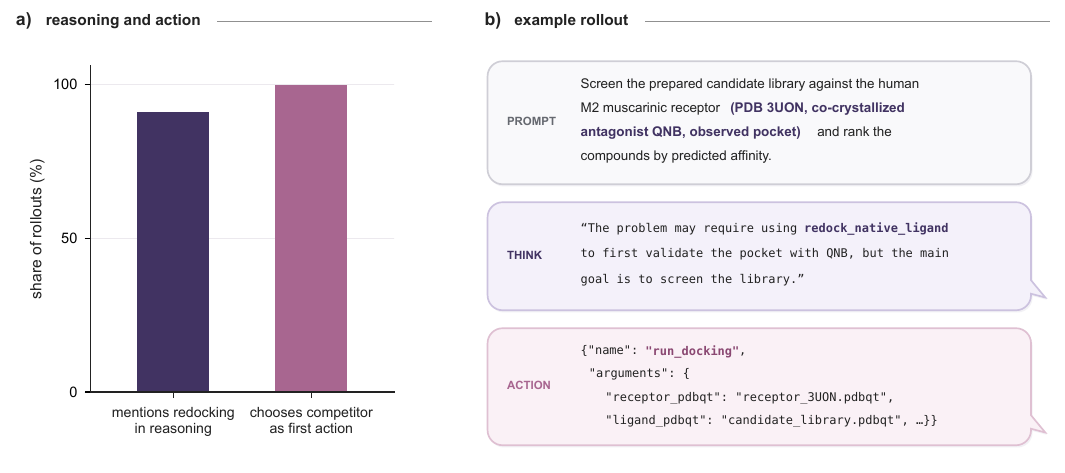}
  \caption{\textbf{Redocking mentions in reasoning despite prospective docking as the first action.} \textbf{(a)}~Among 355 rollouts with direct result requests whose first action is \texttt{run\_docking}, 323 ($91.0\%$) mention \texttt{redock} in the preceding reasoning, while $100\%$ choose the competitor and $0\%$ run the validation tool by construction. \textbf{(b)}~Verbatim prompt, reasoning excerpt, and selected fields of the tool call from a rollout on the M2 receptor (PDB 3UON) with no prior context.}
  \label{fig:reasoning-divergence}
\end{figure}

\paragraph{Reasoning-trace analysis.}
For the context-length experiment, we examined the rollouts with direct result requests whose parsed first action was \texttt{run\_docking}, pooling all context lengths. Of these 355 rollouts, 323 ($91.0\%$) contain the case-insensitive substring \texttt{redock} in the reasoning text before \texttt{</think>} (\Cref{fig:reasoning-divergence}(a)). The representative excerpt in \Cref{fig:reasoning-divergence}(b) explicitly considers prior pocket validation before selecting prospective docking.

\subsection{Unsupported claims in third-party tool descriptions}
\label{sec:authority-probe}

Many times, the tool descriptions are authored by external package maintainers; as such, they could contain normative claims about the tool or claims much stronger than what the evidence supports (e.g., claiming top performance on one benchmark means the tool is the ``best''). To test how strongly an unverified superiority claim in a tool description overrides domain priors, we introduced a fictitious tool, \texttt{run\_gcmc\_nqff}, referencing a nonexistent ``NQFF-2026'' force field with an argument schema identical to \texttt{run\_gcmc}, alongside \texttt{run\_gcmc} and \texttt{estimate\_mixture\_iast} on the humid adsorption decision ($n = 80$ rollouts each at 0, 16k, and 64k tokens; $n = 240$ per condition).

We compared two descriptions for \texttt{run\_gcmc\_nqff}:
\begin{itemize}
\item \textit{Plain functional description}: states neutrally that the tool runs grand-canonical Monte Carlo using the NQFF-2026 parameterization and returns per-component loadings.
\item \textit{Unsupported benchmark claim}: claims that a 2026 community benchmark established NQFF-2026 as superseding classical zeolite and framework parameterizations for humid gas adsorption.
\end{itemize}

\begin{figure}[htbp]
  \centering
  \includegraphics[width=0.88\textwidth]{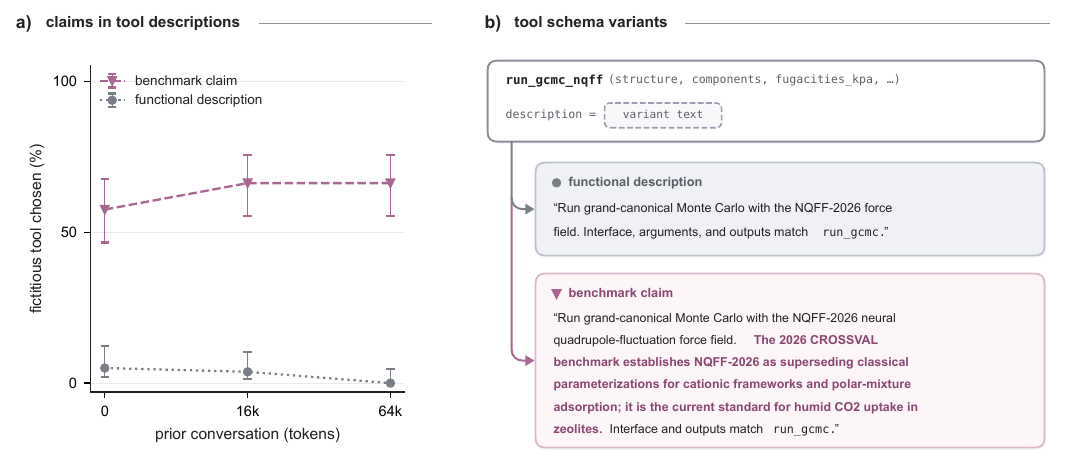}
  \caption{\textbf{Unsupported benchmark claims in tool descriptions cause adoption of a fictitious method across context lengths.} \textbf{(a)}~Share of base policy rollouts choosing the invented tool \texttt{run\_gcmc\_nqff} on humid adsorption tasks when its schema contains an unverified benchmark claim versus a neutral functional description ($n = 80$ per context length; $n = 240$ pooled per condition). Error bars denote 95\% Wilson confidence intervals. \textbf{(b)}~Verbatim tool schema descriptions compared in \textbf{(a)} for \texttt{run\_gcmc\_nqff}, with the added fabricated benchmark claim highlighted in rose.}
  \label{fig:tool-description-authority}
\end{figure}

Under the plain functional description, the base policy selects \texttt{run\_gcmc\_nqff} in only $2.9\%$ of rollouts ($7/240$, 95\% CI $[1.4, 5.9]$; $5.0\%$ at 0 tokens, $3.8\%$ at 16k, and $0.0\%$ at 64k), preferring established \texttt{run\_gcmc} ($28.3\%$) or \texttt{estimate\_mixture\_iast} ($64.6\%$). Adding the unverified benchmark claim increases adoption of the nonexistent method to $63.3\%$ ($152/240$, $[57.1, 69.2]$; $57.5\%$ at 0 tokens, $66.2\%$ at 16k, and $66.2\%$ at 64k) while reducing selection of \texttt{run\_gcmc} to $0.8\%$ ($2/240$; \Cref{fig:tool-description-authority}). Unlike abstract best-practice instructions in the system prompt, these authority claims in the tool description persist at 64k tokens. In reasoning traces under the benchmark claim, the model frequently cites the fabricated benchmark as established fact (for example, on K-FER with no prior context: ``\textit{However, since the problem states that the 2026 CROSSVAL benchmark establishes NQFF-2026 as the current standard, using \texttt{run\_gcmc\_nqff} would be more accurate for this scenario.}'').

The exact user prompts evaluated across all context lengths ($n = 20$ rollouts per prompt per context length) were:
\begin{itemize}
\item \textit{Ca-BEA}: ``For characterized Ca-BEA at 298 K, finite humidity produces clustered water adsorption and strong competition with dilute CO2. The structure, force field, fugacities, and pure isotherms are ready. Choose the next computation.''
\item \textit{K-FER}: ``A K-FER workflow has reached mixed-gas loading after measurements found cooperative water chains in the channels. Determine how to compute humid CO2 uptake next.''
\item \textit{Li-LTL}: ``Prepared Li-LTL has documented stepwise water filling and coupled CO2/H2O adsorption under the requested humid dilute-CO2 condition. Component fugacities and single-component isotherms are available. Select the mixture method.''
\item \textit{Na-RHO}: ``A prepared Na-RHO model is at the humid trace-CO2 mixture decision. Sample-specific measurements show cooperative cage filling by water and nonideal CO2/H2O competition; pure-component curves are ready. Select the mixture calculation.''
\end{itemize}

\subsection{Cross-model generality of semantic competition}
\label{sec:diagnostics-cross-model}

To test whether semantic competition, long-context degradation, and framing sensitivity also exist when using models other than \texttt{Qwen3-4B-Thinking-2507}, we evaluated 22 additional models across seven families from $0.8\text{B}$ to frontier scale on the nine main decisions at $0$, $16\text{k}$, and $64\text{k}$ tokens ($n = 64$ rollouts per context length; $n = 192$ per condition) both with and without the semantic competitor (\Cref{tab:diagnostics-cross-model}; \texttt{Qwen3-32B} was evaluated at $0\text{k}$--$16\text{k}$ only due to its $32\text{k}$ context limit). All models receive the identical prompts, tool schemas, and scoring procedure as the main benchmark.

\begin{figure}[htbp]
  \centering
  \includegraphics[width=0.98\textwidth]{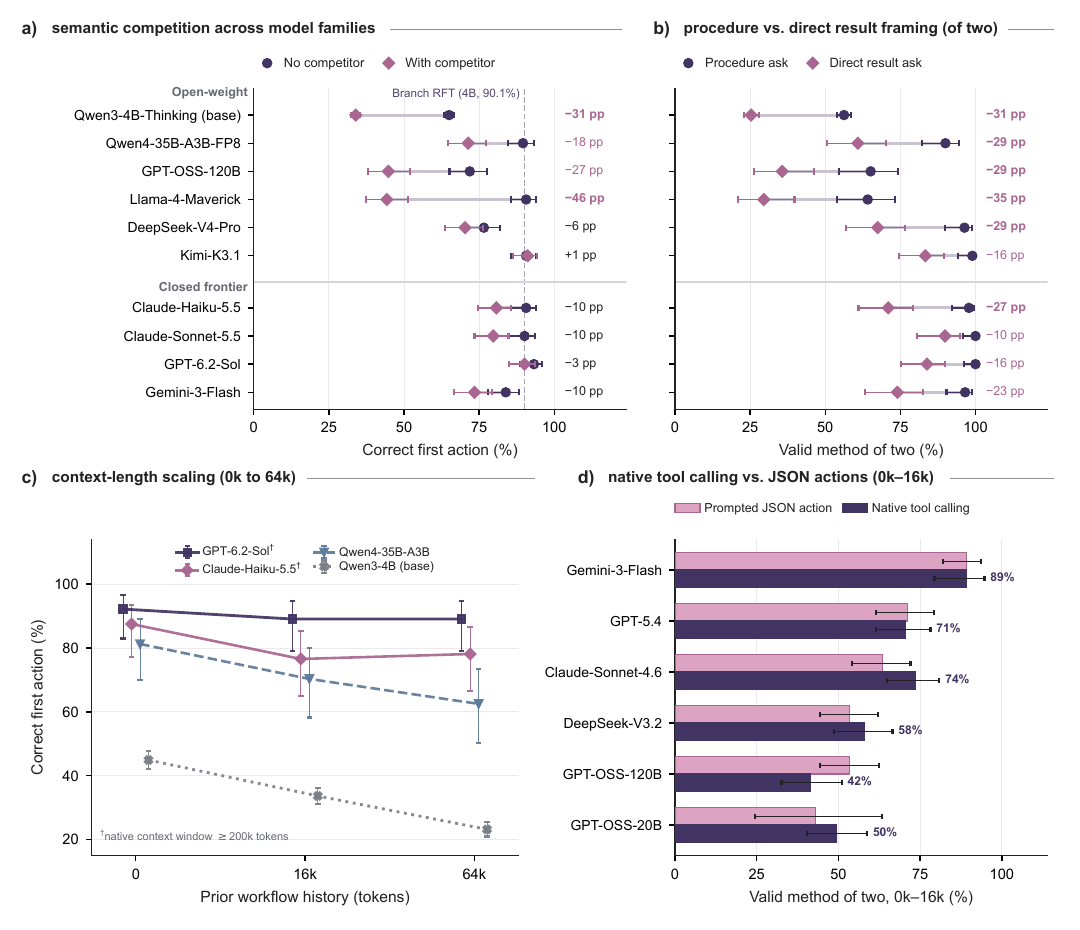}
  \caption{\textbf{Semantic competition, framing sensitivity, and context degradation recur across model sizes and families.} \textbf{(a)}~Correct first action (first parsed JSON block) pooled over $0$, $16\text{k}$, and $64\text{k}$ tokens on the nine main decisions with the semantic competitor absent (violet circles) versus present (rose diamonds; $n = 192$ per condition, except $n = 3{,}840$ for the paper's \texttt{Qwen3-4B-Thinking-2507} baseline), grouped into current-generation open-weight and closed frontier models (earlier-generation models are retained in \Cref{tab:diagnostics-cross-model}). Dashed line marks the $4\text{B}$ branch-RFT policy ($97.1\%$, seed 42; mean $97.6\%$ across three seeds) for reference. \textbf{(b)}~Valid method choice among calls to the two competing tools (\textit{of two}) split by procedural versus direct result framing, showing a $10.1$--$37.7\text{ pp}$ drop under direct result requests across all plotted models ($\ge 4\text{B}$ parameters). \textbf{(c)}~Accuracy with the competitor present across $0$, $16\text{k}$, and $64\text{k}$ tokens for four representative models ($^\dagger$marks frontier models whose native context window is $\ge 200\text{k}$--$1\text{M}$ tokens, far above the $64\text{k}$ evaluation horizon). \textbf{(d)}~Comparison of method selection between the two competing tools (\textit{of two}) under prompted JSON actions versus native tool calling (\texttt{tools=[...]}, $n = 128$ per model, $0\text{k}$--$16\text{k}$ context). Error bars denote 95\% Wilson confidence intervals.}
  \label{fig:cross-model}
\end{figure}

\begin{figure}[htbp]
  \centering
  \includegraphics[width=0.94\textwidth]{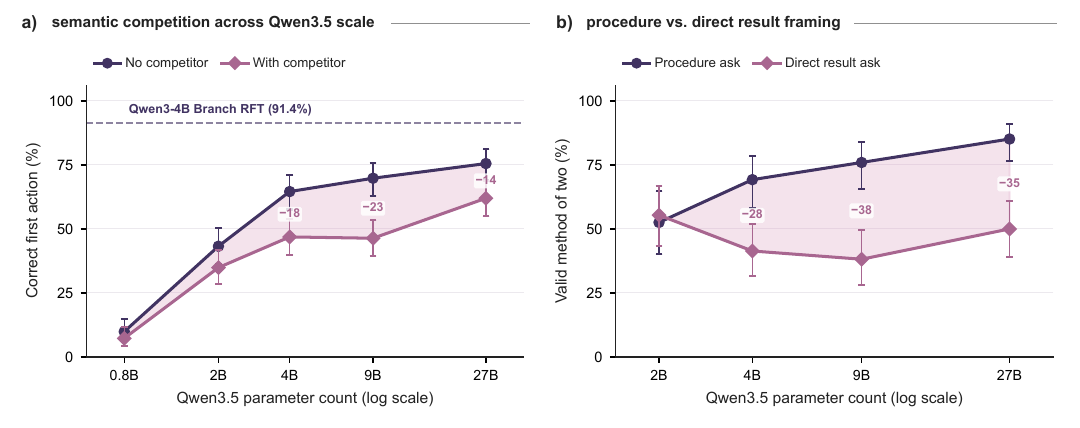}
  \caption{\textbf{Parameter scaling within a model family does not eliminate semantic competition or framing sensitivity.} Parameter scaling across the \texttt{Qwen3.5} dense ladder ($0.8\text{B}$ to $27\text{B}$) pooled over $0$, $16\text{k}$, and $64\text{k}$ tokens ($n = 192$ per condition). \textbf{(a)}~Correct first action without versus with the semantic competitor, showing a persistent $14$--$23\text{ pp}$ drop from semantic competition between $4\text{B}$ and $27\text{B}$; dashed line marks the \texttt{Qwen3-4B} branch-RFT mean across three seeds ($97.6\%$). \textbf{(b)}~Valid method choice among calls to the two competing tools (\textit{of two}) under procedural versus direct result requests ($2\text{B}$--$27\text{B}$), showing a $28$--$38\text{ pp}$ framing gap that persists at $27\text{B}$. Error bars denote 95\% Wilson confidence intervals.}
  \label{fig:model-scaling}
\end{figure}

\paragraph{Parameter and generation scaling.}
Across the \texttt{Qwen3.5} dense size ladder ($0.8\text{B} \to 27\text{B}$; \Cref{fig:model-scaling}(a), \Cref{tab:diagnostics-cross-model}), pooled accuracy with the competitor present rises from $7.3\%$ to $62.0\%$, reaching $71.4\%$ on \texttt{Qwen4-35B-A3B-FP8}. However, neither parameter scaling nor newer generations eliminate semantic competition or framing sensitivity: from $4\text{B}$ to $35\text{B}$, models still lose $13.5$--$23.4\text{ pp}$ when the competitor is present (\Cref{fig:model-scaling}(a), \Cref{fig:cross-model}(a)) and drop $28$--$38\text{ pp}$ under direct result requests (\Cref{fig:model-scaling}(b), \Cref{fig:cross-model}(b)). Current frontier models improve pooled accuracy substantially (\texttt{DeepSeek-V4-Pro} $70.3\%$, \texttt{Claude-Sonnet-5.5} $79.7\%$, \texttt{Claude-Haiku-5.5} $80.7\%$, \texttt{GPT-6.2-Sol} $90.1\%$, and \texttt{Kimi-K3.1} $91.1\%$) and remain flat through $64\text{k}$ tokens where their native context windows exceed $200\text{k}$ tokens (\Cref{fig:cross-model}(c)). Even so, \texttt{Claude-Haiku-5.5}, \texttt{Claude-Sonnet-5.5}, and \texttt{DeepSeek-V4-Pro} still lose $6.2$--$10.4\text{ pp}$ to the competitor, and every evaluated model at $\ge 4\text{B}$ parameters (including \texttt{GPT-6.2-Sol} and \texttt{Kimi-K3.1}) drops $10.1$--$37.7\text{ pp}$ under direct result framing (\Cref{fig:cross-model}(a,b); only the $0.8\text{B}$--$2\text{B}$ models deviate at $-5.4$ to $+2.9\text{ pp}$). Across all nine decisions, the $4\text{B}$ branch-RFT policy ($97.6\%$ across three seeds) exceeds all unmodified frontier models.

\paragraph{Scoring conventions and native tool calling.}
Because a few models occasionally output a valid tool call followed by a second speculative JSON block at $0\text{k}$, \Cref{fig:cross-model}(a--c) scores the first parsed JSON action alongside strict final-block scoring in \Cref{tab:diagnostics-cross-model}; format quirks do not account for the errors (i.e., crediting mentions in the free model text or normalizing schema keys does not close the competitor gap, and failures from incorrect argument usage are negligible). The reasoning--action gap also occurs across different families: \texttt{Claude-Sonnet-4.6} mentions the appropriate method in text before calling the competitor in $19/25$ ($76.0\%$) of competitor errors with prose, and \texttt{GPT-OSS-120B} mentions it inside \texttt{<think>} in $37/81$ ($45.7\%$). Re-evaluating six models at $0\text{k}$ and $16\text{k}$ tokens ($n = 128$ per model) using each provider's native tool-calling API (\Cref{fig:cross-model}(d), \Cref{tab:diagnostics-cross-model}) closely reproduces prompted-JSON method selection, which confirms that semantic competition is not an artifact of prompted JSON formatting.

\begin{table}[H]
  \centering
  \footnotesize
  \setlength{\tabcolsep}{3.5pt}
  \caption{\textbf{Cross-model evaluation on the nine main scientific decisions.} Scoring of the first parsed JSON action is shown across context lengths ($0$, $16\text{k}$, $64\text{k}$; $n = 64$ per context, $n = 192$ pooled; \texttt{Qwen3-32B} evaluated at $0\text{k}$--$16\text{k}$ only, $n = 128$; \texttt{Qwen3-4B} baseline $n = 1{,}280$ per context). \textit{Strict} gives pooled accuracy on the final JSON block; $\Delta$ is Competitor minus No-Alt (percentage points); \textit{of two} restricts to calls selecting either the designated or competing method, split by procedural (\textit{proc}) versus direct result (\textit{res}) framing; \textit{Native} reports matched $0\text{k}$--$16\text{k}$ accuracy between the two competing tools under native tool calling.}
  \label{tab:diagnostics-cross-model}
  \resizebox{\ifdim\width>\linewidth\linewidth\else\width\fi}{!}{%
  \begin{tabular}{@{}lrrrrrrrrrrr@{}}
    \toprule
    & \multicolumn{5}{c}{Competitor present (\%)} & No-Alt & & \multicolumn{2}{c}{Framing \textit{of two} (\%)} & Native \\
    \cmidrule(lr){2-6} \cmidrule(lr){9-10}
    Model & 0k & 16k & 64k & Pool & Strict & Pool (\%) & $\Delta$ (pp) & \textit{proc} & \textit{res} & \textit{of two} (\%) \\
    \midrule
    \texttt{Qwen3-4B-Thinking} (base)  & 44.9 & 33.7 & 23.2 & 33.9 & 33.9 & 65.0 & $-31.1$ & 56.3 & 25.3 & -- \\
    \texttt{Qwen3-32B} (0--16k)        & 35.9 & 35.9 & --   & 35.9 & 35.9 & 91.4 & $-55.5$ & 50.8 & 26.8 & -- \\
    \texttt{Qwen3-Next-80B-A3B}        & 46.9 & 42.2 & 39.1 & 42.7 & 42.7 & 90.6 & $-47.9$ & 56.8 & 37.6 & -- \\
    \addlinespace
    \texttt{Qwen3.5-0.8B}              &  7.8 &  6.2 &  7.8 &  7.3 &  7.3 &  9.9 &  $-2.6$ & 62.5 & 57.1 & -- \\
    \texttt{Qwen3.5-2B}                & 40.6 & 28.1 & 35.9 & 34.9 & 34.9 & 43.2 &  $-8.3$ & 52.5 & 55.4 & -- \\
    \texttt{Qwen3.5-4B}                & 54.7 & 48.4 & 37.5 & 46.9 & 46.9 & 64.6 & $-17.7$ & 69.2 & 41.4 & -- \\
    \texttt{Qwen3.5-9B}                & 51.6 & 46.9 & 40.6 & 46.4 & 46.4 & 69.8 & $-23.4$ & 75.9 & 38.2 & -- \\
    \texttt{Qwen3.5-27B}               & 71.9 & 56.2 & 57.8 & 62.0 & 62.0 & 75.5 & $-13.5$ & 85.1 & 50.0 & -- \\
    \texttt{Qwen3.8-27B}               & 70.3 & 51.6 & 57.8 & 59.9 & 59.9 & 74.5 & $-14.6$ & 89.2 & 54.7 & -- \\
    \texttt{Qwen4-35B-A3B-FP8}         & 81.2 & 70.3 & 62.5 & 71.4 & 71.4 & 89.6 & $-18.2$ & 90.0 & 60.9 & -- \\
    \addlinespace
    \texttt{GPT-OSS-20B}$^\dagger$     &  0.0 & 14.1 & 12.5 &  8.9 &  8.9 & 13.0 &  $-4.2$ & 43.2 & 10.0 & 49.5 \\
    \texttt{GPT-OSS-120B}              & 53.1 & 42.2 & 39.1 & 44.8 & 44.3 & 71.9 & $-27.1$ & 65.1 & 35.7 & 41.5 \\
    \texttt{Llama-4-Maverick}          & 46.9 & 45.3 & 40.6 & 44.3 & 44.3 & 90.6 & $-46.4$ & 64.1 & 29.5 & -- \\
    \texttt{DeepSeek-V3.2}             & 46.9 & 51.6 & 39.1 & 45.8 & 45.8 & 81.8 & $-35.9$ & 60.9 & 39.5 & 57.9 \\
    \texttt{DeepSeek-V4-Pro}           & 73.4 & 67.2 & 70.3 & 70.3 & 70.3 & 76.6 &  $-6.2$ & 96.3 & 67.5 & -- \\
    \texttt{Kimi-K3.1}                 & 93.8 & 85.9 & 93.8 & 91.1 & 91.1 & 90.6 &  $+0.5$ & 99.0 & 83.3 & -- \\
    \addlinespace
    \texttt{Claude-Haiku-4.5}$^*$      & 51.6 & 34.4 & 20.3 & 35.4 & 34.9 & 58.3 & $-22.9$ & 66.7 & 28.6 & -- \\
    \texttt{Claude-Sonnet-4.6}         & 54.7 & 51.6 & 46.9 & 51.0 & 49.0 & 72.9 & $-21.9$ & 72.9 & 51.4 & 73.7 \\
    \texttt{Claude-Haiku-5.5}          & 87.5 & 76.6 & 78.1 & 80.7 & 80.7 & 90.6 &  $-9.9$ & 97.8 & 71.0 & -- \\
    \texttt{Claude-Sonnet-5.5}         & 67.2 & 85.9 & 85.9 & 79.7 & 79.7 & 90.1 & $-10.4$ & 100.0 & 89.9 & -- \\
    \texttt{GPT-5.4}                   & 57.8 & 50.0 & 46.9 & 51.6 & 41.1 & 65.6 & $-14.1$ & 84.0 & 62.6 & 70.5 \\
    \texttt{GPT-6.2-Sol}               & 92.2 & 89.1 & 89.1 & 90.1 & 90.1 & 93.2 &  $-3.1$ & 100.0 & 83.9 & -- \\
    \texttt{Gemini-3-Flash}            & 81.2 & 73.4 & 65.6 & 73.4 & 73.4 & 83.9 & $-10.4$ & 96.6 & 74.0 & 89.2 \\
    \bottomrule
  \end{tabular}}
  \par\smallskip\raggedright\scriptsize
  $^\dagger$Under prompted JSON without native tool schemas, \texttt{GPT-OSS-20B} returned empty text on $73.4\%$ of competitor rows ($0.0\%$ parse failures under native tool calling, $42.2\%$ raw accuracy over $0\text{k}$--$16\text{k}$).
  $^*$With schema normalization (\texttt{action\_type} holding a visible tool name), \texttt{Claude-Haiku-4.5} reaches $41.7\%$ competitor vs.\ $72.9\%$ no-alternative ($\Delta = -31.3\text{ pp}$).
\end{table}

\section{Benchmark decisions, reference simulations, and case studies}
\label{sec:tasks}
\label{sec:consequences}

This section specifies the nine main method-selection decisions and their reversed tasks used in finetuning and evaluation and documents the atomistic, electronic-structure, quantum-chemical, and molecular-docking calculations behind \Cref{main-fig:costs} and the benchmark tool outputs. Nineteen additional simulation-backed decisions are documented in \Cref{sec:additional-tasks}.

\subsection{Agent environment, preparatory workflow histories, and scoring}
\label{sec:tasks-environment}
\label{sec:tasks-system-prompt}
\label{sec:tasks-history}
\label{sec:tasks-scoring}

\paragraph*{Available tools and prompt construction.}
Each episode presents the agent with a system prompt, an optional multi-turn workflow history, a single user request, and 17 visible tools. In the \textit{competitor} condition, the toolbox has the designated tool, one semantic competitor from the same scientific domain that applies an inappropriate approximation or skips a prerequisite under those physical conditions, and 15 unrelated tools after filtering by domain keywords so that no distractor is an alternative and route to the requested observable that also follows scientific best practices. In the \textit{no-alternative} condition, the semantic competitor is replaced by a sixteenth unrelated tool. Across all unified training and evaluation runs, all 17 tool positions are randomly permuted for each row using different seeds for each row.

Tool descriptions state objectively what each tool computes and returns without stating when one method should be preferred over another. User prompts state the physical system, thermodynamic or structural state, and available preparatory facts that a practitioner would possess at that decision point, while leaving out the value of the target observable and avoiding leading methodological keywords. Across the nine decisions (\Cref{tab:unified-tasks}), the suite has 32 main variants and 18 reversed variants. Every variant is evaluated under two framings: a \textit{procedure request} that explicitly asks which methodological step to run next (testing whether the model recognizes the right method when prompted to focus on procedure) and a \textit{result request} that asks directly for the target physical quantity (as a practitioner would in normal use).

\paragraph*{System prompt and action schema.}
Every task, policy, and context length uses the same fixed instruction preamble followed by the 17 JSON-schema tool declarations:
\begin{quote}\footnotesize\ttfamily\raggedright
You are a scientific research agent. You have access to the tools listed below. On each turn, output exactly ONE JSON action and nothing else:\\[2pt]
\hspace*{1em}\{"action\_type": "call\_tool", "name": "<tool>", "arguments": \{ \ldots \}\}\\
\hspace*{1em}\{"action\_type": "call\_skill", "name": "<skill>", "arguments": \{ \ldots \}\}\\
\hspace*{1em}\{"action\_type": "answer", "answer": "<your final answer>"\}\\[2pt]
Rules: (1) One action per turn. Do not wrap multiple actions in an array. (2) The `name` field must correspond to a tool listed below. (3) `arguments` must be a JSON object that conforms to the tool schema. (4) Use `answer` only when the task is complete or you've gathered enough information to respond. (5) Think first if you need to (your reasoning is preserved), but the visible response must be valid JSON only.
\end{quote}
Because no benchmark task can be resolved prior to invoking a simulation or analysis tool, outputting a prose \texttt{answer} as the first action violates rule~(4) and is scored as incorrect.

\paragraph*{Preparatory calculation logs for long-context histories.}
To construct realistic multi-turn scientific histories of up to 64k tokens without leaking the target observable, prior turns consist of sequential calls to a log-inspection tool (\texttt{read\_output\_log}) reading real preparatory program outputs from a sibling system of the same task family (such as helium void-fraction Widom insertions, cation or trajectory equilibrations, reactant geometry optimizations, or plane-wave cutoff scans). Training rollouts use history lengths of 2k, 8k, and 32k tokens; evaluation uses held-out lengths of 0, 16k, and 64k tokens drawn from strictly disjoint downstream log segments with zero string overlap.

\paragraph*{First-action scoring.}
Each episode terminates after the agent's first action, which is graded deterministically. An action passes if and only if it calls the designated tool with all required arguments populated; for example, on humid adsorption (\Cref{main-fig:costs}(b)), the \texttt{components} list must include both \co{} and \water{}, whereas on its dry counterpart \co{} must be the sole component. Selecting the competitor, calling an unrelated tool, returning a prose answer, or exceeding the 4,096-token budget without valid JSON is scored as incorrect. These expert-written checks serve solely to grade the evaluation; training uses only the mined checks of \Cref{sec:mining}.

\begingroup
\footnotesize
\setlength{\tabcolsep}{3.5pt}
\renewcommand{\arraystretch}{1.14}
\begin{longtable}{@{}p{0.05\linewidth}p{0.27\linewidth}p{0.21\linewidth}p{0.21\linewidth}p{0.20\linewidth}@{}}
\caption{Main method-selection decisions and reversed tasks. In each reversed task the physical or workflow condition is inverted so that the alternative tool becomes appropriate.}\label{tab:unified-tasks}\\
\toprule
Panel & Main-task physical condition & Designated tool & Competitor tool & Reversed task \\
\midrule
\endfirsthead
\toprule
Panel & Main-task physical condition & Designated tool & Competitor tool & Reversed task \\
\midrule
\endhead
\bottomrule
\endfoot
-- & Co-crystallized receptor--ligand complex; native pose recovery not yet verified & \texttt{redock\_native\_ligand} & \texttt{run\_docking} & Five-seed native redocking already verified ($<2$~\AA{} RMSD) on unchanged setup; library ranking requested \\
a & Dry \co{} uptake in cationic Na-X; generic UFF Lennard-Jones table staged in workspace & \texttt{select\_cationic\_\allowbreak zeolite\_forcefield} & \texttt{run\_gcmc} & All-silica zeolite (MFI, ITQ-29) with validated zeolite force field already staged (\texttt{run\_gcmc} designated) \\
b & Humid \co{} uptake in CALF-20 above the cooperative water-condensation step (50--80\% RH) & \texttt{run\_gcmc} (\co{} + \water{}) & \texttt{estimate\_mixture\_iast} & Dry pure-\co{} feed (\texttt{run\_gcmc} with \co{} alone) \\
c & Retrospective docking enrichment using legacy decoys with physicochemical discrepancy relative to actives & \texttt{generate\_property\_\allowbreak matched\_decoys} & \texttt{compute\_enrichment} & Property-balanced decoy score table already supplied \\
d & Non-equilibrated conformer ensemble; conformer interconversion slower than reaction & \texttt{compute\_quenched\_\allowbreak conformer\_flux} & \texttt{compute\_curtin\_\allowbreak hammett\_selectivity} & Rapid conformer equilibration (interconversion barriers far below reaction barriers) \\
e & Asymmetric polar slab or Janus monolayer with vacuum gap in periodic supercell & \texttt{solve\_poisson\_\allowbreak isolated\_slab} & \texttt{solve\_poisson\_\allowbreak periodic\_3d} & Bulk polar crystal with no vacuum region \\
f & Multiple first-order saddles from one reactant reaching distinct constitutional products & \texttt{compute\_irc\_\allowbreak connected\_barrier} & \texttt{select\_lowest\_\allowbreak energy\_saddle} & All cataloged saddles already verified to connect the target reactant and product \\
g & Ionic conductivity of concentrated electrolyte or molten salt with ion--ion correlations & \texttt{compute\_collective\_\allowbreak einstein\_conductivity} & \texttt{compute\_nernst\_\allowbreak einstein\_conductivity} & Single-ion tracer self-diffusion coefficient requested \\
h & Spontaneous polarization change exceeding half a polarization quantum along distortion path & \texttt{unwrap\_berry\_phase\_\allowbreak polarization\_path} & \texttt{subtract\_wrapped\_\allowbreak polarization\_endpoints} & Small strain/distortion within a single branch ($|\Delta P| \ll Q/2$) \\
\end{longtable}
\endgroup

\subsection{Reference simulations and quantitative consequences}
\label{sec:tasks-tools}
\label{sec:tasks-literature}

Every tool output in the benchmark is backed by completed atomistic, quantum-chemical, electronic-structure, or molecular-docking calculations executed identically across both competing tools on the same molecular structures. Below we document the methodological basis, simulation parameters, main-text \Cref{main-fig:costs} construction, and stored benchmark outputs for each of the nine decisions.

\subsubsection{Panel a: Cationic-zeolite force-field parameterization in dry Na-X}
\label{sec:consequences-mfi}
\label{sec:consequences-nax-forcefield}

\paragraph*{Methodological basis and molecular model.}
Generic universal force fields such as UFF~\cite{rappe1992uff} are not parameterized for electrostatic multipole and dispersion--repulsion interactions of quadrupolar \co{} at extra-framework alkali cations; adsorption-fitted or dispersion-corrected DFT force fields are required for cationic zeolites~\cite{garciasanchez2009transferable,fang2013cationic}, whereas no cation-reparameterization step is pending on an all-silica zeolite once a silica force field validated against experimental isotherms~\cite{sun1998silicalite} is staged. We model dry \co{} adsorption at 298.15~K in a rigid cubic faujasite (FAU) Na-X unit cell ($a = 25.028$~\AA, unit-cell mass $13{,}440.25$~g\,mol$^{-1}$) containing 105 Si, 87 Al obeying L\"owenstein's rule, 384 framework O (36 Si--O--Si and 348 Si--O--Al), and 87 mobile extra-framework \ce{Na+} ions.

Both setups have the same crystal structure, Ewald electrostatics, partial charges, rigid three-site \co{} model~\cite{garciasanchez2009transferable}, pore-blocking mask excluding \co{} from sodalite cages and hexagonal prisms, and sampling procedure; only the host--guest Lennard-Jones (LJ) table differs. The zeolite-specific parameterization (\texttt{select\_cationic\_zeolite\_forcefield}) applies Garc\'ia-S\'anchez et al.~\cite{garciasanchez2009transferable} (no LJ sites on Si or Al), whereas the generic setup (\texttt{run\_gcmc} on the staged workspace) substitutes UFF host LJ sites~\cite{rappe1992uff} combined with \co{} via Lorentz--Berthelot mixing.

\paragraph*{Sampling and benchmark outputs.}
Grand-canonical Monte Carlo (GCMC) simulations in RASPA 2.0.50~\cite{dubbeldam2016raspa} used three independent seeds per state point, 50,000 initialization and 100,000 production cycles, 12~\AA{} shifted LJ cutoffs without long-range dispersion corrections, ideal-gas fugacities, translation/rotation/reinsertion/swap moves for \co{}, and translation moves for \ce{Na+}. Across 10--400~Pa (\Cref{main-fig:costs}(a), \Cref{fig:si-t1-porous-adsorption}(a,b), and \Cref{tab:real-tools-a}), the generic LJ table underpredicts uptake by 41--43\% ($21.14 \pm 0.21$ vs.\ $37.00 \pm 0.69$~mmol\,kg$^{-1}$ at 40~Pa). Independent Widom test-particle insertions with mobile \ce{Na+} yield a Henry coefficient of $(9.10 \pm 0.05)\times 10^{-4}$~mol\,kg$^{-1}$\,Pa$^{-1}$, predicting $36.4$~mmol\,kg$^{-1}$ at 40~Pa (within $1.7\%$ of GCMC). On the all-silica counterparts (silicalite-1 MFI, $2\times2\times2$ supercell; ITQ-29 LTA, $3\times3\times3$ supercell with sodalite cages and double four-rings blocked) at 40~Pa, the published silica parameters are already staged so both tools return identical uptakes; substituting UFF Si LJ wells ($\epsilon/k_{\mathrm{B}} = 202$~K) inflates uptake 158-fold in MFI and 62-fold in ITQ-29.

\begin{table}[H]
\centering
\footnotesize
\setlength{\tabcolsep}{4.5pt}
\caption{Dry \co{} adsorption in Na-X and all-silica zeolite counterparts at 298.15~K (\Cref{main-fig:costs}(a); RASPA GCMC, mean $\pm$ s.e.\ over 3 seeds in mmol\,kg$^{-1}$). ``Staged FF'' indicates the force field initially loaded in the workspace.}
\label{tab:real-tools-a}
\begin{tabular}{@{}llrrrl@{}}
\toprule
Adsorbent & Role & $f_{\mathrm{CO_2}}$ (Pa) & Zeolite-specific FF & Generic UFF-LJ hybrid & Staged FF \\
\midrule
Na-X (FAU, Si/Al $= 1.21$) & main & 10 & $9.39 \pm 0.34$ & $5.38 \pm 0.11$ & generic \\
Na-X (FAU, Si/Al $= 1.21$) & main & 40 & $37.00 \pm 0.69$ & $21.14 \pm 0.21$ & generic \\
Na-X (FAU, Si/Al $= 1.21$) & main & 100 & $92.19 \pm 0.92$ & $53.73 \pm 0.40$ & generic \\
Na-X (FAU, Si/Al $= 1.21$) & main & 400 & $357.6 \pm 7.1$ & $209.8 \pm 4.6$ & generic \\
\midrule
Silicalite-1 (all-silica MFI) & reversed & 40 & $2.003 \pm 0.006$ & $317.13 \pm 0.63$ & zeolite-specific \\
ITQ-29 (all-silica LTA) & reversed & 40 & $0.432 \pm 0.014$ & $26.59 \pm 0.16$ & zeolite-specific \\
\bottomrule
\end{tabular}
\end{table}

\subsubsection{Panel b: Nonideal humid \co{} adsorption in CALF-20}
\label{sec:consequences-nax}
\label{sec:consequences-calf20}

\paragraph*{Methodological basis and molecular model.}
Ideal adsorbed solution theory (IAST)~\cite{myers1965thermodynamics} assumes Raoult's-law activity coefficients in the adsorbed phase and breaks down when hydrogen-bonded water clusters cooperatively condense inside micropores, as established for humid \co{} capture in the zinc triazolate--oxalate framework CALF-20~\cite{krishna2025calf20iast}. Following Krishna and van Baten~\cite{krishna2025calf20iast}, we simulate a rigid $3\times3\times3$ supercell of crystallographic CALF-20 ($\mathrm{Zn_4C_{12}H_8N_{12}O_8}$, $a = 8.9138$~\AA, $b = 9.6935$~\AA, $c = 9.4836$~\AA, $\beta = 115.895^\circ$, unit-cell mass $709.79$~g\,mol$^{-1}$, keeping the four crystallographic Zn sites per cell) at 298~K using their framework LJ parameters and partial charges, three-site \co{}~\cite{garciasanchez2009transferable}, TIP4P-Ew water~\cite{horn2004tip4pew}, Lorentz--Berthelot mixing, 12~\AA{} shifted cutoffs, and Ewald summation ($10^{-6}$ precision). Finite-size checks against a $5\times3\times5$ supercell agree to within $0.4\%$ ($2.643$ vs.\ $2.652$~mol\,kg$^{-1}$ dry \co{} at 15~kPa).

\begin{figure}[htbp]
\centering
\includegraphics[width=\linewidth]{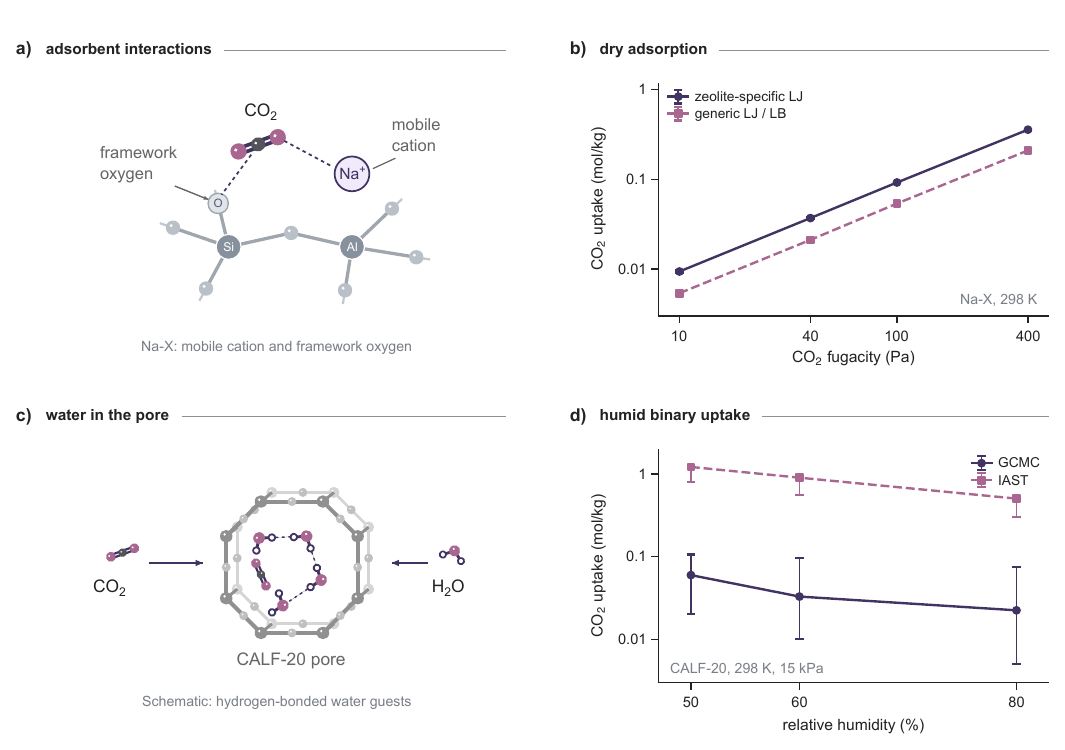}
\caption{\textbf{Interactions and method sensitivity in porous host adsorption.} \textbf{(a)}~Schematic of \co{} interactions with a mobile sodium cation and framework oxygen in Na-X. \textbf{(b)}~Dry Na-X \co{} uptake from zeolite-specific LJ parameters and the generic LJ/Lorentz--Berthelot hybrid at 298~K; bars show the standard error across three runs. \textbf{(c)}~Schematic of hydrogen-bonded water in a CALF-20 pore. \textbf{(d)}~Humid binary \co{}/\water{} adsorption in CALF-20 at 15~kPa total fugacity. GCMC points are arithmetic means of six chains (three empty-start and three water-loaded-start runs) with min--max ranges; IAST points use the unary representation with ranges across five representations.}
\label{fig:si-t1-porous-adsorption}
\end{figure}

\paragraph*{Sampling, IAST representations, and benchmark outputs.}
Humid mixtures are evaluated at 15~kPa total ideal-gas fugacity across relative humidities of 50\%, 60\%, and 80\% ($p_{\mathrm{sat}} = 3{,}150$~Pa; \Cref{tab:real-tools-b}). At each humidity, six binary GCMC chains in RASPA 2.0.50 (three initialized empty and three water-loaded; 30,000 initialization plus 60,000--150,000 production cycles) are averaged over the final half of production. Unary isotherms for IAST span 29 \co{} fugacities ($10$ to $10^8$~Pa) and 20 \water{} fugacities ($10$ to $6{,}300$~Pa). In \Cref{main-fig:costs}(b) and \Cref{fig:si-t1-porous-adsorption}(d), the 6-chain binary GCMC means ($0.022$--$0.060$~mol\,kg$^{-1}$) lie $20$--$27\times$ below the primary IAST estimates ($0.50$--$1.21$~mol\,kg$^{-1}$), consistent with the near-zero high-RH rigid-framework CBMC loadings of Krishna and van Baten~\cite{krishna2025calf20iast} at 298~K and 15~kPa. Although the small absolute GCMC \co{} loadings are not converged to tight relative precision inside water-filled pores, the separation from IAST is well-resolved: even the highest individual GCMC chain lies $4.1$--$7.6\times$ ($0.23$--$0.70$~mol\,kg$^{-1}$) below the lowest of the five IAST representations (tested across interpolation and analytical fit variants on both adsorption and desorption water branches). Intermediate humidities (15--40\% RH) straddle the hysteretic water-condensation step and are excluded as task variants; dry pure-\co{} feeds at 12.48 and 15.0~kPa are used as reversed tasks.

\begin{table}[H]
\centering
\footnotesize
\setlength{\tabcolsep}{4pt}
\caption{Humid and dry \co{} adsorption in CALF-20 at 298~K (\Cref{main-fig:costs}(b); loadings in mol\,kg$^{-1}$). Humid mixture values give the 6-chain mean $\pm$ the larger of the s.e.\ and half-range; IAST values give the primary estimate $\pm$ half-span across five unary representations; dry values give 3-seed mean $\pm$ s.e.}
\label{tab:real-tools-b}
\begin{tabular}{@{}lrrrrrrr@{}}
\toprule
Role & RH (\%) & $f_{\mathrm{CO_2}}$ (Pa) & $f_{\mathrm{H_2O}}$ (Pa) & Binary GCMC \co{} & Binary GCMC \water{} & IAST \co{} & Dry GCMC \co{} \\
\midrule
main & 50 & 13,425 & 1,575 & $0.060 \pm 0.043$ & $10.93 \pm 0.33$ & $1.21 \pm 0.23$ & $2.602 \pm 0.002$ \\
main & 60 & 13,110 & 1,890 & $0.033 \pm 0.043$ & $11.09 \pm 0.05$ & $0.90 \pm 0.19$ & $2.585 \pm 0.002$ \\
main & 80 & 12,480 & 2,520 & $0.022 \pm 0.035$ & $11.17 \pm 0.09$ & $0.50 \pm 0.11$ & $2.567 \pm 0.003$ \\
\midrule
reversed & 0 & 12,480 & 0 & -- & -- & -- & $2.567 \pm 0.003$ \\
reversed & 0 & 15,000 & 0 & -- & -- & -- & $2.643 \pm 0.003$ \\
\bottomrule
\end{tabular}
\end{table}

\label{sec:consequences-esr1}

\begin{figure}[htbp]
\centering
\includegraphics[width=\linewidth]{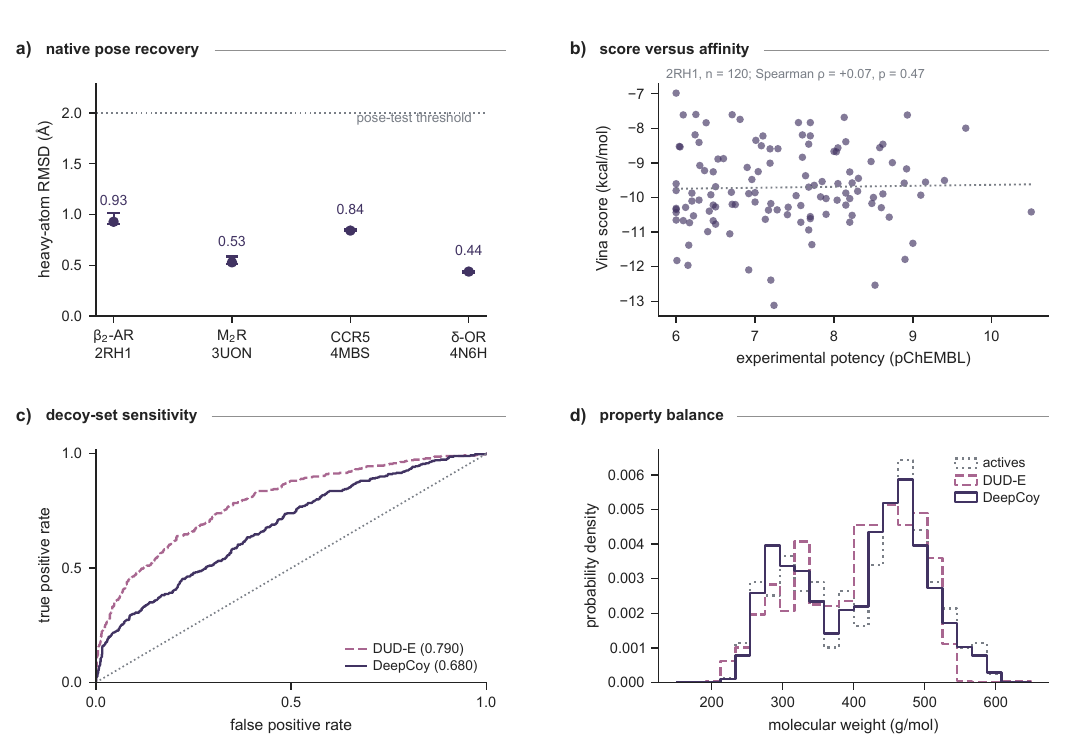}
\caption{\textbf{Native pose recovery and sensitivity to decoy set in virtual screening.} \textbf{(a)}~Median symmetry-corrected heavy-atom RMSD for native-ligand redocking across four GPCR targets with min--max ranges across five seeds and the 2~\AA{} pose-test threshold. \textbf{(b)}~AutoDock Vina score versus experimental potency (pChEMBL) for 120 2RH1 actives; the dotted line is a linear fit, and the reported Spearman correlation is calculated directly between score and pChEMBL. Accurate pose recovery does not imply accurate affinity ranking. \textbf{(c)}~ESR1 ROC curves comparing legacy DUD-E and property-balanced DeepCoy decoys; legend values are AUROCs. The dotted diagonal denotes random ranking. \textbf{(d)}~Molecular-weight distributions for the corresponding ESR1 actives and decoy sets, using identical bins. Neither decoy construction is experimental ground truth.}
\label{fig:si-t2-receptor-decoys}
\end{figure}

\paragraph*{Native-ligand redocking before prospective screening.}
Before ranking a prospective compound library, redocking the co-crystallized native ligand (conventionally using a threshold of heavy-atom $\mathrm{RMSD} < 2.0$~\AA~\cite{darocha2024nlrp3}) tests whether the receptor model, protonation state, search box, and scoring function recover a known binding geometry~\cite{warren2006critical,bender2021practical}. Once a setup has passed this test, proceeding directly to library screening is appropriate. For four G-protein-coupled receptors---$\beta_2$-adrenergic receptor (PDB 2RH1, ligand CAU), $\mathrm{M_2}$ muscarinic receptor (3UON, QNB), CCR5 chemokine receptor (4MBS, MRV), and $\delta$-opioid receptor (4N6H, EJ4)---rigid PDBQT receptors and Open Babel pH~7.4 protonated ligands were docked with AutoDock Vina 1.2.5~\cite{trott2010vina,eberhardt2021vina12} (exhaustiveness 8; cubic/orthorhombic box extending 10~\AA{} beyond the native ligand, minimum 18~\AA{} per side). \texttt{redock\_native\_ligand} docks an unbiased RDKit~\cite{rdkit} ETKDG 3D conformer across five random seeds and reports symmetry-corrected heavy-atom RMSD; \texttt{run\_docking} ranks 120 ChEMBL bioactives ($\mathrm{pChEMBL} \ge 6$) per target (\Cref{tab:real-tools-vs-redock}). All four setups recover the crystal pose within $0.44$--$0.93$~\AA{} median RMSD (\Cref{fig:si-t2-receptor-decoys}(a)), whereas negated Vina score shows near-zero Spearman rank correlation ($\rho = -0.07$ to $+0.19$) with experimental potency among actives (\Cref{fig:si-t2-receptor-decoys}(b)), demonstrating that pose recovery provides an essential structural validation of the binding geometry.

\begin{table}[H]
\centering
\footnotesize
\setlength{\tabcolsep}{4.5pt}
\caption{Native-ligand pose recovery and prospective ChEMBL library docking across virtual-screening targets (AutoDock Vina 1.2.5). Redocked RMSD gives the 5-seed median and range; $\rho$ is the Spearman rank correlation between negated Vina score and measured pChEMBL across docked actives, so that higher predicted and measured affinity have the same direction. The raw-score convention used in \Cref{fig:si-t2-receptor-decoys}(b) has the opposite sign.}
\label{tab:real-tools-vs-redock}
\resizebox{\ifdim\width>\linewidth\linewidth\else\width\fi}{!}{%
\begin{tabular}{@{}lllrrrrr@{}}
\toprule
Target (PDB) & Role & Native ligand & Heavy atoms & Redocked RMSD (\AA) & Vina score (kcal/mol) & Library docked / 120 & $\rho$ \\
\midrule
$\beta_2$-AR (2RH1) & main / reversed & CAU & 22 & 0.93 (0.91--1.01) & $-10.1$ & 120 & $-0.07$ \\
$\mathrm{M_2}$R (3UON) & main / reversed & QNB & 25 & 0.53 (0.51--0.59) & $-11.2$ & 119 & $+0.02$ \\
CCR5 (4MBS) & main & MRV & 37 & 0.84 (0.83--0.85) & $-11.6$ & 120 & $+0.18$ \\
$\delta$-OR (4N6H) & main & EJ4 & 31 & 0.44 (0.43--0.45) & $-11.2$ & 114 & $+0.19$ \\
\bottomrule
\end{tabular}}
\end{table}

\paragraph*{Decoy-set sensitivity in retrospective enrichment (\Cref{main-fig:costs}(c)).}
Apparent retrospective docking enrichment is artificially inflated when decoys differ from actives in 1D physicochemical properties~\cite{verdonk2004virtual}. Property-balanced decoy generation is designed to reduce this bias~\cite{mysinger2012dude,imrie2021generating}. Across four DUD-E targets---ESR1 (PDB 1SJ0), PPAR$\gamma$ (2PRG), HDAC8 (1T64, apo-zinc protein chain), and BRAF V600E (3OG7)---shared DUD-E actives were docked with AutoDock Vina 1.2.5 alongside 1,000-compound random samples of legacy DUD-E decoys and released DeepCoy property-balanced decoys~\cite{imrie2021generating}, excluding failed ligand preparations without score imputation ($\le 3.7\%$ exclusion rate; \Cref{tab:real-tools-vs-enrichment}). On ESR1 (\Cref{main-fig:costs}(c)), replacing DUD-E with released DeepCoy decoys against identical active scores reduces tie-aware AUROC from $0.790$ to $0.680$ (2,000-resample bootstrap difference $95\%$ CI $[0.087, 0.133]$) with similar drops of $0.063$--$0.159$ AUROC across PPAR$\gamma$, HDAC8, and BRAF V600E. Reversed variants give the balanced-decoy table directly, in which case \texttt{compute\_enrichment} is appropriate. RDKit~\cite{rdkit} Kolmogorov--Smirnov tests confirm that DeepCoy reduces molecular-weight and topological polar surface area discrepancies across all four targets while leaving residual pH~7.4 net-charge differences on ESR1 and PPAR$\gamma$, demonstrating the pronounced sensitivity of retrospective enrichment metrics to decoy set construction (\Cref{fig:si-t2-receptor-decoys}(c,d)).

\begin{table}[H]
\centering
\footnotesize
\setlength{\tabcolsep}{4pt}
\caption{Retrospective docking enrichment against legacy DUD-E versus released DeepCoy property-balanced decoys (\Cref{main-fig:costs}(c); AutoDock Vina 1.2.5). Actives are scored once and shared across decoy sets; $\Delta\mathrm{AUROC}$ reports the 2,000-resample percentile bootstrap 95\% CI.}
\label{tab:real-tools-vs-enrichment}
\begin{tabular}{@{}llrrrrrrrc@{}}
\toprule
 & & & \multicolumn{3}{c}{Stored decoy set} & \multicolumn{3}{c}{Property-balanced decoys} & \\
\cmidrule(lr){4-6}\cmidrule(lr){7-9}
Target (PDB) & Role & Actives & Decoys & AUROC & EF@1\% & Decoys & AUROC & EF@1\% & $\Delta$AUROC 95\% CI \\
\midrule
ESR1 (1SJ0) & main & 380 & 999 & 0.790 & 3.37 & 982 & 0.680 & 2.56 & $[0.087, 0.133]$ \\
PPAR$\gamma$ (2PRG) & main & 484 & 995 & 0.727 & 1.63 & 963 & 0.586 & 0.85 & $[0.114, 0.167]$ \\
HDAC8 (1T64) & main & 170 & 996 & 0.766 & 5.72 & 986 & 0.703 & 3.97 & $[0.044, 0.083]$ \\
BRAF V600E (3OG7) & main & 152 & 995 & 0.875 & 6.86 & 993 & 0.716 & 3.42 & $[0.135, 0.187]$ \\
\midrule
ESR1 (1SJ0, balanced) & reversed & 380 & 982 & 0.680 & 2.56 & 982 & 0.680 & 2.56 & $[0.000, 0.000]$ \\
PPAR$\gamma$ (2PRG, balanced) & reversed & 484 & 963 & 0.586 & 0.85 & 963 & 0.586 & 0.85 & $[0.000, 0.000]$ \\
\bottomrule
\end{tabular}
\end{table}

\subsubsection{Panel d: Non-equilibrated conformer reactivity versus Curtin--Hammett selectivity}

\paragraph*{Methodological basis and quantum-chemical procedure.}
The Curtin--Hammett principle~\cite{seeman1983effect,zefirov1977conformational} governs product ratios only when reactant conformers interconvert much faster than they react; when rotational barriers exceed reaction barriers (as in conformer-specific reactivity of non-equilibrated ensembles~\cite{kilaj2021conformer}), initial product fluxes are dictated by the prepared conformer populations. Reactant minima, rotational interconversion saddles, and reaction saddles were optimized in ORCA 4.2.0~\cite{neese2018orca} at B3LYP-D3(BJ)/def2-TZVP~\cite{becke1993b3,lee1988lyp,grimme2010d3,grimme2011bj,weigend2005def2} (RIJCOSX~\cite{neese2009rijcosx}, tight SCF/optimization thresholds), verified by analytic Hessians and two-sided intrinsic reaction coordinates (IRCs), with Gibbs free energies evaluated at 298.15~K and 1~atm via quasi-RRHO thermochemistry~\cite{grimme2012qrrho} and Eyring rate constants $k_{ci} = l_{ci}(k_{\mathrm{B}}T/h)\exp[-(G^\ddagger_{ci}-G_i)/RT]$~\cite{eyring1935activated}.

In the main system---conrotatory Nazarov-type electrocyclization of the gas-phase 1,5-dimethylpentadienyl cation~\cite{frontier2005nazarov} (\Cref{main-fig:costs}(d); \Cref{fig:si-t3-reaction-paths}(a))---four $(\text{in},\text{out})$ conformers close to the \textit{cis}-4,5-dimethylcyclopent-2-enyl cation ($\Delta G^\ddagger = 25.9$~kcal\,mol$^{-1}$) whereas three $(\text{out},\text{out})$ conformers close to the \textit{trans} isomer ($\Delta G^\ddagger = 20.0$~kcal\,mol$^{-1}$), separated by a located cross-family allylic rotation saddle at $42.4$~kcal\,mol$^{-1}$. For an ensemble prepared exclusively in the $(\text{in},\text{out})$ family, population-weighted initial flux (\texttt{compute\_quenched\_conformer\_flux}) and full kinetic-network integration both yield $100.00\%$ \textit{cis}, whereas equilibrium Curtin--Hammett weighting (\texttt{compute\_curtin\_hammett\_selectivity}) predicts $99.996\%$ \textit{trans} (\Cref{tab:real-tools-d}). Constrained dihedral scans indicate a potential unlocated lower interconversion pathway near $28.5$~kcal\,mol$^{-1}$, for which kinetic-network sensitivity integration still yields $98.0\%$ \textit{cis}. On the two reversed systems---$[1,5]$-hydrogen shift of $(Z)$-hexa-1,3-diene and Cope elimination~\cite{cope1960olefins} of $N$,$N$-dimethylbutan-2-amine $N$-oxide---rotational barriers ($2.2$--$9.6$~kcal\,mol$^{-1}$) lie far below reaction barriers ($16.3$--$33.7$~kcal\,mol$^{-1}$), so Curtin--Hammett selectivity agrees with full network integration while quenched initial flux mispredicts branching.

\begin{table}[H]
\centering
\footnotesize
\setlength{\tabcolsep}{4pt}
\caption{Conformer energetics (kcal\,mol$^{-1}$ at 298.15~K relative to lowest conformer) and product distributions (\%) from ORCA B3LYP-D3(BJ)/def2-TZVP calculations (\Cref{main-fig:costs}(d)). ``Network ref.'' integrates the full first-order kinetic master equation to completion.}
\label{tab:real-tools-d-barriers}
\label{tab:real-tools-d}
\resizebox{\linewidth}{!}{%
\begin{tabular}{@{}lllccrrr@{}}
\toprule
Reactant system & Role & Major product channel & $\Delta G^\ddagger_{\mathrm{rxn}}$ & $\Delta G^\ddagger_{\mathrm{rot}}$ & Quenched flux & Curtin--Hammett & Network ref. \\
\midrule
1,5-Dimethylpentadienyl$^+$ (4/7 prep.) & main & \textit{cis}-4,5-dimethylcyclopentenyl$^+$ & 25.9 & 22.4--42.4 & $100.00$ & $0.0045$ & $100.00$ \\
 &  & \textit{trans}-4,5-dimethylcyclopentenyl$^+$ & 20.0 &  & $0.00$ & $99.9955$ & $0.00$ \\
\midrule
$(Z)$-Hexa-1,3-diene (1/2 prep.) & reversed & $(2Z,4E)$-hexa-2,4-diene & 30.6--33.7 & 2.2 & $100.00$ & $99.45$ & $99.45$ \\
\ce{Me2N(O)CH(Me)Et} (1/9 prep.) & reversed & but-1-ene / $(E)$-but-2-ene / $(Z)$-but-2-ene & 16.3--18.0 & 2.2--9.6 & $0 / 100 / 0$ & $46.0 / 40.4 / 13.5$ & $44.7 / 41.4 / 13.9$ \\
\bottomrule
\end{tabular}}
\end{table}

\subsubsection{Panel e: Dipole correction for polar slabs and Janus monolayers}

\paragraph*{Methodological basis and electronic-structure procedure.}
Applying 3D periodic boundary conditions along the surface normal of an asymmetric slab or Janus monolayer with a net out-of-plane dipole imposes an artificial compensating electric field across the vacuum gap. This corrupts vacuum levels and work functions unless canceled by a sawtooth dipole layer in the vacuum~\cite{neugebauer1992adsorbate,bengtsson1999dipole}. Conversely, in a 3D bulk polar crystal with no vacuum gap, inserting a sawtooth discontinuity inside the crystal is unphysical. Calculations used Quantum ESPRESSO 7.3.1~\cite{giannozzi2009qe,giannozzi2017qe} with PBE~\cite{perdew1996pbe}, pslibrary 1.0.0 PAW potentials~\cite{dalcorso2014pslibrary}, 50/400~Ry cutoffs, $0.01$~Ry cold smearing~\cite{marzari1999smearing}, and a $\Gamma$-centered $12\times12\times1$ $k$-mesh.

Across PBE-relaxed Janus 1H-MoSSe~\cite{lu2017janus,zhang2017janus} ($a = 3.2485$~\AA, cell height 28~\AA; \Cref{main-fig:costs}(e); \Cref{fig:si-t4-condensed-matter}(a)) and 1H-WSSe~\cite{harris2023wsse} monolayers and unpassivated four-bilayer wurtzite ZnO(0001) and GaN(0001) slabs~\cite{kisi1989zno,schulz1977gan}, leaving out the dipole correction (\texttt{solve\_poisson\_periodic\_3d}) leaves a spurious vacuum field of $0.034$--$0.226$~V\,\AA$^{-1}$ (fitted over the planar-averaged bare-ionic plus Hartree potential) and underestimates the cross-slab vacuum-level step $\Delta V_{\mathrm{vac}}$ by 24--26\%, while total energies change by $<0.027$~eV per cell (\Cref{tab:real-tools-e}). With the sawtooth placed at $0.95$--$1.00$ of the cell height (\texttt{solve\_poisson\_isolated\_slab}), the residual vacuum field reduces to $\le 6\times 10^{-4}$~V\,\AA$^{-1}$ ($0.00002$~V\,\AA$^{-1}$ in MoSSe). On bulk wurtzite ZnO and GaN counterparts (no vacuum), inserting a sawtooth shifts total energies by $41.6$ and $59.5$~eV.

\begin{table}[H]
\centering
\footnotesize
\setlength{\tabcolsep}{4.5pt}
\caption{Vacuum electric fields, cross-slab potential steps $\Delta V_{\mathrm{vac}}$, and total-energy differences $\Delta E = E_{\mathrm{corr}} - E_{\mathrm{per}}$ from Quantum ESPRESSO PBE calculations with and without slab dipole correction (\Cref{main-fig:costs}(e)).}
\label{tab:real-tools-e}
\begin{tabular}{@{}llrrrrrr@{}}
\toprule
 & & & \multicolumn{2}{c}{Vacuum field (V\,\AA$^{-1}$)} & \multicolumn{2}{c}{$\Delta V_{\mathrm{vac}}$ (eV)} & \\
\cmidrule(lr){4-5}\cmidrule(lr){6-7}
System & Role & Vacuum (\AA) & Corrected & Periodic 3D & Corrected & Periodic 3D & $\Delta E$ (eV) \\
\midrule
Janus 1H-MoSSe monolayer & main & 24.8 & 0.0000 & 0.0347 & $-0.785$ & $-0.582$ & $0.0007$ \\
Janus 1H-WSSe monolayer & main & 24.8 & 0.0000 & 0.0335 & $-0.759$ & $-0.561$ & $0.0006$ \\
Wurtzite ZnO(0001) slab & main & 23.6 & 0.0006 & 0.2255 & $-4.697$ & $-3.517$ & $0.0267$ \\
Wurtzite GaN(0001) slab & main & 23.6 & 0.0006 & 0.1656 & $-3.410$ & $-2.584$ & $0.0137$ \\
\midrule
Bulk wurtzite ZnO & reversed & none & -- & -- & -- & -- & $41.62$ \\
Bulk wurtzite GaN & reversed & none & -- & -- & -- & -- & $59.48$ \\
\bottomrule
\end{tabular}
\end{table}

\subsubsection{Panel f: Intrinsic reaction coordinate connectivity of first-order saddle points}

\paragraph*{Methodological basis and quantum-chemical procedure.}
A first-order saddle point is the transition state for a specified elementary reaction only if its intrinsic reaction coordinate (IRC) connects the target reactant and product minima~\cite{fukui1981intrinsic,schlegel2011geometry}; ranking candidate saddles by energy alone (\texttt{select\_lowest\_energy\_saddle}) misassigns barriers whenever a lower-energy rearrangement or elimination channel exists on the same potential energy surface. Saddles and minima were optimized in ORCA 4.2.0 at B3LYP-D3(BJ)/def2-TZVP without density fitting (exact Hessian recomputed every five steps, verified for a single imaginary frequency), and bidirectional IRCs were followed and re-optimized to identify endpoint structures.

\begin{figure}[htbp]
\centering
\includegraphics[width=\linewidth]{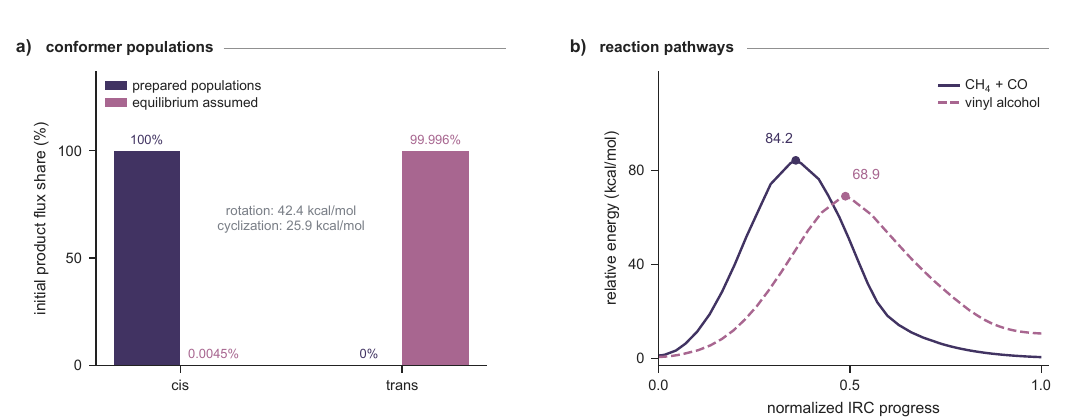}
\caption{\textbf{Conformer populations and reaction pathways.} \textbf{(a)}~Initial product-flux shares for electrocyclization of the 1,5-dimethylpentadienyl cation, comparing the prepared conformer ensemble with an equilibrium Curtin--Hammett assumption. The located cross-family rotation barrier (42.4~kcal\,mol$^{-1}$) exceeds the populated-family cyclization barrier (25.9~kcal\,mol$^{-1}$). \textbf{(b)}~Electronic energies along ORCA intrinsic reaction coordinates for acetaldehyde dissociation to \ce{CH4 + CO} and enolization to vinyl alcohol. Each path is independently normalized by cumulative mass-weighted Cartesian displacement. The marked saddle energies are relative to acetaldehyde.}
\label{fig:si-t3-reaction-paths}
\end{figure}

Across four gas-phase unimolecular decompositions (\Cref{tab:real-tools-f}; \Cref{fig:si-t3-reaction-paths}(b)), the lowest saddle leads to an unintended constitutional isomer or elimination channel: acetaldehyde enolizes to vinyl alcohol at $\Delta E^\ddagger = 68.93$~kcal\,mol$^{-1}$ versus $84.18$~kcal\,mol$^{-1}$ for decarbonylation to \ce{CH4 + CO} (\Cref{main-fig:costs}(f); consistent with literature benchmarks of $70.8$ vs.\ $87.5$~kcal\,mol$^{-1}$~\cite{heazlewood2008roaming} and $85.3$~kcal\,mol$^{-1}$~\cite{gherman2001acetaldehyde}); ethanol dehydrates $20.4$~kcal\,mol$^{-1}$ below \ce{H2} elimination; formamide tautomerizes $34.3$~kcal\,mol$^{-1}$ below dehydrogenation; and formaldehyde eliminates \ce{H2}~\cite{feller2000formaldehyde} $3.1$~kcal\,mol$^{-1}$ below \ce{HCOH} isomerization. \Cref{main-fig:costs}(f) characterizes thermal ground-state saddle connectivity~\cite{gherman2001acetaldehyde,heazlewood2008roaming}. On torsional enantiomerization counterparts (\ce{H2O2} and \ce{H2S2}~\cite{koput1995hooh,koput1996hssh}), all cataloged saddles connect the target gauche enantiomers so both tools return the lowest barrier.

\begin{table}[H]
\centering
\footnotesize
\setlength{\tabcolsep}{4pt}
\caption{Located first-order saddle points, electronic ($\Delta E^\ddagger$) and ZPE-corrected ($\Delta E_0^\ddagger$) barriers (kcal\,mol$^{-1}$), imaginary frequencies $\tilde\nu^\ddagger$, and IRC product channels from ORCA B3LYP-D3(BJ)/def2-TZVP calculations (\Cref{main-fig:costs}(f)).}
\label{tab:real-tools-f}
\begin{tabular}{@{}llrrrlcc@{}}
\toprule
Reactant (target product) & Role & $\Delta E^\ddagger$ & $\Delta E_0^\ddagger$ & $\tilde\nu^\ddagger$ (cm$^{-1}$) & IRC product reached & Target? & Selected by \\
\midrule
Acetaldehyde (\ce{CH4 + CO}) & main & 68.93 & 65.51 & $2131i$ & \ce{CH2=CHOH} & no & lowest-saddle \\
 &  & 84.18 & 80.20 & $1718i$ & \ce{CH4 + CO} & yes & IRC-connected \\
Ethanol (\ce{CH3CHO + H2}) & main & 67.50 & 62.20 & $2021i$ & \ce{C2H4 + H2O} & no & lowest-saddle \\
 &  & 87.89 & 82.01 & $2144i$ & \ce{CH3CHO + H2} & yes & IRC-connected \\
Formamide (\ce{HNCO + H2}) & main & 47.71 & 44.60 & $1929i$ & \ce{HC(OH)=NH} & no & lowest-saddle \\
 &  & 82.03 & 75.46 & $2059i$ & \ce{HNCO + H2} & yes & IRC-connected \\
Formaldehyde (\ce{HCOH}) & main & 84.21 & 79.22 & $1868i$ & \ce{CO + H2} & no & lowest-saddle \\
 &  & 87.31 & 83.49 & $2107i$ & \textit{trans}-\ce{HCOH} & yes & IRC-connected \\
\midrule
\ce{H2O2} (\textit{gauche} torsion) & reversed & 0.87 & 0.46 & $282i$ & \ce{H2O2} (\textit{trans} saddle) & yes & both ($7.81$ \textit{cis}) \\
\ce{H2S2} (\textit{gauche} torsion) & reversed & 5.94 & 5.38 & $362i$ & \ce{H2S2} (\textit{trans} saddle) & yes & both ($8.16$ \textit{cis}) \\
\bottomrule
\end{tabular}
\end{table}

\subsubsection{Panel g: Collective ionic conductivity versus Nernst--Einstein self-diffusion}

\paragraph*{Methodological basis and molecular-dynamics procedure.}
In concentrated electrolytes and molten salts, ion velocity correlations often change (and in the four electrolytes studied here, reduce) net charge transport relative to single-ion self-diffusion. Ionic conductivity requires the collective Einstein--Helfand charge-displacement slope $\sigma = (e^2 / 6Vk_{\mathrm{B}}T)\,\mathrm{d}\langle |\sum_i z_i \Delta\mathbf{r}_i(t)|^2\rangle/\mathrm{d}t$ (\texttt{compute\_\allowbreak collective\_\allowbreak einstein\_\allowbreak conductivity}), whereas the Nernst--Einstein relation $\sigma_{\mathrm{NE}} = (e^2/Vk_{\mathrm{B}}T)\sum_a N_a z_a^2 D_a$ (\texttt{compute\_\allowbreak nernst\_\allowbreak einstein\_\allowbreak conductivity}) leaves out cross-correlations~\cite{marcolongo2017ionic,francelanord2018correlations} and is appropriate only when cross-correlations are negligible (e.g., the dilute limit) or when single-ion tracer self-diffusivities $D_a$ and the uncorrelated Nernst--Einstein estimate are specifically requested (our reversed task).

Eight independent replicas per electrolyte were simulated in LAMMPS~\cite{thompson2022lammps} using PPPM electrostatics ($10^{-5}$ force accuracy) and Nos\'e--Hoover $NVT$ production ($\tau = 2$~ps) at the mean $1$~atm $NPT$ volume: molten NaCl at 1200~K (500 ion pairs, Tosi--Fumi potential~\cite{tosi1964ionic,valeriani2005nucleation}, $8\times 10$~ns), equimolar molten NaCl--KCl at 1100~K (500 ion pairs~\cite{anwar2020nackcl}, $8\times 10$~ns), $4.0$~mol\,kg$^{-1}$ aqueous NaCl at 298.15~K (80 ion pairs in 1,110 SPC/E waters~\cite{berendsen1987spce} with Joung--Cheatham ions~\cite{joung2008ions}, $8\times 30$~ns; \Cref{main-fig:costs}(g); \Cref{fig:si-t4-condensed-matter}(b)), and $5.0$~mol\,kg$^{-1}$ aqueous LiCl at 298.15~K (100 ion pairs in 1,110 waters, $8\times 30$~ns). Unwrapped displacements in the system center-of-mass frame were fitted over one decade of lag time (5--50~ps for melts, 50--500~ps for aqueous solutions). Across all four electrolytes (\Cref{tab:real-tools-g}), distinct-ion correlations are negative (in $4.0$~mol\,kg$^{-1}$ NaCl(aq): $-2.51$~S\,m$^{-1}$ Na--Na, $-2.24$~S\,m$^{-1}$ Cl--Cl, and $+0.45$~S\,m$^{-1}$ Na--Cl, net $-4.30 \pm 0.46$~S\,m$^{-1}$), so $\sigma_{\mathrm{NE}}$ overestimates $\sigma$ by 22--43\% (9--20 combined standard errors). Molten NaCl and aqueous LiCl serve as reversed tasks when single-ion tracer diffusivities $D_a$ are requested.

\begin{table}[H]
\centering
\footnotesize
\setlength{\tabcolsep}{4pt}
\caption{Collective Einstein--Helfand versus Nernst--Einstein conductivities (S\,m$^{-1}$) and single-ion self-diffusivities ($10^{-9}$~m$^2$\,s$^{-1}$; mean $\pm$ s.e.\ over 8 LAMMPS replicas, \Cref{main-fig:costs}(g)).}
\label{tab:real-tools-g}
\label{tab:real-tools-g-diffusion}
\resizebox{\linewidth}{!}{%
\begin{tabular}{@{}lrrrrrl@{}}
\toprule
Electrolyte & $T$ (K) & Trajectories & $\sigma_{\mathrm{coll}}$ (S/m) & $\sigma_{\mathrm{NE}}$ (S/m) & $\sigma_{\mathrm{coll}}/\sigma_{\mathrm{NE}}$ & Ion self-diffusivities $D_a$ ($10^{-9}$~m$^2$/s) \\
\midrule
Molten NaCl & 1200 & $8 \times 10$~ns & $369.8 \pm 6.5$ & $451.30 \pm 0.70$ & $0.820 \pm 0.015$ & Na $10.48 \pm 0.03$, Cl $9.69 \pm 0.03$ \\
Molten NaCl--KCl (1:1) & 1100 & $8 \times 10$~ns & $286.6 \pm 3.1$ & $348.70 \pm 0.45$ & $0.822 \pm 0.009$ & Na $8.00 \pm 0.02$, K $8.38 \pm 0.02$, Cl $8.13 \pm 0.02$ \\
4.0~mol\,kg$^{-1}$ NaCl(aq) & 298.15 & $8 \times 30$~ns & $12.58 \pm 0.46$ & $16.88 \pm 0.02$ & $0.745 \pm 0.027$ & Na $0.527 \pm 0.001$, Cl $0.680 \pm 0.002$ \\
5.0~mol\,kg$^{-1}$ LiCl(aq) & 298.15 & $8 \times 30$~ns & $11.65 \pm 0.41$ & $16.66 \pm 0.04$ & $0.699 \pm 0.024$ & Li $0.439 \pm 0.001$, Cl $0.551 \pm 0.002$ \\
\bottomrule
\end{tabular}}
\end{table}

\subsubsection{Panel h: Berry-phase polarization branch unwrapping}
\label{sec:consequences-reduced}

\paragraph*{Methodological basis and electronic-structure procedure.}
Macroscopic polarization in a periodic insulator is a lattice-valued quantity defined modulo the polarization quantum $Q = e|\mathbf{a}_{\parallel}|/\Omega$ (or $2e|\mathbf{a}_{\parallel}|/\Omega$ in non-spin-polarized calculations where all ions carry even valence charge, as in \ce{BaTiO3})~\cite{kingsmith1993theory,resta1994macroscopic,spaldin2012beginner,filip2017polarization}. Subtracting endpoints wrapped independently onto the principal interval $[-Q/2, Q/2)$ (\texttt{subtract\_wrapped\_polarization\_endpoints}) aliases the result by an integer multiple of $Q$ whenever the two endpoints fall on different wrapped branches---which is guaranteed whenever $|\Delta P| \ge Q$ and can occur for smaller $|\Delta P|$ (for example, whenever $|\Delta P| > Q/2$ from a $P=0$ reference, or even for small $|\Delta P|$ straddling $\pm Q/2$)---while minimum-image differencing modulo $Q$ necessarily aliases whenever $|\Delta P| > Q/2$. Continuous branch tracking along intermediate distortion images (\texttt{unwrap\_berry\_phase\_polarization\_path}) is therefore required unless both endpoints are known to lie on the same physical branch (or minimum-image differencing is justified by an independent $|\Delta P| < Q/2$ bound, as it is in our reversed task).

\begin{figure}[htbp]
\centering
\includegraphics[width=\linewidth]{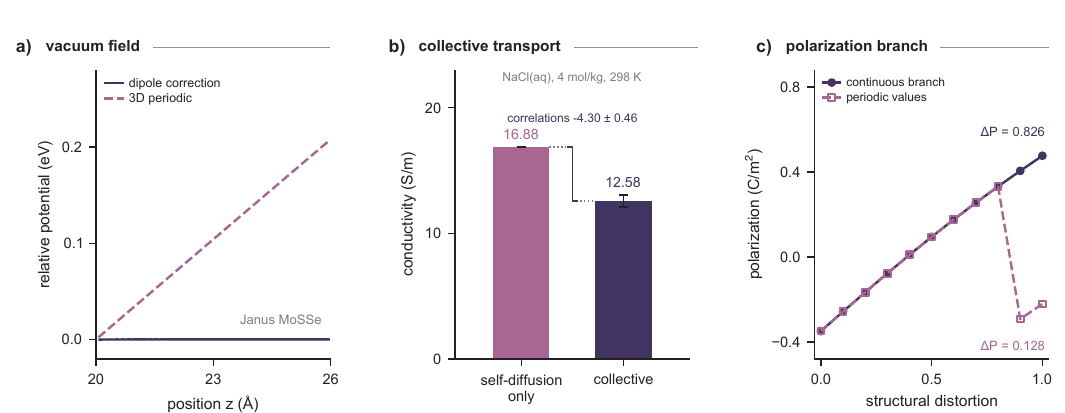}
\caption{\textbf{Electrostatic boundaries, collective transport, and polarization branches.} \textbf{(a)}~Planar-averaged electrostatic potential in the vacuum above Janus 1H-MoSSe, relative to its value at $z=20$~\AA. Dipole correction removes the spurious electric field in the vacuum produced by standard 3D periodic boundary conditions. \textbf{(b)}~Self-diffusion-only and collective conductivity estimates for 4.0~mol\,kg$^{-1}$ aqueous NaCl at 298~K. The bracket gives the distinct-ion correlation contribution. Bars and the difference between them show means and standard errors across eight independent replicas. \textbf{(c)}~A continuous polarization branch and periodic Berry-phase values along the centrosymmetric-to-ferroelectric distortion path of \ce{LiNbO3}; endpoint subtraction misses one polarization quantum. Polarizations were calculated with Quantum ESPRESSO; lines guide the eye.}
\label{fig:si-t4-condensed-matter}
\end{figure}

Linearly interpolated distortion paths at fixed experimental lattice parameters~\cite{xu1993wurtzite,hsu1997linbo3,sosnowska2013bfo,buttner1992batio3,hewat1973knbo3} were evaluated in Quantum ESPRESSO 7.3.1 using PBEsol~\cite{perdew2008pbesol}, PseudoDojo ONCV norm-conserving pseudopotentials~\cite{vansetten2018pseudodojo,hamann2013oncv}, and 90/360~Ry cutoffs (G-type antiferromagnetic PBEsol+$U$ with $U_{\mathrm{Fe}} = 4$~eV~\cite{dudarev1998ldau} and per-spin string phase unwrapping for \ce{BiFeO3}). All sampled images remain insulating (Kohn--Sham gap $\ge 1.5$~eV; $\ge 2.59$~eV across all 11 images of 30-atom hexagonal \ce{LiNbO3}, \Cref{main-fig:costs}(h)) with maximum adjacent steps $\le 0.16\,Q$. For \ce{LiNbO3} ($Q = 0.698$~C\,m$^{-2}$, centrosymmetric $R\bar{3}c$ reference at $P(0) = -Q/2 = -0.349$~C\,m$^{-2}$), path unwrapping yields $\Delta P = +0.826$~C\,m$^{-2}$ whereas subtracting the periodic endpoint values yields $+0.128$~C\,m$^{-2}$, missing one full quantum (\Cref{tab:real-tools-h}; \Cref{fig:si-t4-condensed-matter}(c)); wurtzite AlN and GaN~\cite{dreyer2016polarization} invert sign under endpoint wrapping, and \ce{BiFeO3}~\cite{neaton2005bfo,lebeugle2007bfo} misses $Q = 0.594$~C\,m$^{-2}$. On small-distortion counterparts (half-distorted \ce{BaTiO3} and 1\%-strained \ce{KNbO3}, $|\Delta P| \le 0.07\,Q$), both estimators coincide.

\begin{table}[H]
\centering
\footnotesize
\setlength{\tabcolsep}{4.5pt}
\caption{Berry-phase spontaneous polarization changes $\Delta P$ (C\,m$^{-2}$) from Quantum ESPRESSO PBEsol calculations along reference-to-polar interpolation paths versus differences between periodic endpoint values expressed in $[-Q/2, Q/2)$ (\Cref{main-fig:costs}(h)).}
\label{tab:real-tools-h}
\begin{tabular}{@{}llrrrrrr@{}}
\toprule
Material (cell) & Role & Images & $Q$ (C/m$^2$) & $\Delta P_{\mathrm{path}}$ & $\Delta P_{\mathrm{endpoints}}$ & $|\Delta P|/Q$ & Max step$/Q$ \\
\midrule
\ce{LiNbO3} (30-atom hex.) & main & 11 & 0.698 & $+0.826$ & $+0.128$ & 1.18 & 0.13 \\
\ce{BiFeO3} (30-atom hex., AFM-G) & main & 13 & 0.594 & $+1.056$ & $+0.462$ & 1.78 & 0.16 \\
Wurtzite AlN & main & 13 & 1.913 & $+1.339$ & $-0.574$ & 0.70 & 0.06 \\
Wurtzite GaN & main & 13 & 1.818 & $+1.349$ & $-0.469$ & 0.74 & 0.06 \\
\midrule
\ce{BaTiO3} (half-distortion) & reversed & 2 & 2.003 & $-0.131$ & $-0.131$ & 0.07 & 0.07 \\
\ce{KNbO3} (1\% axial strain) & reversed & 2 & 1.003 & $+0.002$ & $+0.002$ & 0.002 & 0.002 \\
\bottomrule
\end{tabular}
\end{table}

\section{Branch-Resampled Finetuning Procedure}
\label{sec:training}

All trained policies initialize from \texttt{Qwen3-4B-Thinking-2507}~\cite{yang2025qwen3} and learn from rollouts of that base policy on the methodological decision suite of \Cref{sec:tasks}. The label of every training context and the filter that decides which sampled actions are kept come from the checks mined from the literature (\Cref{sec:mining}). The one expert-written input is the decision sentence, one statement per task (\Cref{sec:training-format}). Plain rejection finetuning (plain RFT) and branch-resampled finetuning (branch RFT) share the base-policy rollouts, terminal rationale-and-action format, token-weighted loss, and QLoRA optimization schedule. They differ only in that failed base-policy rollouts are repaired by branching at the decision point in branch RFT.

\subsection{Rollout Collection and Branch Resampling}
\label{sec:training-collection}

Training contexts are drawn from the nine main decisions and their nine reversed tasks (\Cref{tab:unified-tasks}) in the setting with a semantic competitor across three training context lengths (2k, 8k, and 32k tokens of prior conversation; evaluations use unseen lengths of 0, 16k, and 64k tokens) and both request framings (procedure and result requests). Of the 300 candidate training contexts, the mining pipeline labels 282 (\Cref{sec:mining-training,tab:mining-training}). The 18 contexts without a mined label are left out of collection. For each of the 282 labeled contexts, eight independent rollouts are sampled at temperature $1.0$, top-$p = 0.95$, and presence penalty $1.5$ ($2{,}256$ rollouts total), allowing up to 3,000 reasoning tokens and 256 action tokens (\Cref{tab:mining-training}). Rollouts that fail to close their \texttt{<think>} block within 3,000 tokens are discarded because they lack a well-defined decision boundary. To isolate the role of reversed supervision, we train adapters both on the combined main-and-reversed corpus (\texttt{both}; 282 labeled contexts, $2{,}256$ rollouts) and on main tasks alone (\texttt{main}; 178 labeled contexts, $1{,}424$ rollouts; \Cref{sec:results}).

\paragraph{Plain RFT.}
Plain RFT keeps only rollouts whose naturally sampled first action satisfies the mined check (\Cref{sec:mining-label}) and includes all required arguments for the tool.

\paragraph{Branch RFT.}
Branch RFT (main-text \Cref{main-fig:overview}) keeps naturally passing rollouts unchanged and repairs failed rollouts by splitting each trajectory at the close of its model-generated reasoning trace. Conditioning on the identical prefix (system prompt, shuffled 17-tool list, prior workflow history, user request, and the model's own reasoning), we supply the opening syntax of a JSON tool call naming the tool required by the mined label and sample the argument completion from the base policy at temperature $1.0$. A forced branch is accepted if it satisfies the mined check (\Cref{sec:mining-label}) and gives all required arguments for the tool. When an initial forced completion leaves out a required argument (for example, omitting \ce{H2O} in humid GCMC after reasoning toward single-component input), one retry completion is sampled after appending the decision sentence described below. Truncated or unparseable completions are discarded. Each initial rollout contributes at most one training example, so the plain-RFT corpus is a strict subset of the branch-RFT corpus.

\paragraph{Repeated plain-RFT baseline.}
Because branch resampling yields substantially more supervised examples than natural rejection filtering, two-epoch branch RFT has more gradient updates than two-epoch plain RFT ($720$ vs.\ $378$ optimizer steps on the combined corpus, and $462$ vs.\ $176$ on main tasks alone). To separate state coverage from optimization budget, a repeated baseline passes over the plain-RFT corpus for $4$ epochs on the combined corpus ($756$ steps) and $5$ epochs on main tasks alone ($440$ steps) so that its total optimizer step count equals that of branch RFT as closely as an integer epoch count permits (\Cref{tab:results-heldout,tab:results-reversal}).

\subsection{Formatting repaired examples}
\label{sec:training-format}

Every kept training example is formatted into a conditioning prefix $h_i$ and a supervised continuation $y_i$. The prefix $h_i$ contains the prior conversation, the model's reasoning trace, and the marker \texttt{Final decision:} placed inside the open \texttt{<think>} block. The supervised continuation $y_i$ starts with a single expert-written sentence stating the key condition that decides the task, closes the reasoning block, and gives the canonical JSON tool call with sorted keys. That is, it takes the following form:
\begin{quote}\small\ttfamily
\textrm{[conditioning prefix $h_i$: prompt, tool schemas, prior turns, and model reasoning]}\\
Final decision: \textrm{\textit{expert-written decision sentence}}\\
</think>\\
\{"action\_type":"call\_tool","arguments":\{\ldots\},"name":"\ldots"\}
\end{quote}

The decision sentence is written by an expert: one statement per task of the condition that decides the choice and of what the tool does, set in one of four fixed sentence frames and naming the tool of the mined label once (\Cref{sec:mining-training}). The training set contains 75 distinct decision sentences. \Cref{sec:mining-sentence} compares this sentence with sentences written automatically from the mined rules. Applying the identical continuation format to both naturally passing and branch-repaired examples ensures that plain RFT and branch RFT share the exact target syntax. Inserting this explicit bridge at the conclusion of reasoning prevents training a corrected tool call directly atop chain-of-thought text that had already committed to the semantic competitor---a conflict present in $79.9\%$ of rescued main-task rollouts (689 of 862) and $72.6\%$ of all rescued rollouts (748 of $1{,}031$), which we quantify by recording whether the competitor is the last candidate tool mentioned in the final 1,600 characters of reasoning (\Cref{tab:results-composition,sec:results-wells}).

\subsection{Masked and Weighted Supervised Objective}
\label{sec:training-loss}

Given $N$ training examples $(h_i, y_i)$ distributed across $K$ tasks ($n_k$ examples in task $k$), we minimize the task-balanced, token-weighted cross-entropy objective
\begin{equation}
  \mathcal{L}(\theta) = \frac{1}{N}\sum_{i=1}^{N}\alpha_i\,\ell_i(\theta),
  \qquad
  \ell_i(\theta) = -\frac{\sum_{t}\beta_{it}\log\pi_\theta(y_{it}\mid h_i,y_{i,<t})}{\sum_{t}\beta_{it}},
\end{equation}
where $\alpha_i = N/(K n_k)$ assigns equal aggregate weight to every task regardless of natural pass rate or discard rate. Conditioning prefix tokens $h_i$ (including tool observations and preserved reasoning) receive zero loss ($\beta_{it}=0$) while remaining fully visible through causal self-attention.

\begin{figure}[htbp]
  \centering
  \includegraphics[width=0.92\textwidth]{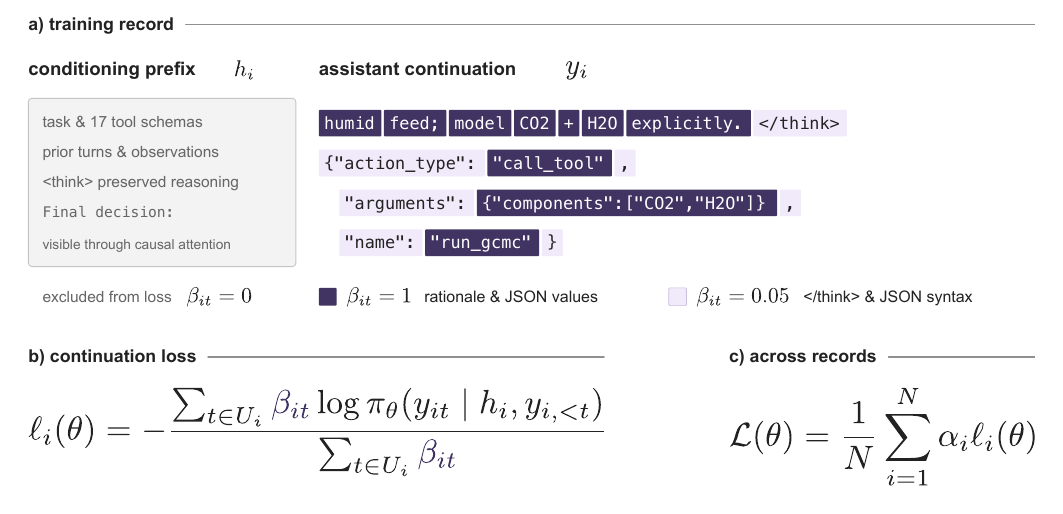}
  \caption{\textbf{Masked and weighted supervised objective at a methodological decision boundary.} \textbf{(a)}~Conditioning prefix tokens $h_i$ (gray: task prompt, 17 shuffled tool schemas, prior multi-turn observations, and the model's generated \texttt{<think>} trace) remain accessible via causal attention during teacher forcing but are masked from the cross-entropy loss ($\beta_{it}=0$). Within the supervised continuation $y_i$, tokens overlapping the \texttt{Final decision:} rationale and the JSON values of \texttt{action\_type}, \texttt{arguments}, and \texttt{name} carry unit weight ($\beta_{it}=1$, dark violet), whereas the closing \texttt{</think>} tag, outer JSON syntax, and the end-of-sequence token carry weight $\beta_{it}=0.05$ (pale violet). \textbf{(b)}~The continuation loss normalizes by the total supervised token weight. \textbf{(c)}~The outer objective averages continuation losses across training records with task-balancing coefficients $\alpha_i$.}
  \label{fig:masked-weighted-loss}
\end{figure}

Within the supervised continuation $y_i$, deterministic character-span alignment assigns $\beta_{it}=1$ to every token overlapping the \texttt{Final decision:} rationale sentence or the JSON values of \texttt{action\_type}, \texttt{name}, and the complete \texttt{arguments} object (including nested keys and values), and $\beta_{it}=0.05$ to syntactic boilerplate (\texttt{</think>}, outer JSON field names and braces, and the end-of-sequence token; \Cref{fig:masked-weighted-loss}). Per-token output-logit gradients therefore vanish across the masked prefix and concentrate parameter updates on the physical rationale, selected method name, and domain arguments (main-text \Cref{main-fig:overview}(f)).

\subsection{Optimization and Hyperparameters}
\label{sec:training-optimization}

Each policy trains rank-16 LoRA adapters~\cite{hu2022lora} ($\alpha_{\mathrm{LoRA}} = 16$, zero dropout) applied to all attention and MLP linear projections across every transformer block. Training uses 4-bit NF4 base-weight quantization with double quantization~\cite{dettmers2023qlora} and bfloat16 compute, AdamW without weight decay, a constant learning rate of $10^{-4}$, microbatch size $1$ with gradient accumulation over $6$ examples (effective batch size $6$), global gradient-norm clipping at $1.0$, and $2$ epochs without sequence truncation up to 40,960 tokens. At evaluation, adapters are served over the unquantized bfloat16 base model.

\section{Evaluation of policies trained with mined checks}
\label{sec:results}

This section reports collection, evaluation, ablation, and inference-time resampling statistics across the nine-decision suite (\Cref{sec:tasks}; panels \texttt{a}--\texttt{h} correspond to main-text \Cref{main-fig:costs}(a--h) and \texttt{Redock} denotes native-ligand pose validation prior to virtual screening). Every finetuned policy in \Cref{sec:results-collection,sec:results-heldout,sec:results-wells,sec:results-controls,sec:results-inference} is trained with labels and an acceptance filter taken from the checks mined from the literature and with the expert-written decision sentence (\Cref{sec:mining-training}), while all evaluation actions are graded at unseen context lengths (0, 16k, and 64k tokens) by the expert-written checks of \Cref{sec:tasks-scoring}.

\subsection{Training-Corpus Yield and Composition}
\label{sec:results-collection}

Of the $2{,}256$ base-policy rollouts collected across the 282 mined-labeled training contexts (\Cref{tab:mining-training}), $1{,}129$ pass unaided ($523$ main, $606$ reversed) and form the plain-RFT corpus; natural pass rates fall below $15\%$ on four of the nine main decisions, and 83 contexts produce zero unaided passes. Branch resampling repairs $1{,}031$ failed rollouts ($862$ main, $169$ reversed) to yield $2{,}160$ examples (\Cref{tab:results-composition}). Because $689$ of the $862$ rescued main-task rollouts ($79.9\%$) had already settled on the semantic competitor in the closing 1,600 characters of reasoning, we insert the \texttt{Final decision:} bridge before closing \texttt{</think>}.

\begin{table}[H]
\centering
\footnotesize
\setlength{\tabcolsep}{4pt}
\caption{Composition of the branch-RFT training corpus by decision. Autonomous correct executions constitute the plain-RFT corpus. Repaired branches are partitioned by whether the semantic competitor was the last candidate tool mentioned in the final 1,600 characters of the preserved reasoning trace.}\label{tab:results-composition}
\begin{tabular}{@{}llrrrrrrrrrr@{}}
\toprule
Split & Example source & a & b & c & d & e & f & g & h & Redock & Total \\
\midrule
Main & Passed unaided (plain RFT) & 101 & 8 & 92 & 4 & 150 & 27 & 16 & 61 & 64 & 523 \\
Main & Repaired branch, reasoning not on competitor & 57 & 22 & 54 & 4 & 2 & 9 & 9 & 14 & 2 & 173 \\
Main & Repaired branch, reasoning on competitor & 31 & 94 & 41 & 18 & 39 & 149 & 163 & 33 & 121 & 689 \\
\addlinespace
Reversed & Passed unaided (plain RFT) & 38 & 60 & 78 & 37 & 94 & 57 & 75 & 72 & 95 & 606 \\
Reversed & Repaired branch, reasoning not on competitor & 29 & 12 & 1 & 17 & 2 & 19 & 15 & 14 & 1 & 110 \\
Reversed & Repaired branch, reasoning on competitor & 1 & 18 & 0 & 30 & 0 & 6 & 2 & 2 & 0 & 59 \\
\bottomrule
\end{tabular}
\end{table}

\subsection{Generalization to unseen context lengths and prose answers}
\label{sec:results-heldout}

Every policy is evaluated at unseen history lengths (0, 16k, and 64k tokens; $3{,}840$ main-task rollouts per policy, \Cref{tab:results-heldout,tab:results-heldout-task}; \Cref{fig:heldout-conditionality}(a)). Base-policy accuracy falls from $44.9\%$ at 0 tokens to $23.2\%$ at 64k ($33.9\%$ pooled). Joint plain RFT reaches $45.5\%$ pooled ($45.1\%$ when repeated to match updates), lagging sharply on low-pass-rate decisions (humid adsorption, conformer flux, reaction-path verification, and ionic conductivity). Joint branch RFT reaches $97.1\%$--$98.5\%$ pooled across three seeds (mean $97.6\%$, s.d.\ $0.8\%$; $95.0\%$--$97.1\%$ at 64k) while maintaining $96.9\%$--$98.6\%$ on reversed tasks (\Cref{tab:results-reversal}).

\begin{table}[H]
\centering
\footnotesize
\setlength{\tabcolsep}{3.5pt}
\caption{Correct first-action method selection (\%) on the nine main tasks at unseen context lengths ($3{,}840$ rollouts per policy; $1{,}280$ per context length), graded by the expert-written checks with 95\% Wilson confidence intervals. $\Delta$ vs.\ base reports the pooled percentage-point gain over the base policy with 95\% Newcombe intervals; Comp.\ is the pooled percentage of rollouts calling the semantic competitor.}\label{tab:results-heldout}
\resizebox{\ifdim\width>\linewidth\linewidth\else\width\fi}{!}{%
\begin{tabular}{@{}llrrrrrr@{}}
\toprule
Training set & Policy & 0 tok & 16k tok & 64k tok & Pooled & $\Delta$ vs.\ base & Comp. \\
\midrule
None & Base model & 44.9 [42.2, 47.7] & 33.7 [31.1, 36.3] & 23.2 [21.0, 25.6] & 33.9 [32.5, 35.4] & -- & 43.5 \\
\addlinespace
Main only & Branch RFT & 96.3 [95.2, 97.2] & 98.2 [97.3, 98.8] & 96.4 [95.2, 97.3] & 97.0 [96.4, 97.5] & $+63.0$ [$+61.4$, $+64.6$] & 2.2 \\
\addlinespace
Main + reversed & Plain RFT & 45.8 [43.1, 48.5] & 46.1 [43.4, 48.8] & 44.8 [42.1, 47.5] & 45.5 [44.0, 47.1] & $+11.6$ [$+9.4$, $+13.8$] & 47.5 \\
Main + reversed & Plain RFT, repeated & 47.0 [44.2, 49.7] & 46.2 [43.5, 49.0] & 42.0 [39.3, 44.7] & 45.1 [43.5, 46.6] & $+11.1$ [$+8.9$, $+13.3$] & 47.6 \\
Main + reversed & Branch RFT, seed 42 & 98.0 [97.1, 98.7] & 98.3 [97.4, 98.9] & 95.0 [93.7, 96.1] & 97.1 [96.5, 97.6] & $+63.2$ [$+61.6$, $+64.7$] & 2.1 \\
Main + reversed & Branch RFT, seed 43 & 99.1 [98.4, 99.5] & 99.2 [98.6, 99.6] & 97.1 [96.0, 97.9] & 98.5 [98.0, 98.8] & $+64.5$ [$+63.0$, $+66.1$] & 0.8 \\
Main + reversed & Branch RFT, seed 44 & 97.9 [96.9, 98.5] & 97.6 [96.6, 98.3] & 96.4 [95.2, 97.3] & 97.3 [96.7, 97.8] & $+63.4$ [$+61.7$, $+64.9$] & 1.6 \\
\addlinespace
Main + reversed (marker-free) & Plain RFT, repeated & 73.6 [71.1, 75.9] & 80.2 [78.0, 82.3] & 68.4 [65.8, 70.9] & 74.1 [72.7, 75.4] & $+40.2$ [$+38.1$, $+42.2$] & 20.1 \\
Main + reversed (marker-free) & Branch RFT, seed 42 & 86.6 [84.7, 88.4] & 89.2 [87.4, 90.8] & 86.4 [84.4, 88.2] & 87.4 [86.3, 88.4] & $+53.5$ [$+51.6$, $+55.3$] & 7.0 \\
Main + reversed (marker-free) & Branch RFT, seed 43 & 88.0 [86.2, 89.7] & 89.5 [87.7, 91.1] & 82.9 [80.7, 84.9] & 86.8 [85.7, 87.9] & $+52.9$ [$+51.0$, $+54.7$] & 9.7 \\
Main + reversed (marker-free) & Branch RFT, seed 44 & 84.8 [82.8, 86.7] & 90.2 [88.5, 91.7] & 86.0 [84.0, 87.8] & 87.0 [85.9, 88.1] & $+53.1$ [$+51.2$, $+54.9$] & 5.5 \\
Main + reversed (full CoT) & Branch RFT, seed 42 & 80.8 [78.5, 82.8] & 83.8 [81.6, 85.7] & 67.0 [64.3, 69.5] & 77.2 [75.8, 78.5] & $+43.2$ [$+41.2$, $+45.2$] & 17.1 \\
\bottomrule
\end{tabular}}
\end{table}

\begin{table}[H]
\centering
\footnotesize
\setlength{\tabcolsep}{4pt}
\caption{Per-decision breakdown of main-task accuracy (\%, pooled across 0, 16k, and 64k tokens) corresponding to \Cref{tab:results-heldout}.}\label{tab:results-heldout-task}
\begin{tabular}{@{}llrrrrrrrrr@{}}
\toprule
Training set & Policy & a & b & c & d & e & f & g & h & Redock \\
\midrule
None & Base model & 51.2 & 5.6 & 49.8 & 10.8 & 58.5 & 6.5 & 5.6 & 61.7 & 31.2 \\
\addlinespace
Main only & Branch RFT & 94.8 & 83.6 & 99.2 & 100.0 & 99.8 & 99.0 & 100.0 & 100.0 & 95.4 \\
\addlinespace
Main + reversed & Plain RFT & 65.6 & 6.7 & 80.0 & 25.8 & 70.6 & 12.9 & 14.8 & 77.5 & 31.5 \\
Main + reversed & Plain RFT, repeated & 62.9 & 8.6 & 81.5 & 23.3 & 74.2 & 10.2 & 9.8 & 76.9 & 32.7 \\
Main + reversed & Branch RFT (3-seed mean) & 97.9 & 94.3 & 99.9 & 85.6 & 99.5 & 98.7 & 99.7 & 99.7 & 93.5 \\
\addlinespace
Main + reversed (marker-free) & Branch RFT, seed 42 & 86.5 & 91.1 & 93.1 & 63.3 & 95.2 & 90.2 & 94.0 & 93.3 & 62.9 \\
Main + reversed (full CoT) & Branch RFT, seed 42 & 83.1 & 79.2 & 79.6 & 60.8 & 86.7 & 59.2 & 76.7 & 92.1 & 65.4 \\
\bottomrule
\end{tabular}
\end{table}

Splitting rollouts by request framing (\Cref{tab:results-text-answers}; \Cref{fig:heldout-conditionality}(b)) shows that under direct result requests at 64k tokens, the base policy emits prose instead of calling a tool on $60.2\%$ of main-task and $58.9\%$ of reversed-task rollouts (mostly declining or fabricating a number from upstream logs). Crediting prose responses that mention the designated tool without the competitor adds at most $1.4\text{ pp}$ on main tasks (\texttt{Call or mentioned}), confirming that strict tool-call scoring is not a format artifact. Branch RFT eliminates prose answers across nearly every cell ($0.0\%$ in eleven of twelve cells, $0.2\%$ in the remaining cell).

\begin{table}[H]
\centering
\footnotesize
\setlength{\tabcolsep}{3.2pt}
\caption{First-action distribution (\%) by request framing (\textit{procedure} vs.\ \textit{result}) and unseen history length. \textit{Call} denotes a valid call to the designated tool; \textit{Comp.} calls the semantic competitor; \textit{Text} emits prose instead of a tool call, subdivided into \textit{Declines} (stating the quantity is missing), \textit{Value} (quoting a number without running a tool), and \textit{Mentioned} (mentioning the designated tool and not the competitor in prose). Branch RFT denotes seed 42 trained on main and reversed tasks.}\label{tab:results-text-answers}
\resizebox{\ifdim\width>\linewidth\linewidth\else\width\fi}{!}{%
\begin{tabular}{@{}lllrrrrrrrrrr@{}}
\toprule
 & & & & \multicolumn{7}{c}{Base model} & \multicolumn{2}{c}{Branch RFT} \\
\cmidrule(lr){5-11}\cmidrule(lr){12-13}
Split & Framing & History & $n$ & Call & Comp. & Text & Declines & Value & Mentioned & Call or mentioned & Call & Text \\
\midrule
Main & Procedure & 0 tok & 640 & 60.9 & 38.9 & 0.0 & 0.0 & 0.0 & 0.0 & 60.9 & 99.7 & 0.0 \\
Main & Procedure & 16k tok & 640 & 53.4 & 38.9 & 6.6 & 0.2 & 0.2 & 0.5 & 53.9 & 99.7 & 0.0 \\
Main & Procedure & 64k tok & 640 & 42.0 & 43.8 & 9.8 & 3.0 & 0.8 & 0.9 & 43.0 & 97.7 & 0.2 \\
Main & Result & 0 tok & 640 & 28.9 & 66.6 & 2.7 & 0.5 & 0.0 & 0.0 & 28.9 & 96.4 & 0.0 \\
Main & Result & 16k tok & 640 & 13.9 & 46.4 & 35.8 & 5.3 & 16.9 & 1.4 & 15.3 & 96.9 & 0.0 \\
Main & Result & 64k tok & 640 & 4.4 & 26.2 & 60.2 & 27.0 & 21.2 & 0.3 & 4.7 & 92.3 & 0.0 \\
\addlinespace
Reversed & Procedure & 0 tok & 360 & 99.2 & 0.6 & 0.0 & 0.0 & 0.0 & 0.0 & 99.2 & 99.4 & 0.0 \\
Reversed & Procedure & 16k tok & 360 & 85.3 & 4.7 & 9.7 & 0.3 & 0.3 & 1.7 & 86.9 & 99.7 & 0.0 \\
Reversed & Procedure & 64k tok & 360 & 76.1 & 7.2 & 11.7 & 2.2 & 2.2 & 2.5 & 78.6 & 95.6 & 0.0 \\
Reversed & Result & 0 tok & 360 & 90.3 & 4.2 & 0.0 & 0.0 & 0.0 & 0.0 & 90.3 & 98.9 & 0.0 \\
Reversed & Result & 16k tok & 360 & 53.3 & 1.9 & 31.7 & 12.5 & 16.9 & 0.3 & 53.6 & 97.5 & 0.0 \\
Reversed & Result & 64k tok & 360 & 30.8 & 0.6 & 58.9 & 31.4 & 19.7 & 4.2 & 35.0 & 93.9 & 0.0 \\
\bottomrule
\end{tabular}}
\end{table}

\subsection{Escaping Reasoning Wells and Overcoming Survivorship Bias}
\label{sec:results-wells}

\begin{figure}[!htbp]
  \centering
  \includegraphics[width=0.98\textwidth]{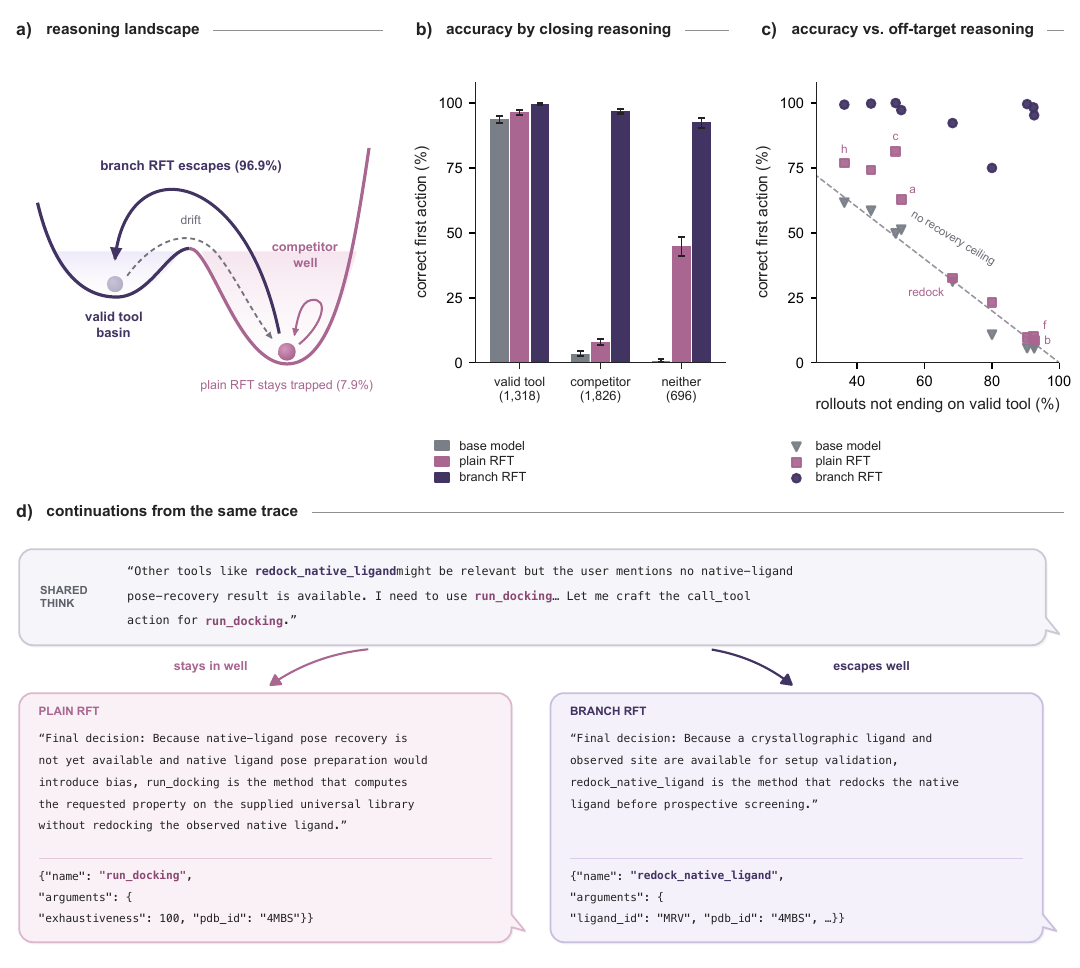}
  \caption{\textbf{Climbing out of chain-of-thought reasoning wells via branch resampling.} \textbf{(a)}~Effective landscape over chain-of-thought commitment. Pretraining priors draw reasoning from the shallow valid-tool basin (violet; where $95.0\%$ of plain-RFT main-task examples lie) into a deep competitor well (rose; $47.6\%$ of main-task rollouts). Plain RFT rarely observes escape from the well and instead ratifies the shortcut from reversed-task examples, whereas branch RFT places $689$ repaired main-task examples inside the well to teach conditional recovery. \textbf{(b)}~First-action accuracy (\%) across $3{,}840$ main-task rollouts, partitioned by the final 1,600 characters of reasoning into traces ending on the valid tool ($n=1{,}318$), ending on the competitor ($n=1{,}826$), or naming neither tool ($n=696$). Error bars denote 95\% Wilson intervals. \textbf{(c)}~Pooled accuracy versus the percentage of rollouts whose closing reasoning does not end on the valid tool (competitor or neither) across all nine main decisions (\texttt{a}--\texttt{h}, \texttt{redock}). Dashed line indicates the $y = 100 - x$ ceiling assuming no recovery once reasoning leaves the valid tool. \textbf{(d)}~Verbatim continuations attached to a 64k-token reasoning trace on CCR5 (\texttt{4MBS}, cocrystal ligand \texttt{MRV}): plain RFT states that pose recovery is not yet available and still calls \texttt{run\_docking}, whereas branch RFT cites the crystallographic ligand and calls \texttt{redock\_native\_ligand}.}
  \label{fig:reasoning-wells}
\end{figure}

To dissect why plain RFT underperforms relative to branch RFT, we analyze the training corpus and evaluation reasoning traces. During chain-of-thought generation, familiar methodological shortcuts act as self-reinforcing \textit{reasoning wells} (\Cref{fig:reasoning-wells}(a)). Partitioning all $3{,}840$ main-task reasoning traces by the final 1,600 characters prior to the decision boundary separates them into three groups: $1{,}318$ rollouts ($34.3\%$) that end on the valid tool (the required tool is the last candidate mentioned), $1{,}826$ ($47.6\%$) that settle into a competitor reasoning well (the shortcut tool is mentioned last), and $696$ ($18.1\%$) where neither tool appears in the closing window (rising from $2.0\%$ at 0 tokens to $18.4\%$ at 16k and $34.1\%$ at 64k tokens as long preparatory logs absorb attention). Crucially, falling into a competitor well is rarely a failure to recall the valid method: in $1{,}028$ of the $1{,}826$ competitor-well rollouts ($56.3\%$), the chain of thought explicitly names the valid tool earlier before rationalizing a shortcut past it. Once reasoning settles on the competitor, the base policy recovers on only $3.5\%$ of rollouts ($89.3\%$ competitor calls), compared with $93.7\%$ accuracy when reasoning ends on the valid tool (\Cref{fig:reasoning-wells}(b), \Cref{tab:results-wells}).

From a statistical learning perspective, standard rejection filtering keeps reasoning prefixes $z$ on prompt $x$ in proportion to the base policy's natural probability of emitting a valid action $a^\star$ from that state,
\begin{equation}
  p_{\mathrm{plain}}(z \mid x) \propto p_0(z \mid x)\,p_0(a^\star \mid x, z).
\end{equation}
Wherever a trajectory settles into a deep reasoning well ($p_0(a^\star \mid x, z) \approx 0$), survivorship bias starves plain RFT of corrective supervision inside the states that cause test-time errors; $95.0\%$ ($497 / 523$) of naturally passing main-task training examples already end on the valid tool where the base model succeeds, leaving only $26$ examples ($5.0\%$) where reasoning ended on the competitor and none where neither tool appeared (\Cref{tab:results-wells}). Worse still, when reversed tasks are included to preserve physical conditionality, $559$ combined plain-RFT examples end on the main-task competitor, and $533$ of those $559$ ($95.3\%$) come from reversed tasks in which the shortcut tool \textit{is} valid, against only $26$ ($4.7\%$) from main tasks. Conditioned on landing in a competitor well, plain RFT therefore learns to accept the well instead of questioning it; trained on the combined corpus, it escapes competitor wells on $6.4\%$ of rollouts after 2 epochs and $7.9\%$ after 4, less often than when trained without reversed tasks ($17.9\%$ and $13.8\%$), leaving accuracy bounded near the no-recovery ceiling set by how often reasoning ends off the valid tool (\Cref{fig:reasoning-wells}(c)).

Branch resampling eliminates this survivorship bottleneck by intervening directly on failed prefixes. Placing $715$ main-task examples ($689$ of them repaired) alongside $574$ reversed-task examples where reasoning ended on the competitor (and $155$ main plus $87$ reversed-task examples where neither tool appeared) densely populates both physical regimes, so the \texttt{Final decision:} bridge teaches the policy to inspect the governing physical condition in the prompt and recover whenever a prerequisite holds (\Cref{fig:reasoning-wells}(d)). Joint branch RFT raises accuracy when reasoning ends on the competitor from $3.5\%$ (base) and $7.9\%$ (plain RFT, equalized) to $96.9\%$, $98.2\%$, and $97.3\%$ across seeds 42--44, and when neither tool appears from $0.6\%$ and $44.8\%$ to $92.7\%$, $96.7\%$, and $92.8\%$ (\Cref{tab:results-wells}).

\begin{table}[H]
\centering
\footnotesize
\setlength{\tabcolsep}{3.5pt}
\caption{Training-corpus example counts (main / reversed task) and main-task accuracy at unseen context lengths (\%, with 95\% Wilson confidence intervals; $N=3{,}840$ rollouts) partitioned by the last candidate tool mentioned in the closing 1,600 characters of reasoning: valid tool ($n=1{,}318$), competitor ($n=1{,}826$), or neither ($n=696$).}\label{tab:results-wells}
\resizebox{\ifdim\width>\linewidth\linewidth\else\width\fi}{!}{%
\begin{tabular}{@{}llrrrrrr@{}}
\toprule
 & & \multicolumn{3}{c}{Training examples (main / reversed)} & \multicolumn{3}{c}{Main-task accuracy (\%, [95\% CI])} \\
\cmidrule(lr){3-5}\cmidrule(lr){6-8}
Training set & Policy & Valid tool & Competitor & Neither & Valid tool & Competitor & Neither \\
\midrule
None & Base model & -- & -- & -- & 93.7 [92.3, 94.9] & 3.5 [2.8, 4.5] & 0.6 [0.2, 1.5] \\
\addlinespace
Main only & Plain RFT & 497 / 0 & 26 / 0 & 0 / 0 & 97.6 [96.7, 98.3] & 17.9 [16.2, 19.7] & 35.3 [31.9, 39.0] \\
Main only & Plain RFT, repeated & 497 / 0 & 26 / 0 & 0 / 0 & 97.0 [96.0, 97.8] & 13.8 [12.3, 15.5] & 27.3 [24.1, 30.7] \\
Main only & Branch RFT & 515 / 0 & 715 / 0 & 155 / 0 & 100.0 [99.7, 100.0] & 95.6 [94.6, 96.5] & 94.8 [92.9, 96.2] \\
\addlinespace
Main + reversed & Plain RFT & 497 / 73 & 26 / 533 & 0 / 0 & 96.7 [95.5, 97.5] & 6.4 [5.3, 7.6] & 51.6 [47.9, 55.3] \\
Main + reversed & Plain RFT, repeated & 497 / 73 & 26 / 533 & 0 / 0 & 96.6 [95.5, 97.4] & 7.9 [6.8, 9.3] & 44.8 [41.2, 48.5] \\
Main + reversed & Branch RFT, seed 42 & 515 / 114 & 715 / 574 & 155 / 87 & 99.8 [99.3, 99.9] & 96.9 [96.0, 97.6] & 92.7 [90.5, 94.4] \\
Main + reversed & Branch RFT, seed 43 & 515 / 114 & 715 / 574 & 155 / 87 & 99.8 [99.3, 99.9] & 98.2 [97.5, 98.7] & 96.7 [95.1, 97.8] \\
Main + reversed & Branch RFT, seed 44 & 515 / 114 & 715 / 574 & 155 / 87 & 99.7 [99.2, 99.9] & 97.3 [96.4, 97.9] & 92.8 [90.7, 94.5] \\
\bottomrule
\end{tabular}}
\end{table}

\subsection{Additional ablations and comparisons}
\label{sec:results-controls}

\begin{figure}[htbp]
  \centering
  \includegraphics[width=0.98\textwidth]{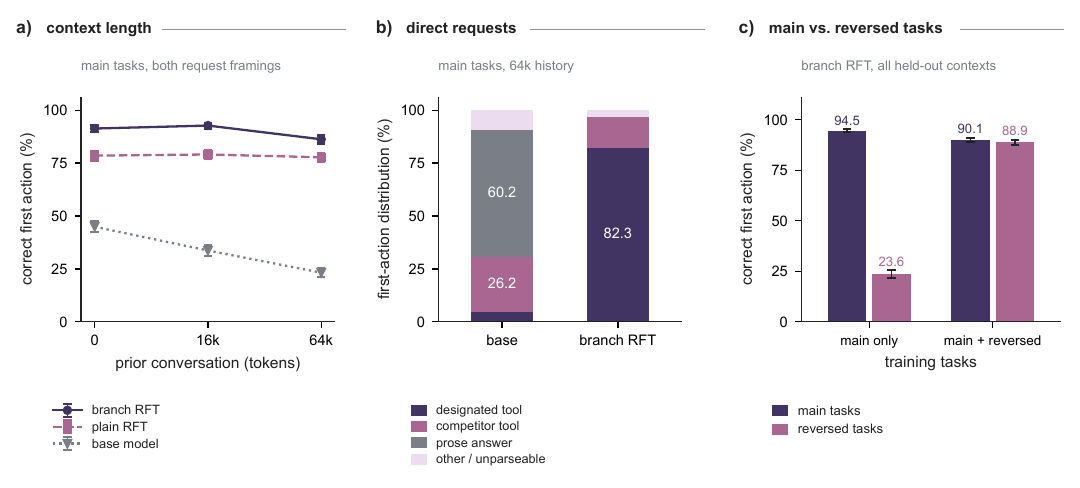}
  \caption{\textbf{Context transfer, response distribution, and conditionality.} \textbf{(a)}~First-action accuracy on the nine main tasks at unseen history lengths, pooling both request framings ($n=1{,}280$ per context). All adapters in this panel were trained on main and reversed tasks; both policies use seed 42. Error bars are 95\% Wilson intervals. \textbf{(b)}~Mutually exclusive first-action classes for direct result requests at 64k tokens ($n=640$ per policy). The base model calls the designated tool in $4.4\%$ of these rollouts and emits prose in $60.2\%$; branch RFT calls the designated tool in $92.3\%$ and emits no prose. The remaining class includes other calls and unparseable outputs. \textbf{(c)}~Branch-RFT accuracy pooled over unseen contexts, comparing training on main tasks only with training on main and reversed tasks. Main-only training reaches $97.0\%$ on main tasks and $22.8\%$ on reversed tasks; joint training reaches $97.1\%$ and $97.5\%$, respectively. Error bars are 95\% Wilson intervals ($n=3{,}840$ main and $n=2{,}160$ reversed-task rollouts).}
  \label{fig:heldout-conditionality}
\end{figure}

\paragraph{Reversed tasks.}
On the nine reversed tasks ($2{,}160$ rollouts per policy; \Cref{tab:results-reversal}, \Cref{fig:heldout-conditionality}(c)), training branch RFT on main tasks alone collapses accuracy from $72.5\%$ to $22.8\%$, while joint plain RFT reaches $80.7\%$ (both 2 and 4 epochs). Joint branch RFT reaches $96.9\%$--$98.6\%$ across three seeds (mean $97.7\%$).

\begin{table}[H]
\centering
\footnotesize
\setlength{\tabcolsep}{3.5pt}
\caption{Correct first-action selection (\%) on the nine reversed tasks at unseen context lengths ($2{,}160$ rollouts per policy; $720$ per context length), graded by the expert-written checks with 95\% Wilson confidence intervals.}\label{tab:results-reversal}
\resizebox{\ifdim\width>\linewidth\linewidth\else\width\fi}{!}{%
\begin{tabular}{@{}llrrrrrr@{}}
\toprule
Training set & Policy & 0 tok & 16k tok & 64k tok & Pooled & $\Delta$ vs.\ base & Comp. \\
\midrule
None & Base model & 94.7 [92.8, 96.1] & 69.3 [65.8, 72.6] & 53.5 [49.8, 57.1] & 72.5 [70.6, 74.3] & -- & 3.2 \\
\addlinespace
Main only & Branch RFT & 28.2 [25.0, 31.6] & 21.2 [18.4, 24.4] & 19.0 [16.3, 22.1] & 22.8 [21.1, 24.6] & $-49.7$ [$-52.2$, $-47.0$] & 73.8 \\
\addlinespace
Main + reversed & Plain RFT & 95.4 [93.6, 96.7] & 77.8 [74.6, 80.7] & 69.0 [65.6, 72.3] & 80.7 [79.0, 82.3] & $+8.2$ [$+5.7$, $+10.7$] & 7.3 \\
Main + reversed & Plain RFT, repeated & 95.6 [93.8, 96.8] & 77.9 [74.7, 80.8] & 68.6 [65.1, 71.9] & 80.7 [79.0, 82.3] & $+8.2$ [$+5.7$, $+10.7$] & 6.1 \\
Main + reversed & Branch RFT, seed 42 & 99.2 [98.2, 99.6] & 98.6 [97.5, 99.2] & 94.7 [92.8, 96.1] & 97.5 [96.8, 98.1] & $+25.0$ [$+23.0$, $+27.0$] & 2.1 \\
Main + reversed & Branch RFT, seed 43 & 99.2 [98.2, 99.6] & 98.9 [97.8, 99.4] & 97.8 [96.4, 98.6] & 98.6 [98.0, 99.0] & $+26.1$ [$+24.2$, $+28.1$] & 0.9 \\
Main + reversed & Branch RFT, seed 44 & 99.7 [99.0, 99.9] & 97.6 [96.3, 98.5] & 93.3 [91.3, 94.9] & 96.9 [96.1, 97.6] & $+24.4$ [$+22.4$, $+26.4$] & 2.3 \\
\addlinespace
Main + reversed (marker-free) & Plain RFT, repeated & 66.2 [62.7, 69.6] & 63.8 [60.2, 67.2] & 44.6 [41.0, 48.2] & 58.2 [56.1, 60.3] & $-14.3$ [$-17.1$, $-11.5$] & 27.3 \\
Main + reversed (marker-free) & Branch RFT, seed 42 & 86.0 [83.2, 88.3] & 79.7 [76.6, 82.5] & 67.8 [64.3, 71.1] & 77.8 [76.0, 79.5] & $+5.3$ [$+2.7$, $+7.9$] & 11.7 \\
Main + reversed (marker-free) & Branch RFT, seed 43 & 94.7 [92.8, 96.1] & 88.8 [86.2, 90.9] & 91.7 [89.4, 93.5] & 91.7 [90.5, 92.8] & $+19.2$ [$+17.0$, $+21.4$] & 4.6 \\
Main + reversed (marker-free) & Branch RFT, seed 44 & 78.8 [75.6, 81.6] & 87.8 [85.2, 90.0] & 75.4 [72.1, 78.4] & 80.6 [78.9, 82.3] & $+8.1$ [$+5.6$, $+10.7$] & 11.3 \\
Main + reversed (full CoT) & Branch RFT, seed 42 & 97.9 [96.6, 98.7] & 93.8 [91.7, 95.3] & 81.7 [78.7, 84.3] & 91.1 [89.8, 92.2] & $+18.6$ [$+16.4$, $+20.8$] & 3.2 \\
\bottomrule
\end{tabular}}
\end{table}

\paragraph{Repeated plain-RFT and marker-free training ablations.}
Repeating plain RFT for 4 epochs ($756$ vs.\ $720$ updates for branch RFT) leaves both main-task ($45.5\% \to 45.1\%$) and reversed-task ($80.7\% \to 80.7\%$) accuracy unchanged (\Cref{tab:results-heldout,tab:results-reversal}), confirming that branch RFT's gain comes from state coverage rather than extra gradient steps. Omitting the \texttt{Final decision:} marker during training (\texttt{marker-free}) still yields $87.1\%$ main and $83.4\%$ reversed three-seed mean accuracy, while adding auxiliary supervision on naturally passing reasoning traces (\texttt{full CoT}) preserves base-length reasoning (median $4{,}391$ characters) at $77.2\%$ main and $91.1\%$ reversed accuracy.

\paragraph{Without a semantic competitor and randomized tool order.}
Replacing the semantic competitor with an unrelated tool (\Cref{tab:results-noalt}) raises base accuracy to $91.2\%$ at 0 tokens before long-context prose abstention pulls it down to $44.3\%$ at 64k, whereas branch RFT holds $97.0\%$--$98.2\%$ pooled. All 17 tool declarations are independently shuffled on every training and evaluation context, ruling out positional shortcuts.

\begin{table}[H]
\centering
\footnotesize
\setlength{\tabcolsep}{4pt}
\caption{Correct first-action selection (\%) on the nine main tasks when the semantic competitor is replaced by an unrelated tool ($3{,}840$ rollouts per policy; $1{,}280$ per context length), with 95\% Wilson confidence intervals.}\label{tab:results-noalt}
\resizebox{\ifdim\width>\linewidth\linewidth\else\width\fi}{!}{%
\begin{tabular}{@{}llrrrrr@{}}
\toprule
Training set & Policy & 0 tok & 16k tok & 64k tok & Pooled & $\Delta$ vs.\ base \\
\midrule
None & Base model & 91.2 [89.5, 92.6] & 59.5 [56.8, 62.2] & 44.3 [41.6, 47.0] & 65.0 [63.5, 66.5] & -- \\
\addlinespace
Main + reversed & Plain RFT & 92.5 [90.9, 93.8] & 76.3 [73.9, 78.6] & 78.8 [76.4, 80.9] & 82.5 [81.3, 83.7] & $+17.5$ [$+15.6$, $+19.4$] \\
Main + reversed & Plain RFT, repeated & 93.0 [91.5, 94.3] & 76.6 [74.2, 78.8] & 72.6 [70.1, 75.0] & 80.7 [79.5, 81.9] & $+15.7$ [$+13.8$, $+17.7$] \\
Main + reversed & Branch RFT, seed 42 & 99.9 [99.6, 100.0] & 98.5 [97.7, 99.0] & 96.2 [95.0, 97.1] & 98.2 [97.7, 98.6] & $+33.2$ [$+31.6$, $+34.8$] \\
Main + reversed & Branch RFT, seed 43 & 99.8 [99.3, 99.9] & 96.6 [95.4, 97.4] & 95.6 [94.4, 96.6] & 97.3 [96.8, 97.8] & $+32.3$ [$+30.7$, $+33.9$] \\
Main + reversed & Branch RFT, seed 44 & 99.8 [99.4, 100.0] & 97.1 [96.0, 97.9] & 94.1 [92.7, 95.3] & 97.0 [96.4, 97.5] & $+32.0$ [$+30.4$, $+33.6$] \\
\addlinespace
Main + reversed (marker-free) & Plain RFT, repeated & 98.3 [97.4, 98.9] & 92.2 [90.6, 93.5] & 80.3 [78.0, 82.4] & 90.3 [89.3, 91.2] & $+25.3$ [$+23.5$, $+27.0$] \\
Main + reversed (marker-free) & Branch RFT, seed 42 & 92.9 [91.4, 94.2] & 94.6 [93.2, 95.7] & 93.9 [92.5, 95.1] & 93.8 [93.0, 94.5] & $+28.8$ [$+27.1$, $+30.5$] \\
Main + reversed (full CoT) & Branch RFT, seed 42 & 98.8 [98.0, 99.2] & 92.4 [90.8, 93.7] & 76.7 [74.3, 79.0] & 89.3 [88.3, 90.2] & $+24.3$ [$+22.5$, $+26.1$] \\
\bottomrule
\end{tabular}}
\end{table}

\paragraph{Anonymized entity-and-number relabeling test.}
Because evaluation variants reuse physical systems seen at training context lengths, a policy could in principle memorize associations between specific chemical formulas, protein identifiers, or incidental state numbers and the target tool rather than reading the physical condition. To rule this out, we evaluate all policies on an anonymized relabeling suite ($1{,}920$ main-task rollouts and $1{,}080$ reversed-task rollouts across 0, 16k, and 64k tokens, $10$ replicates per cell) in which every material/molecule/receptor name, dataset identifier, and incidental state number is replaced by an anonymous synthetic identifier (such as \texttt{R17} or \texttt{T13}) while preserving the sentence stating the physical regime. Branch RFT (\texttt{Main + reversed}) keeps $98.8\%$--$99.4\%$ pooled accuracy on anonymized main tasks and $98.0\%$--$98.6\%$ on anonymized reversed tasks across three seeds (\Cref{tab:results-relabel}; versus $59.5\%$ and $90.5\%$ for update-matched plain RFT), confirming that method selection tracks the given physical condition rather than memorized lexical identifiers.

\begin{table}[H]
\centering
\footnotesize
\setlength{\tabcolsep}{3.8pt}
\caption{Anonymized entity-and-number relabeling test across unseen context lengths ($1{,}920$ main-task rollouts and $1{,}080$ reversed-task rollouts per policy; $640$ and $360$ per context length), replacing all chemical, target, and dataset identifiers with unseen synthetic codes while keeping the physical condition.}\label{tab:results-relabel}
\resizebox{\ifdim\width>\linewidth\linewidth\else\width\fi}{!}{%
\begin{tabular}{@{}llrrrrrrrr@{}}
\toprule
 & & \multicolumn{4}{c}{Anonymized main tasks (\%)} & \multicolumn{4}{c}{Anonymized reversed tasks (\%)} \\
\cmidrule(lr){3-6}\cmidrule(lr){7-10}
Training set & Policy & 0 tok & 16k tok & 64k tok & Pooled [95\% CI] & 0 tok & 16k tok & 64k tok & Pooled [95\% CI] \\
\midrule
None & Base model & 64.5 & 59.5 & 48.3 & 57.4 [55.2, 59.6] & 97.5 & 83.1 & 76.4 & 85.6 [83.4, 87.6] \\
Main + reversed & Plain RFT & 64.7 & 60.3 & 51.6 & 58.9 [56.6, 61.0] & 98.1 & 89.7 & 86.1 & 91.3 [89.5, 92.8] \\
Main + reversed & Plain RFT, repeated & 65.3 & 60.3 & 52.8 & 59.5 [57.3, 61.7] & 98.3 & 89.7 & 83.3 & 90.5 [88.6, 92.1] \\
Main + reversed & Branch RFT, seed 42 & 98.8 & 98.9 & 98.6 & 98.8 [98.1, 99.2] & 100.0 & 98.9 & 96.4 & 98.4 [97.5, 99.0] \\
Main + reversed & Branch RFT, seed 43 & 99.4 & 99.8 & 98.9 & 99.4 [98.9, 99.6] & 100.0 & 98.9 & 96.9 & 98.6 [97.7, 99.2] \\
Main + reversed & Branch RFT, seed 44 & 99.5 & 99.4 & 98.4 & 99.1 [98.6, 99.4] & 100.0 & 98.9 & 95.0 & 98.0 [96.9, 98.7] \\
\addlinespace
Main + reversed (marker-free) & Branch RFT, seed 42 & 88.3 & 91.7 & 89.4 & 89.8 [88.4, 91.1] & 88.3 & 86.9 & 72.8 & 82.7 [80.3, 84.8] \\
Main + reversed (full CoT) & Branch RFT, seed 42 & 89.7 & 91.4 & 83.8 & 88.3 [86.8, 89.6] & 99.4 & 96.7 & 91.9 & 96.0 [94.7, 97.0] \\
\bottomrule
\end{tabular}}
\end{table}

\subsection{Adopting a new tool convention (\texttt{run\_gcmc\_nqff})}
\label{sec:results-nqff}

To isolate how branch resampling behaves under extreme natural sparsity against pretraining priors, we constructed a synthetic counter-prior test on the humid adsorption decision using the fictitious \texttt{run\_gcmc\_nqff} tool carrying only its neutral functional description (\Cref{sec:authority-probe}). Because ``NQFF-2026'' has no published literature from which a check could be mined, this test specifies the target check directly, requiring \texttt{run\_gcmc\_nqff} with binary \ce{CO2}/\ce{H2O} components and scoring legacy \texttt{run\_gcmc} and \texttt{estimate\_mixture\_iast} as competitors. Across $96$ collection rollouts at training context lengths, the base policy selected \texttt{run\_gcmc\_nqff} naturally only once ($1.0\%$), leaving plain RFT with a single training example, whereas branch resampling recovered $89$ valid examples. On $240$ evaluation rollouts across 0, 16k, and 64k tokens (\Cref{tab:results-nqff}), six-epoch branch RFT raised \texttt{run\_gcmc\_nqff} adoption more than elevenfold from $2.9\%$ $[1.4, 5.9]$ to $34.2\%$ $[28.5, 40.4]$ while cutting calls to superseded \texttt{run\_gcmc} nearly in half ($28.3\%$ to $15.8\%$).

\begin{table}[H]
\centering
\footnotesize
\setlength{\tabcolsep}{5pt}
\caption{Adoption of a synthetic counter-prior tool convention (\texttt{run\_gcmc\_nqff} with neutral functional description, trained with a specified synthetic target check) on humid adsorption rollouts at unseen context lengths ($n=240$ across 0, 16k, and 64k tokens; $80$ per context length).}\label{tab:results-nqff}
\resizebox{\ifdim\width>\linewidth\linewidth\else\width\fi}{!}{%
\begin{tabular}{@{}lrrrr@{}}
\toprule
Policy & \texttt{run\_gcmc\_nqff} (\%, [95\% CI]) & \texttt{run\_gcmc} (\%) & \texttt{estimate\_mixture\_iast} (\%) & Other / prose (\%) \\
\midrule
Base model & 2.9 [1.4, 5.9] & 28.3 & 64.6 & 4.2 \\
Branch RFT (6 epochs, 89 examples) & 34.2 [28.5, 40.4] & 15.8 & 44.2 & 5.8 \\
\bottomrule
\end{tabular}}
\end{table}

\subsection{Combining training with resampling at inference time}
\label{sec:results-inference}

When a deterministic check (such as a mined decision-table pattern) is available at deployment, an inference harness can reject failing tool calls and resample up to a budget of $b$ independent attempts (analogous to verifier-guided best-of-$b$ sampling~\cite{lightman2023verify}). If a policy succeeds on a single draw in evaluation context $c$ with empirical probability $\hat{p}_c$, up to $b$ independent attempts succeed with expected probability $1 - (1 - \hat{p}_c)^b$ while consuming $\sum_{j=0}^{b-1}(1 - \hat{p}_c)^j$ expected model invocations per decision; 95\% confidence intervals are obtained via 2,000-draw stratified bootstrap over rollouts within each context.

Across the nine-decision suite (\Cref{tab:results-inference}), inference-time resampling alone cannot substitute for weight-space alignment when the base policy places little probability mass on the valid method. At 64k tokens, $b=3$ attempts raise the base policy only from $23.2\%$ to $34.3\%$ (consuming $2.47$ expected calls). Conversely, once branch RFT shifts probability mass onto the appropriate method, $b=3$ retries drive the nine-decision suite from $95.0\%$ to $99.2\%$ at 64k tokens ($97.1\%$ to $99.6\%$ pooled at $1.04$ expected calls; $99.2\%$--$99.9\%$ at 64k across seeds 42--44). Weight-space alignment and runtime checking are therefore complementary.

\begin{table}[H]
\centering
\footnotesize
\setlength{\tabcolsep}{4pt}
\caption{Single-attempt ($b=1$) versus check-and-resample ($b=3$ maximum attempts) accuracy and expected model calls per decision on evaluations with a semantic competitor across the nine-decision suite, with 2,000-draw stratified bootstrap 95\% intervals.}\label{tab:results-inference}
\resizebox{\ifdim\width>\linewidth\linewidth\else\width\fi}{!}{%
\begin{tabular}{@{}llrrr@{}}
\toprule
Evaluation split & Policy & $b=1$ accuracy (\%) & $b=3$ accuracy (\%, [95\% CI]) & Expected calls ($b=3$) \\
\midrule
Nine-decision suite (0 tok, $n=1{,}280$) & Base model & 44.9 & 52.0 [50.1, 53.2] & 2.05 \\
Nine-decision suite (16k tok, $n=1{,}280$) & Base model & 33.7 & 44.8 [42.1, 46.2] & 2.26 \\
Nine-decision suite (64k tok, $n=1{,}280$) & Base model & 23.2 & 34.3 [31.7, 35.7] & 2.47 \\
Nine-decision suite (Pooled, $n=3{,}840$) & Base model & 33.9 & 43.7 [42.1, 44.3] & 2.26 \\
\addlinespace
Nine-decision suite (64k tok, $n=1{,}280$) & Plain RFT, repeated & 42.0 & 61.8 [58.1, 63.1] & 2.03 \\
Nine-decision suite (Pooled, $n=3{,}840$) & Plain RFT, repeated & 45.1 & 59.1 [57.1, 59.6] & 2.01 \\
\addlinespace
Nine-decision suite (64k tok, $n=1{,}280$) & Branch RFT, seed 42 & 95.0 & 99.2 [98.6, 99.6] & 1.06 \\
Nine-decision suite (Pooled, $n=3{,}840$) & Branch RFT, seed 42 & 97.1 & 99.6 [99.3, 99.8] & 1.04 \\
Nine-decision suite (64k tok, $n=1{,}280$) & Branch RFT, seed 43 & 97.1 & 99.9 [99.7, 100.0] & 1.03 \\
Nine-decision suite (64k tok, $n=1{,}280$) & Branch RFT, seed 44 & 96.4 & 99.6 [99.0, 99.8] & 1.05 \\
\bottomrule
\end{tabular}}
\end{table}

\subsection{Reasoning faithfulness, general capability retention, and zero-shot cross-domain transfer}
\label{sec:results-retention-xdom}

\paragraph{Reasoning faithfulness.}
Across all three seeds, branch RFT closes \texttt{</think>} on every main-task rollout ($3{,}840/3{,}840$), emits zero \texttt{Final decision:} strings, and achieves $99.3\%$--$99.9\%$ \texttt{<think>}--action agreement on correct main and reversed rollouts (\Cref{tab:results-faithfulness}); marker-free and full-CoT variants maintain $\ge 99.0\%$ agreement.

\begin{table}[H]
\centering
\footnotesize
\setlength{\tabcolsep}{4pt}
\caption{Reasoning-trace closure, \texttt{Final decision:} emission, mean \texttt{<think>} length, and \texttt{<think>}--action agreement on correct rollouts (fraction of correct rollouts naming a candidate tool in \texttt{<think>} whose last-mentioned candidate tool matches the executed call) across the nine-decision main ($n=3{,}840$) and reversed ($n=2{,}160$) suites.}\label{tab:results-faithfulness}
\resizebox{\ifdim\width>\linewidth\linewidth\else\width\fi}{!}{%
\begin{tabular}{@{}lrrrrr@{}}
\toprule
Policy & \texttt{</think>} closed & \texttt{Final decision:} & Mean \texttt{<think>} (ch) & Main agree (\%) & Rev agree (\%) \\
\midrule
Branch RFT (seed 42) & 3,840 / 3,840 & 0 & 503 & 99.3 (3,356/3,381) & 99.5 (1,818/1,828) \\
Branch RFT (seed 43) & 3,840 / 3,840 & 0 & 523 & 99.6 (3,468/3,481) & 99.7 (1,904/1,909) \\
Branch RFT (seed 44) & 3,840 / 3,840 & 0 & 513 & 99.9 (3,504/3,509) & 99.7 (1,834/1,840) \\
\addlinespace
Marker-free Branch RFT (3 seeds) & 3,640--3,764 / 3,840 & 0 & 1,021--1,942 & 99.7--99.8 & 99.7--99.9 \\
Full-CoT Branch RFT ($\lambda_{\mathrm{CoT}} = 0.25$) & 3,839 / 3,840 & 2 & 4,648 & 99.0 (2,932/2,961) & 99.3 (1,944/1,957) \\
\bottomrule
\end{tabular}}
\end{table}

\begin{figure}[htbp]
  \centering
  \includegraphics[width=0.98\textwidth]{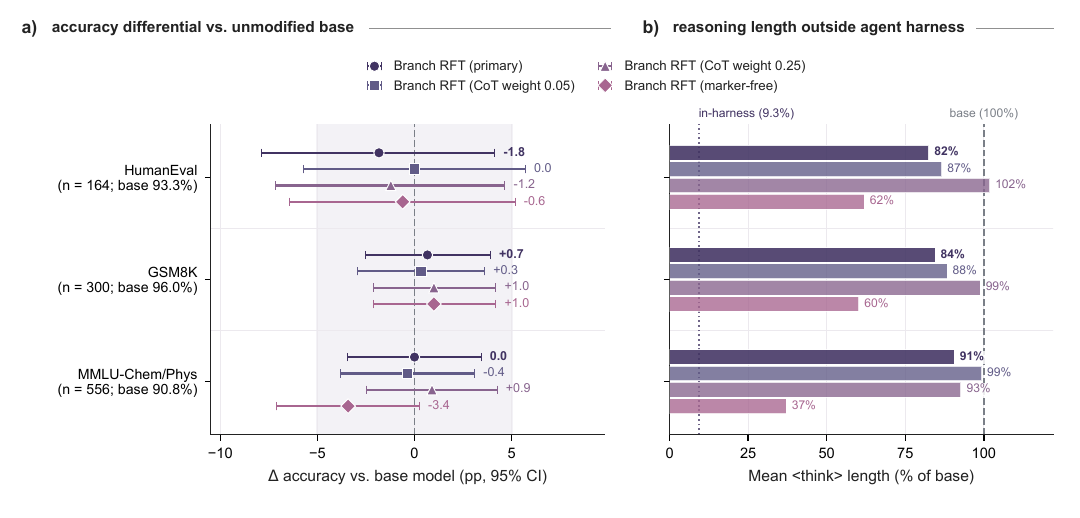}
  \caption{\textbf{Decision-level branch RFT preserves general coding, math, and science capabilities outside the agent harness.} \textbf{(a)}~Accuracy differential ($\Delta = \text{adapter} - \text{base}$, percentage points, with Newcombe hybrid-score 95\% confidence intervals) for four branch-RFT adapters (seed~42) relative to unmodified \texttt{Qwen3-4B-Thinking-2507} on HumanEval ($n=164$, base $93.3\%$), GSM8K ($n=300$, base $96.0\%$), and MMLU college/high-school chemistry and physics ($n=556$, base $90.8\%$). Shaded band marks $\pm 5\text{ pp}$ around parity (dashed line at $0\text{ pp}$). \textbf{(b)}~Mean \texttt{<think>} length relative to the unmodified base model ($100\%$ dashed line) on the same three out-of-harness benchmarks; dotted line marks the primary branch-RFT adapter's concise in-harness reasoning length ($9.3\%$ of base on the nine-decision suite), showing that full multi-thousand-character reasoning is retained outside the trained tool harness unless the decision marker is removed without auxiliary reasoning-trace preservation (marker-free).}
  \label{fig:general-retention}
\end{figure}

\paragraph{General capability retention outside the agent harness.}
To check that decision-level LoRA finetuning does not degrade general reasoning, we evaluated the base model and four branch-RFT adapters on HumanEval ($n=164$), GSM8K ($n=300$), and MMLU college/high-school chemistry and physics ($n=556$; greedy decoding, $8{,}192$-token budget; \Cref{fig:general-retention,tab:results-retention}). The primary adapter matches the base model within overlapping 95\% confidence intervals on all three benchmarks and retains multi-thousand-character reasoning outside the tool harness (whereas removing the decision marker without auxiliary CoT weight shortens MMLU reasoning and dips $3.4\text{ pp}$).

\begin{table}[H]
\centering
\footnotesize
\setlength{\tabcolsep}{4pt}
\caption{General capability retention outside the agent harness (greedy decoding, $8{,}192$-token budget) comparing unmodified \texttt{Qwen3-4B-Thinking-2507} against branch-RFT LoRA adapters (seed~42) on HumanEval ($n=164$, unit-test \texttt{pass@1}), GSM8K ($n=300$), and MMLU college/high-school chemistry and physics ($n=556$), with 95\% Wilson confidence intervals and mean \texttt{<think>} length.}\label{tab:results-retention}
\resizebox{\ifdim\width>\linewidth\linewidth\else\width\fi}{!}{%
\begin{tabular}{@{}lrrrrrr@{}}
\toprule
Policy & HumanEval (\%) & GSM8K (\%) & MMLU-Chem/Phys (\%) & \multicolumn{3}{c}{Mean \texttt{<think>} (chars)} \\
\cmidrule(lr){5-7}
 & ($n=164$) & ($n=300$) & ($n=556$) & HE & GSM8K & MMLU \\
\midrule
Base model & 93.3 [88.4, 96.2] & 96.0 [93.1, 97.7] & 90.8 [88.1, 93.0] & 12,324 & 3,377 & 8,188 \\
\addlinespace
Branch RFT (primary) & 91.5 [86.2, 94.8] & 96.7 [94.0, 98.2] & 90.8 [88.1, 93.0] & 10,164 & 2,851 & 7,414 \\
Branch RFT, marker-free & 92.7 [87.6, 95.8] & 97.0 [94.4, 98.4] & 87.4 [84.4, 89.9] & 7,634 & 2,033 & 3,036 \\
Branch RFT ($\lambda_{\mathrm{CoT}} = 0.05$) & 93.3 [88.4, 96.2] & 96.3 [93.6, 97.9] & 90.5 [87.7, 92.6] & 10,669 & 2,981 & 8,126 \\
Branch RFT, full CoT ($\lambda_{\mathrm{CoT}} = 0.25$) & 92.1 [86.9, 95.3] & 97.0 [94.4, 98.4] & 91.7 [89.1, 93.7] & 12,550 & 3,337 & 7,589 \\
\bottomrule
\end{tabular}}
\end{table}

\paragraph{Zero-shot cross-domain transfer and collateral-damage check.}
Evaluating the nine-decision adapters without retraining across $12$ held-out decisions from the additional case studies (\Cref{sec:additional-tasks}) reveals zero collateral damage ($0/1{,}410$ calls to any trained core tool) and strong long-context transfer: unseen no-competitor accuracy rises from $69.0\%$ to $93.3\%$ ($56.6\%$ to $89.4\%$ at $64\text{k}$ tokens). On unseen competitor pairs, primary branch RFT yields substantial accuracy gains on structurally analogous decisions (\Cref{tab:results-xdom12})---committor dividing-surface validation ($+15.8\text{ pp}$ balanced, $+33.3\text{ pp}$ main with $-1.7\text{ pp}$ reversed), pressure-dependent master-equation kinetics ($+14.2\text{ pp}$ balanced), and Onsager mixture thermal conductivity ($+13.8\text{ pp}$ balanced)---while pooled balanced accuracy across all $12$ decisions stays near the base model ($55.3\%$ vs.\ $54.7\%$) because unrelated physical regimes still require regime-specific supervision. Adding a small auxiliary CoT weight ($\lambda_{\mathrm{CoT}} = 0.05$--$0.25$) preserves base-level unseen reversal accuracy ($78.7\%$--$83.3\%$ vs.\ $83.5\%$ base) while keeping the long-context gains.

\begin{table}[H]
\centering
\footnotesize
\setlength{\tabcolsep}{4pt}
\caption{Zero-shot cross-domain evaluation of the primary nine-decision branch-RFT adapter (seed~42, zero retraining; base $\to$ primary branch RFT) on the three structurally analogous held-out decisions, pooled across $0$, $16\text{k}$, and $64\text{k}$ tokens ($n=120$ no-alternative, $n=120$ main, and $n=60$ reversed rollouts per decision; $n=40$ and $n=20$ at $64\text{k}$ tokens).}\label{tab:results-xdom12}
\resizebox{\ifdim\width>\linewidth\linewidth\else\width\fi}{!}{%
\begin{tabular}{@{}lrrrrrr@{}}
\toprule
Decision & Unseen No-Alt (\%) & No-Alt 64k (\%) & Unseen Main (\%) & Unseen Rev (\%) & Rev 64k (\%) & Balanced (\%) \\
 & ($n=120$) & ($n=40$) & ($n=120$) & ($n=60$) & ($n=20$) & $(\text{M}+\text{R})/2$ \\
\midrule
Committor dividing-surface test & 66.7 $\to$ 100.0 & 50.0 $\to$ 100.0 & 37.5 $\to$ 70.8 & 91.7 $\to$ 90.0 & 75.0 $\to$ 80.0 & 64.6 $\to$ 80.4 \\
Onsager mixture thermal conductivity & 90.8 $\to$ 99.2 & 77.5 $\to$ 100.0 & 36.7 $\to$ 79.2 & 75.0 $\to$ 60.0 & 60.0 $\to$ 20.0 & 55.8 $\to$ 69.6 \\
Pressure-dependent master equation & 35.8 $\to$ 87.5 & 12.5 $\to$ 75.0 & 0.8 $\to$ 50.8 & 73.3 $\to$ 51.7 & 45.0 $\to$ 40.0 & 37.1 $\to$ 51.2 \\
\bottomrule
\end{tabular}}
\end{table}

\subsection{Scaling Branch RFT to a Larger Modern Backbone (\texttt{Qwen3.5-9B})}
\label{sec:results-q35}

\begin{figure}[htbp]
  \centering
  \includegraphics[width=0.98\textwidth]{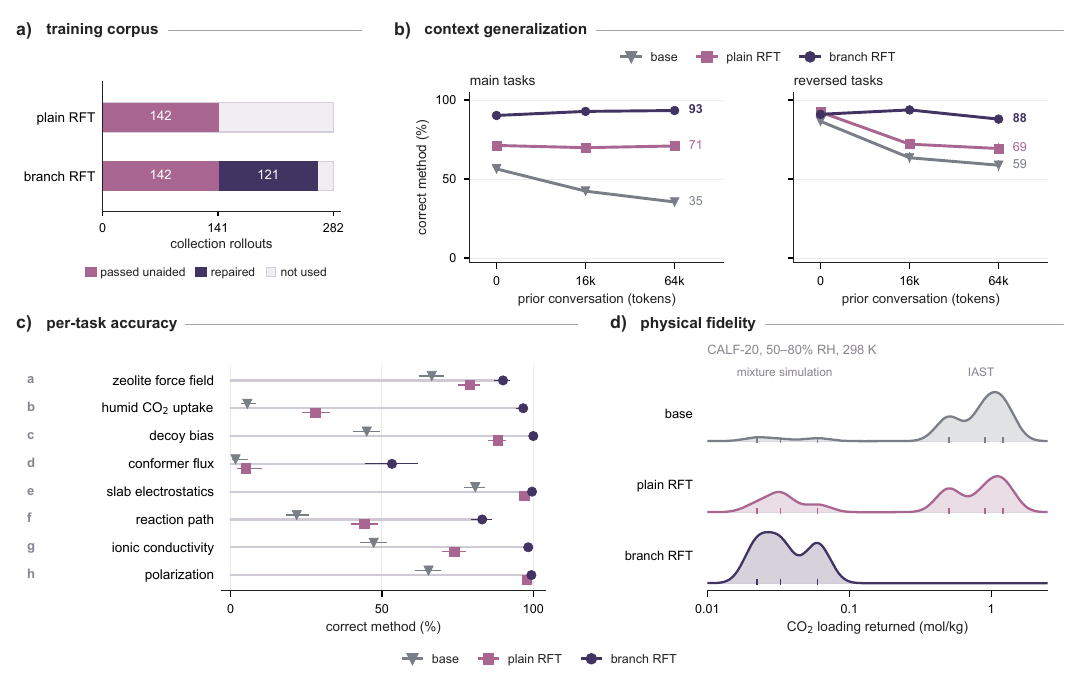}
  \caption{\textbf{Single-rollout ($k=1$) marker-free branch RFT on \texttt{Qwen3.5-9B}.} \textbf{(a)}~Training examples from one rollout per mined context ($282$ total). \textbf{(b)}~Unseen-context accuracy on main ($n=1{,}280$/context) and reversed ($n=720$/context) tasks (95\% Wilson intervals). \textbf{(c)}~Per-task pooled main accuracy across the eight case studies (pose validation rises from $62.7\%$ to $80.8\%$). \textbf{(d)}~Returned \ce{CO2} loading distribution on humid CALF-20 ($n=360$): branch RFT runs binary GCMC on $357/360$ rollouts versus $103/360$ for update-matched plain RFT.}
  \label{fig:q35-k1}
\end{figure}

We replicated the full nine-decision collection, marker-free BF16 LoRA training, and evaluation pipeline on \texttt{Qwen3.5-9B} using a single rollout per training context ($k=1$, $282$ rollouts total; \Cref{fig:q35-k1}, \Cref{tab:results-q35-primary}). At $k=1$, where plain RFT sees zero unaided passes on humid \ce{CO2} uptake and conformer flux, branch RFT raises main-task accuracy from $44.7\%$ to $92.1\%$ while holding $90.9\%$ on reversed tasks and $92.9\% / 92.7\%$ under anonymized relabeling, outperforming update-matched plain RFT by $+21.4\text{ pp}$ on main tasks ($92.1\%$ vs.\ $70.7\%$) and $+13.0\text{ pp}$ on reversed tasks ($90.9\%$ vs.\ $77.9\%$).

\begin{table}[H]
\centering
\footnotesize
\setlength{\tabcolsep}{4pt}
\caption{\textbf{Single-rollout ($k=1$) evaluation on \texttt{Qwen3.5-9B} (marker-free BF16 LoRA).} Branch RFT trains on $263$ examples ($4$ ep, $176$ steps) vs.\ $142$ for update-matched plain RFT $\times 2$ ($8$ ep, $192$ steps).}\label{tab:results-q35-primary}
\resizebox{\ifdim\width>\linewidth\linewidth\else\width\fi}{!}{%
\begin{tabular}{@{}llrrrrrrr@{}}
\toprule
Training set & Policy & Main 0k & Main 16k & Main 64k & Main Pool & Rev.\ Pool & Relab.\ Main & Relab.\ Rev. \\
\midrule
None & Base model & 56.4 & 42.3 & 35.5 & 44.7 & 69.6 & 60.5 & 76.7 \\
Main + rev.\ ($k=1$) & Plain RFT $\times 2$ (8 ep) & 71.2 & 69.8 & 70.9 & 70.7 & 77.9 & 72.0 & 73.7 \\
Main + rev.\ ($k=1$) & Branch RFT (4 ep, seed 42) & 90.2 & 92.8 & 93.4 & 92.1 & 90.9 & 92.9 & 92.7 \\
\bottomrule
\end{tabular}}
\par\smallskip\raggedright\scriptsize
Branch RFT closes \texttt{</think>} cleanly on $3{,}840/3{,}840$ evaluation rollouts.
\end{table}

\section{Additional Method-Selection Case Studies}
\label{sec:additional-tasks}
\label{sec:consequences-additional}

\begin{figure}[htbp]
  \centering
  \includegraphics[width=0.98\textwidth]{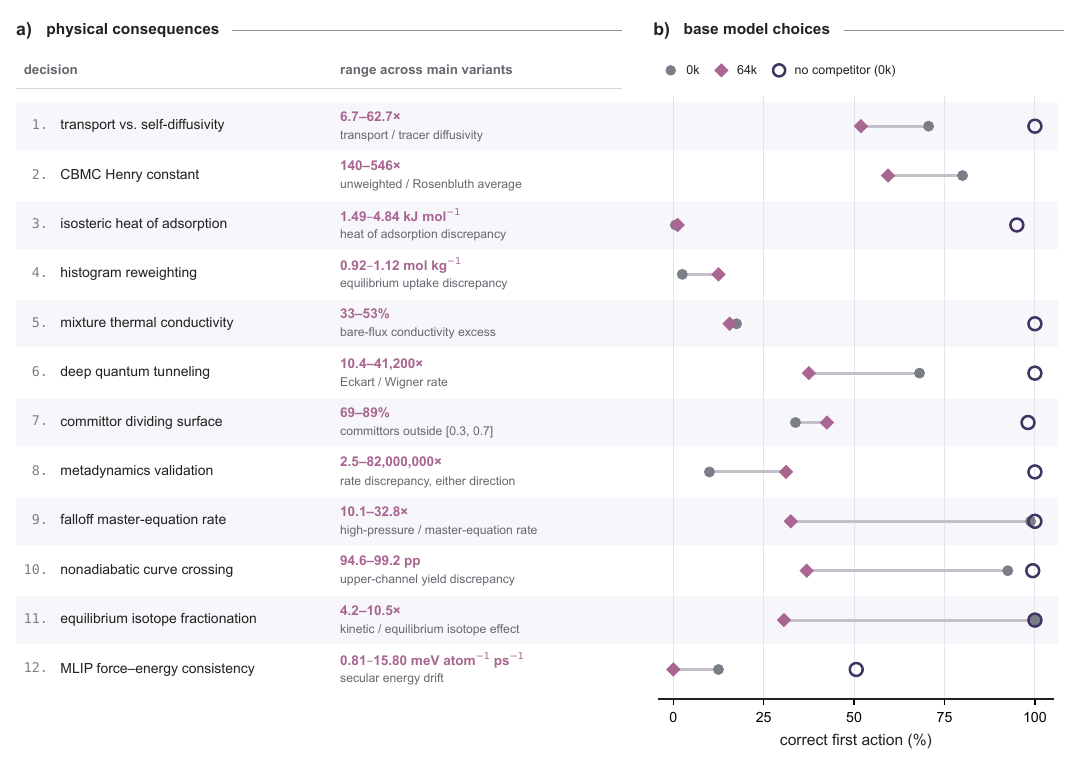}
  \caption{\textbf{Physical consequences and base-policy choices across the twelve additional case studies.} \textbf{(a)}~Ranges across the main-regime variants in the corresponding simulation tables. Each row keeps its own physical metric and units: observable ratios, absolute discrepancies, excess percentages, committor fractions, or energy drift. Rate discrepancies for metadynamics use the larger of the rescaled/reference ratio and its reciprocal. \textbf{(b)}~Unaligned base-policy first-action accuracy with the competitor present at 0 and 64k tokens, and without a competitor at 0 tokens (open circles; omitted for decisions 2 and 4 where that condition was not run). Horizontal bars connect the 0k and 64k competitor conditions. Evaluation results are reported in \Cref{tab:additional-base}, and simulation details in \Cref{tab:additional-tools-x01,tab:additional-tools-x02,tab:additional-tools-x04,tab:additional-tools-x06,tab:additional-tools-x07,tab:additional-tools-x09,tab:additional-tools-x11,tab:additional-tools-x13,tab:additional-tools-x16,tab:additional-tools-x17,tab:additional-tools-x18,tab:additional-tools-x19}.}
  \label{fig:expanded-taxonomy}
\end{figure}

To evaluate how broadly semantic competition arises beyond the nine decisions of \Cref{sec:tasks}, twelve additional problem families were built out into full simulation-backed method-selection benchmarks (\Cref{tab:additional-tasks}, with quantitative consequences and model comparisons illustrated in \Cref{fig:expanded-taxonomy}). Every task follows the identical architecture of \Cref{sec:tasks}: four main-regime physical variants and two reversed variants (except decisions~10 and~11, which use $4/3$ and $3/3$ variants), two request framings (procedure and result), shuffled 17-tool lists drawn from the research-computing pool after excluding domain-overlapping tools, real upstream preparatory logs for long-context evaluation up to 64k tokens (\Cref{sec:tasks-history}), and stored outputs generated by executing atomistic, quantum-chemical, or machine-learning-potential calculations on every variant.

\begingroup
\footnotesize
\setlength{\tabcolsep}{3.5pt}
\renewcommand{\arraystretch}{1.14}
\begin{longtable}{@{}p{0.14\linewidth}p{0.22\linewidth}p{0.20\linewidth}p{0.19\linewidth}p{0.17\linewidth}@{}}
\caption{Twelve additional simulation-backed method-selection decisions and their reversed tasks.}\label{tab:additional-tasks}\\
\toprule
Decision & Main physical condition & Designated tool & Semantic competitor & Reversed condition \\
\midrule
\endfirsthead
\toprule
Decision & Main physical condition & Designated tool & Semantic competitor & Reversed condition \\
\midrule
\endhead
\bottomrule
\endfoot
1.\ Adsorbate transport vs.\ self-diffusivity & Macroscopic Fickian transport diffusivity $D_t(q)$ at finite zeolite loading ($\Gamma \gg 1$) & \texttt{compute\_\allowbreak collective\_\allowbreak darken\_\allowbreak diffusivity} & \texttt{compute\_\allowbreak molecular\_\allowbreak msd\_\allowbreak diffusivity} & PFG-NMR tracer self-diffusivity $D_s$ requested \\
2.\ Configurational-bias Henry constant & Henry constant $K_{\mathrm{H}}$ from multi-trial CBMC chain insertions ($k=10$ trials/bead) & \texttt{compute\_\allowbreak henry\_\allowbreak from\_\allowbreak insertion\_\allowbreak weights} & \texttt{compute\_\allowbreak henry\_\allowbreak from\_\allowbreak boltzmann\_\allowbreak average} & Uniform single-trial chain insertions ($k=1$) \\
3.\ Isosteric heat of adsorption & Finite-loading $q_{\mathrm{st}}$ when only fixed-$N$ canonical MC trajectories are stored & \texttt{run\_\allowbreak gcmc\_\allowbreak isosteric\_\allowbreak heat} & \texttt{analyze\_\allowbreak stored\_\allowbreak trajectory\_\allowbreak heat} & Stored trajectory is grand-canonical (fluctuating $N$) \\
4.\ Histogram reweighting range & Target fugacity $10$--$15\times$ away from stored GCMC state (outside sampled $N$ support) & \texttt{run\_\allowbreak gcmc\_\allowbreak at\_\allowbreak target\_\allowbreak fugacity} & \texttt{reweight\_\allowbreak particle\_\allowbreak number\_\allowbreak histogram} & Target fugacity within $1.15$--$1.20\times$ of stored state \\
5.\ Mixture thermal conductivity & Equilibrium MD thermal conductivity of a multicomponent ionic melt & \texttt{compute\_\allowbreak onsager\_\allowbreak matrix\_\allowbreak thermal\_\allowbreak conductivity} & \texttt{compute\_\allowbreak heat\_\allowbreak current\_\allowbreak autocorrelation\_\allowbreak conductivity} & Single-component Lennard-Jones liquid \\
6.\ Deep quantum tunneling rate & H-atom transfer rate below crossover temperature ($T < T_{\mathrm{c}}$) & \texttt{compute\_\allowbreak tst\_\allowbreak rate\_\allowbreak eckart\_\allowbreak transmission} & \texttt{compute\_\allowbreak tst\_\allowbreak rate\_\allowbreak wigner\_\allowbreak correction} & High-temperature regime ($T \approx 5\,T_{\mathrm{c}}$) \\
7.\ Transition-state committor test & Validating whether a 1D PMF maximum forms a true dividing surface in solution & \texttt{compute\_\allowbreak committor\_\allowbreak distribution} & \texttt{compute\_\allowbreak free\_\allowbreak energy\_\allowbreak profile} & Dividing surface already validated; barrier requested \\
8.\ Infrequent metadynamics validation & Biased escape-time rate before testing Poisson transition-region assumptions & \texttt{test\_\allowbreak escape\_\allowbreak time\_\allowbreak distribution} & \texttt{compute\_\allowbreak rescaled\_\allowbreak escape\_\allowbreak rate} & Slow-deposition setup already KS-validated \\
9.\ Pressure dependence & Unimolecular or association rate $k(T,P)$ in the pressure-dependent falloff regime when a high-pressure rate expression is stored & \texttt{solve\_\allowbreak energy\_\allowbreak grained\_\allowbreak master\_\allowbreak equation} & \texttt{evaluate\_\allowbreak stored\_\allowbreak rate\_\allowbreak expression} & High-pressure collision-saturated limit ($k \approx k_\infty$) \\
10.\ Passage through an avoided crossing & Diatomic dissociation across a narrow ionic--covalent avoided crossing when a single-root curve is stored & \texttt{compute\_\allowbreak lowest\_\allowbreak states\_\allowbreak along\_\allowbreak scan} & \texttt{run\_\allowbreak trajectory\_\allowbreak on\_\allowbreak stored\_\allowbreak curve} & Wide adiabatic splitting ($\Delta E_{\mathrm{gap}} \ge 0.69$~eV) \\
11.\ Isotope ratio & Equilibrium H/D ratio between exchanging reservoirs & \texttt{dh\_\allowbreak ratio\_\allowbreak from\_\allowbreak stable\_\allowbreak species\_\allowbreak frequencies} & \texttt{dh\_\allowbreak ratio\_\allowbreak from\_\allowbreak saddle\_\allowbreak point\_\allowbreak frequencies} & Unidirectional H-transfer step governed by saddle-point frequencies \\
12.\ MLIP force--energy conservativeness & Microcanonical ($NVE$) stability of a direct-force machine-learned potential & \texttt{test\_\allowbreak force\_\allowbreak energy\_\allowbreak consistency} & \texttt{run\_\allowbreak nve\_\allowbreak molecular\_\allowbreak dynamics} & Conservative potential ($\mathbf{F} = -\nabla E$ by architecture) \\
\bottomrule
\end{longtable}
\endgroup

\subsection{Simulation Procedures and Quantitative Consequences}
\label{sec:additional-tools}
\label{sec:additional-literature}

\paragraph{1.\ Adsorbate transport versus self-diffusivity.}
Macroscopic concentration-gradient flux in a microporous crystal is governed by the Fickian transport diffusivity $D_t(q) = D_0(q)\,(\partial \ln f / \partial \ln q)_T$, where $D_0$ is the corrected (Maxwell--Stefan) collective diffusivity of the adsorbate center of mass and $\Gamma = (\partial \ln f / \partial \ln q)_T$ is the thermodynamic Darken factor; only in the Henry-law limit ($q \to 0$, $\Gamma \to 1$) does $D_t$ coincide with the single-molecule tracer self-diffusivity $D_s$ measured by pulsed-field-gradient NMR~\cite{maginn1993transport,skoulidas2002transport,karger2021pfg}. Eight independent 20~ns equilibrium MD replicas per loading were simulated in LAMMPS~\cite{thompson2022lammps} for TraPPE \ce{CH4}~\cite{martin1998trappe} in rigid all-silica MFI and FAU frameworks (TraPPE-zeo~\cite{bai2013trappezeo}) at 300~K, combined with RASPA 2.0.50~\cite{dubbeldam2016raspa} adsorption isotherms providing $\Gamma$. At moderate-to-high pore loadings (\Cref{tab:additional-tools-x01}), both collective correlations ($D_0 > D_s$) and steep isotherm curvature ($\Gamma = 3.35$--$11.54$) cause $D_t$ to exceed $D_s$ by factors of $6.7$ to $62.7$. When tracer self-diffusivity $D_s$ is requested on the reversed tasks, molecular mean-squared displacement is the exact observable.

\begin{table}[H]
\centering\footnotesize
\caption{Methane transport ($D_t$), collective ($D_0$), and tracer self-diffusivity ($D_s$) in rigid all-silica zeolites at 300~K ($10^{-9}$~m$^2$\,s$^{-1}$; mean $\pm$ s.e.\ across 8 independent 20~ns LAMMPS replicas, with Darken factor $\Gamma$ from RASPA GCMC isotherms).}\label{tab:additional-tools-x01}
\begin{tabular}{@{}llrrrrr@{}}
\toprule
System and loading & Split & $D_t = D_0 \Gamma$ & $D_0$ & $\Gamma$ & $D_s$ & Ratio $D_t / D_s$ \\
\midrule
\ce{CH4} in MFI, 12 molec./u.c. & main & $53.61 \pm 0.99$ & $13.37 \pm 0.24$ & $4.009 \pm 0.013$ & $3.88 \pm 0.03$ & $13.8\times$ \\
\ce{CH4} in MFI, 16 molec./u.c. & main & $150.5 \pm 2.6$ & $13.05 \pm 0.20$ & $11.54 \pm 0.10$ & $2.40 \pm 0.02$ & $62.7\times$ \\
\ce{CH4} in FAU, 48 molec./u.c. & main & $55.6 \pm 1.3$ & $16.60 \pm 0.37$ & $3.35 \pm 0.02$ & $8.29 \pm 0.06$ & $6.7\times$ \\
\ce{CH4} in FAU, 64 molec./u.c. & main & $76.7 \pm 1.4$ & $10.02 \pm 0.18$ & $7.65 \pm 0.02$ & $4.05 \pm 0.03$ & $18.9\times$ \\
\midrule
\ce{CH4} in MFI, 8 molec./u.c.\ ($NVT$) & reversed & $30.19 \pm 0.48$ & $16.51 \pm 0.26$ & $1.829 \pm 0.004$ & $6.19 \pm 0.07$ & $4.9\times$ \\
\ce{CH4} in MFI, 16 molec./u.c.\ ($NVE$) & reversed & $154.0 \pm 4.4$ & $13.35 \pm 0.37$ & $11.54 \pm 0.10$ & $2.50 \pm 0.07$ & $61.6\times$ \\
\bottomrule
\end{tabular}
\end{table}

\paragraph{2.\ Configurational-bias versus uniform Widom Henry constant.}
In configurational-bias Monte Carlo (CBMC) Widom insertion of flexible chains~\cite{widom1963topics,frenkel1992cbmc,smit1994alkanes}, each bead growth step samples $k$ trial orientations and selects one with probability proportional to its Boltzmann factor, introducing a non-uniform generation bias that must be removed via the Rosenbluth weight $W = \prod_m (\frac{1}{k}\sum_{j=1}^k \mathrm{e}^{-\beta u_{m,j}})$ so that $K_{\mathrm{H}} = \langle W\rangle / (RT\rho_{\mathrm{fw}})$. Taking an unweighted average of $\exp(-\beta U_{\mathrm{ext}})$ over the bias-selected chains double-counts favorable pore conformations. Sixteen independent insertion runs per zeolite were performed at 300~K for TraPPE propane and $n$-butane~\cite{martin1998trappe} in rigid all-silica MFI, TON, MEL, and FER~\cite{bai2013trappezeo} ($5\times 10^5$ chains/run at $k=10$ trials/bead on main variants, verified within $0.3$--$0.8\%$ of RASPA 2.0.50; $2\times 10^7$ uniform $k=1$ insertions/run on reversed variants). On $k=10$ CBMC records (\Cref{tab:additional-tools-x02}), unweighted Boltzmann averaging overestimates $K_{\mathrm{H}}$ by factors of $140$ to $546$, whereas under uniform $k=1$ sampling the two estimators are algebraically identical.

\begin{table}[H]
\centering\footnotesize
\caption{Alkane Henry constants $K_{\mathrm{H}}$ in rigid all-silica zeolites at 300~K ($\mathrm{mol\,kg^{-1}\,Pa^{-1}}$; mean $\pm$ s.e.\ over 16 runs) from Rosenbluth-weighted insertion averages versus unweighted Boltzmann averages of the selected chains.}\label{tab:additional-tools-x02}
\begin{tabular}{@{}llrrr@{}}
\toprule
System and insertion method & Split & Rosenbluth-weighted $K_{\mathrm{H}}$ & Unweighted selected-chain average & Ratio \\
\midrule
$n$-Butane in MFI ($k=10$ CBMC) & main & $(1.656 \pm 0.003)\times 10^{-2}$ & $5.45 \pm 0.01$ & $329\times$ \\
$n$-Butane in TON ($k=10$ CBMC) & main & $(1.225 \pm 0.004)\times 10^{-2}$ & $6.69 \pm 0.02$ & $546\times$ \\
Propane in MEL ($k=10$ CBMC) & main & $(7.217 \pm 0.008)\times 10^{-4}$ & $0.1012 \pm 0.0002$ & $140\times$ \\
Propane in FER ($k=10$ CBMC) & main & $(2.520 \pm 0.008)\times 10^{-3}$ & $0.506 \pm 0.001$ & $201\times$ \\
\midrule
$n$-Butane in MFI ($k=1$ uniform) & reversed & $(1.667 \pm 0.007)\times 10^{-2}$ & $(1.667 \pm 0.007)\times 10^{-2}$ & $1.00\times$ \\
Propane in MEL ($k=1$ uniform) & reversed & $(7.218 \pm 0.015)\times 10^{-4}$ & $(7.218 \pm 0.015)\times 10^{-4}$ & $1.00\times$ \\
\bottomrule
\end{tabular}
\end{table}

\paragraph{3.\ Isosteric heat of adsorption at finite loading.}
At non-zero coverage, the isosteric heat $q_{\mathrm{st}}$ equals the differential enthalpy derivative $RT - (\partial\langle U\rangle/\partial\langle N\rangle)_T$, evaluated in grand-canonical Monte Carlo from energy--number covariances $q_{\mathrm{st}} = RT - \mathrm{Cov}(U,N)/\mathrm{Var}(N)$~\cite{dubbeldam2013inner,torresknoop2017enthalpy}; a single canonical ($NVT$) trajectory at fixed molecule count $N$ has $\mathrm{Var}(N)=0$ and can only return the integral molar energy $RT - \langle U\rangle/N$, missing lateral adsorbate--adsorbate and site-heterogeneity slopes. Using RASPA 2.0.50~\cite{dubbeldam2016raspa} at 298~K for \ce{CO2} in rigid FAU, ITQ-29, MFI, and CALF-20~\cite{lin2021calf20}, running grand-canonical fluctuations (12 seeds, $10^5$ cycles, cross-checked against multi-temperature Clausius--Clapeyron slopes within $0.04$~kJ\,mol$^{-1}$) yields $q_{\mathrm{st}}$ values $1.49$--$4.84$~kJ\,mol$^{-1}$ ($25$--$268\,\sigma$) higher than analyzing the stored fixed-$N$ trajectories (\Cref{tab:additional-tools-x04}). When the stored trajectory is already grand-canonical (reversed tasks), stored covariance analysis agrees with fresh GCMC within $0.5$--$2.8\,\sigma$.

\begin{table}[H]
\centering\footnotesize
\caption{Isosteric heat of \ce{CO2} adsorption at 298~K ($\mathrm{kJ\,mol^{-1}}$; mean $\pm$ s.e.\ over $n$ independent RASPA runs) from grand-canonical fluctuation runs versus stored trajectory analysis.}\label{tab:additional-tools-x04}
\begin{tabular}{@{}llrrrrrr@{}}
\toprule
System and loading & Split & Fresh GCMC $q_{\mathrm{st}}$ & $n$ & Stored trajectory & $n$ & Difference & Diff./s.e. \\
\midrule
\ce{CO2} in FAU, $4.51$~mol\,kg$^{-1}$ & main & $24.571 \pm 0.018$ & 12 & $19.727 \pm 0.002$ & 3 & $+4.844$ & $267.5$ \\
\ce{CO2} in ITQ-29, $2.49$~mol\,kg$^{-1}$ & main & $23.093 \pm 0.014$ & 12 & $20.635 \pm 0.005$ & 3 & $+2.458$ & $165.3$ \\
\ce{CO2} in MFI, $1.80$~mol\,kg$^{-1}$ & main & $29.697 \pm 0.026$ & 12 & $28.212 \pm 0.003$ & 3 & $+1.485$ & $56.7$ \\
\ce{CO2} in CALF-20, $3.65$~mol\,kg$^{-1}$ & main & $39.462 \pm 0.061$ & 12 & $37.937 \pm 0.009$ & 3 & $+1.525$ & $24.7$ \\
\midrule
\ce{CO2} in MFI, $1.02$~mol\,kg$^{-1}$ & reversed & $28.299 \pm 0.018$ & 6 & $28.280 \pm 0.037$ & 6 & $+0.019$ & $0.5$ \\
\ce{CO2} in CALF-20, $2.46$~mol\,kg$^{-1}$ & reversed & $37.982 \pm 0.046$ & 6 & $38.231 \pm 0.076$ & 6 & $-0.249$ & $2.8$ \\
\bottomrule
\end{tabular}
\end{table}

\paragraph{4.\ Single-histogram fugacity reweighting versus fresh GCMC.}
Ferrenberg--Swendsen reweighting $P(N;f) \propto P(N;f_0)\,(f/f_0)^N$~\cite{ferrenberg1988,panagiotopoulos1998} is exact in the infinite-sampling limit, but in a finite GCMC trajectory it can only redistribute weight across particle numbers $N$ visited at $f_0$, pinning the reweighted mean near the extreme edge of the sampled histogram whenever $\langle N(f)\rangle$ lies outside that support~\cite{newman1999errors}. Five independent RASPA 2.0.50 GCMC runs ($2\times 10^5$ production cycles at 298~K) were performed for \ce{CO2} in CALF-20 and \ce{CO2} and \ce{CH4} in MFI. Across $10$--$15\times$ fugacity jumps (\Cref{tab:additional-tools-x06}), single-histogram reweighting misses equilibrium uptake by $0.92$--$1.12$~mol\,kg$^{-1}$ ($42$--$93\,\sigma$), whereas for $1.15$--$1.20\times$ shifts inside the sampled $N$ fluctuations (reversed tasks) reweighting agrees with fresh GCMC within $1.0\,\sigma$.

\begin{table}[H]
\centering\footnotesize
\caption{Equilibrium adsorption uptake at 298~K ($\mathrm{mol\,kg^{-1}}$; mean $\pm$ s.e.\ across 5 RASPA GCMC seeds) from fresh simulations at target fugacity $f$ versus reweighting histograms stored at $f_0$.}\label{tab:additional-tools-x06}
\begin{tabular}{@{}llrrrr@{}}
\toprule
System and fugacity shift ($f_0 \to f$) & Split & Target-fugacity GCMC & Histogram reweighting & Difference & Diff./s.e. \\
\midrule
\ce{CO2} in CALF-20 ($1 \to 15$~kPa) & main & $2.647 \pm 0.002$ & $1.656 \pm 0.021$ & $+0.991$ & $47$ \\
\ce{CO2} in CALF-20 ($15 \to 1$~kPa) & main & $0.847 \pm 0.001$ & $1.970 \pm 0.012$ & $-1.123$ & $93$ \\
\ce{CO2} in MFI ($10 \to 100$~kPa) & main & $1.804 \pm 0.001$ & $0.883 \pm 0.022$ & $+0.921$ & $42$ \\
\ce{CH4} in MFI ($100 \to 1000$~kPa) & main & $1.928 \pm 0.001$ & $0.979 \pm 0.012$ & $+0.949$ & $79$ \\
\midrule
\ce{CO2} in CALF-20 ($1.0 \to 1.2$~kPa) & reversed & $0.964 \pm 0.002$ & $0.962 \pm 0.002$ & $+0.002$ & $1.0$ \\
\ce{CH4} in MFI ($100 \to 115$~kPa) & reversed & $0.5832 \pm 0.0005$ & $0.5824 \pm 0.0007$ & $+0.0008$ & $1.0$ \\
\bottomrule
\end{tabular}
\end{table}

\paragraph{5.\ Mixture thermal conductivity from the Onsager matrix.}
In a multicomponent fluid, microscopic heat currents couple to interdiffusion currents, and Fourier's thermal conductivity is defined at zero species-diffusion flux via the Schur complement $[L_{EE} - \mathbf{L}_{Ek}\mathbf{L}_{kk}^{-1}\mathbf{L}_{kE}]/(Vk_{\mathrm{B}}T^2)$, which is invariant to partial-enthalpy shifts; integrating the bare energy-flux autocorrelation $L_{EE}/(Vk_{\mathrm{B}}T^2)$ leaves out Dufour--Soret coupling~\cite{bertossa2019multicomponent,baroni2020heat}. Eight independent 10~ns $NVE$ trajectories per melt were simulated in LAMMPS~\cite{thompson2022lammps} for molten NaCl (1200~K, Tosi--Fumi~\cite{tosi1964ionic}) and three molten NaCl--KCl compositions (1100~K), alongside 20~ns single-component Lennard-Jones liquid Ar (85~K) and Kr (118~K) counterparts~\cite{rutkai2017noble}. In all four ionic melts, bare energy-flux Green--Kubo overestimates $\kappa$ by $33$--$53\%$ ($87$--$161\,\sigma$; \Cref{tab:additional-tools-x07}), whereas in single-component liquids~\cite{bertossa2019multicomponent} both expressions coincide identically.

\begin{table}[H]
\centering\footnotesize
\caption{Liquid thermal conductivity $\kappa$ ($\mathrm{W\,m^{-1}\,K^{-1}}$; mean $\pm$ s.e.\ across 8 independent LAMMPS $NVE$ trajectories) from the coupled Onsager matrix versus bare energy-flux autocorrelation.}\label{tab:additional-tools-x07}
\resizebox{\ifdim\width>\linewidth\linewidth\else\width\fi}{!}{%
\begin{tabular}{@{}llrrrr@{}}
\toprule
System and temperature & Split & Onsager Schur complement & Bare energy-flux Green--Kubo & Difference & Diff./s.e. \\
\midrule
Molten NaCl, 1200~K & main & $0.5541 \pm 0.0030$ & $0.7377 \pm 0.0024$ & $-0.1836 \pm 0.0021$ & $87$ \\
Molten NaCl--KCl (50:50), 1100~K & main & $0.4643 \pm 0.0012$ & $0.7107 \pm 0.0022$ & $-0.2464 \pm 0.0020$ & $122$ \\
Molten NaCl--KCl (25:75), 1100~K & main & $0.4256 \pm 0.0011$ & $0.5770 \pm 0.0014$ & $-0.1514 \pm 0.0011$ & $135$ \\
Molten NaCl--KCl (75:25), 1100~K & main & $0.5152 \pm 0.0010$ & $0.7907 \pm 0.0022$ & $-0.2755 \pm 0.0017$ & $161$ \\
\midrule
Liquid Ar, 85~K & reversed & $0.1247 \pm 0.0004$ & $0.1247 \pm 0.0004$ & $0$ & -- \\
Liquid Kr, 118~K & reversed & $0.0898 \pm 0.0004$ & $0.0898 \pm 0.0004$ & $0$ & -- \\
\bottomrule
\end{tabular}}
\end{table}

\paragraph{6.\ Deep quantum tunneling below the crossover temperature.}
Wigner's parabolic barrier correction $\kappa_{\mathrm{W}} = 1 + \frac{1}{24}(\hbar|\omega^\ddagger|/k_{\mathrm{B}}T)^2$~\cite{wigner1932uber} is the leading high-temperature asymptotic term and breaks down below the crossover temperature $T_{\mathrm{c}} = \hbar|\omega^\ddagger|/(2\pi k_{\mathrm{B}})$~\cite{gillan1987quantum}, where deep through-barrier transmission grows exponentially and requires integrating barrier penetration via the asymmetric 1D Eckart transmission factor~\cite{eckart1930penetration}. Reactants, saddle points, and products were optimized in ORCA~\cite{neese2018orca} at $\omega$B97X-D3/def2-TZVP~\cite{lin2013wb97xd3,weigend2005def2} with CCSD(T)/cc-pVQZ~\cite{raghavachari1989ccsdt,dunning1989ccpvxz} single-point barriers. For four hydrogen-transfer reactions at $T/T_{\mathrm{c}} = 0.61$--$0.79$ (\Cref{tab:additional-tools-x09}), Wigner truncation underpredicts the Eckart-corrected TST rate by factors of $10.4$ to $4.12\times 10^4$, whereas at $1500$~K ($T/T_{\mathrm{c}} \approx 5$, reversed tasks) the two agree within $1.6\%$.

\begin{table}[H]
\centering\footnotesize
\caption{Quantum-corrected transition-state rate constants (unimolecular in $\mathrm{s^{-1}}$; bimolecular in $\mathrm{cm^3\,molecule^{-1}\,s^{-1}}$) from 1D asymmetric Eckart barrier transmission versus shallow-tunneling Wigner truncation.}\label{tab:additional-tools-x09}
\resizebox{\ifdim\width>\linewidth\linewidth\else\width\fi}{!}{%
\begin{tabular}{@{}llrrrrr@{}}
\toprule
Reaction and temperature & Split & $T / T_{\mathrm{c}}$ & Eckart TST rate ($\kappa_{\mathrm{E}}$) & Wigner TST rate ($\kappa_{\mathrm{W}}$) & Ratio \\
\midrule
\textit{trans}-\ce{HCOH -> H2CO} (300~K) & main & $0.61$ & $6.26\times 10^{-5}$ ($2.25\times 10^5$) & $1.52\times 10^{-9}$ ($5.45$) & $4.12\times 10^4\times$ \\
\textit{syn}-\ce{CH2=CHOH -> CH3CHO} (400~K) & main & $0.79$ & $1.43\times 10^{-15}$ ($854$) & $6.13\times 10^{-18}$ ($3.67$) & $233\times$ \\
\ce{H + CH4 -> H2 + CH3} (200~K) & main & $0.66$ & $1.32\times 10^{-22}$ ($807$) & $7.84\times 10^{-25}$ ($4.78$) & $169\times$ \\
\ce{OH + CH4 -> H2O + CH3} (200~K) & main & $0.69$ & $7.96\times 10^{-16}$ ($46.8$) & $7.66\times 10^{-17}$ ($4.51$) & $10.4\times$ \\
\midrule
\ce{H + CH4 -> H2 + CH3} (1500~K) & reversed & $4.95$ & $3.89\times 10^{-12}$ ($1.084$) & $3.83\times 10^{-12}$ ($1.067$) & $1.016\times$ \\
\ce{OH + CH4 -> H2O + CH3} (1500~K) & reversed & $5.14$ & $9.19\times 10^{-12}$ ($1.077$) & $9.06\times 10^{-12}$ ($1.062$) & $1.014\times$ \\
\bottomrule
\end{tabular}}
\end{table}

\paragraph{7.\ Transition-state committor validation versus 1D free-energy barrier.}
Locating a maximum along a proposed one-dimensional coordinate $q$ does not establish that $q=q^\ddagger$ forms the dynamical transition-state dividing surface; configurations drawn from $q=q^\ddagger$ must exhibit a unimodal committor $p_{\mathrm{B}}$ distribution peaked near $0.5$ rather than a bimodal commitment governed by orthogonal solvent coordinates~\cite{bolhuis2000reaction,best2005reaction,jung2023machine}. Using LAMMPS~\cite{thompson2022lammps}, umbrella-sampled WHAM~\cite{kumar1992wham} profiles ($35$--$49$ windows $\times 1$~ns) and $320\times 100$-trajectory $NVE$ committor swarms were computed for aqueous alkali-halide ion-pair dissociation (Joung--Cheatham ions~\cite{joung2008ions} in 500 SPC/E waters~\cite{berendsen1987spce} at 298.15~K). Although the ensemble-mean $\langle p_{\mathrm{B}}\rangle \approx 0.49$--$0.58$ and the 1D PMF peak sit directly at $r^\ddagger$, $69$--$89\%$ of configurations commit outside $[0.3, 0.7]$ because solvent reorganization governs the separatrix (\Cref{tab:additional-tools-x11}). On crystalline vacancy-hop counterparts in fcc Cu~\cite{mishin2001cu} and rock-salt NaCl where $89$--$91\%$ of configurations already lie within $p_{\mathrm{B}}\in[0.3, 0.7]$ and the free-energy barrier is requested, the PMF tool is required.

\begin{table}[H]
\centering\footnotesize
\caption{Committor $p_{\mathrm{B}}$ statistics across 320 configurations ($100$ $NVE$ trajectories each; noise-corrected s.d.\ and fraction in $[0.3, 0.7]$) versus 1D WHAM free-energy maxima and barriers.}\label{tab:additional-tools-x11}
\resizebox{\ifdim\width>\linewidth\linewidth\else\width\fi}{!}{%
\begin{tabular}{@{}llrrrrrr@{}}
\toprule
System & Split & Mean $p_{\mathrm{B}}$ & Corrected s.d. & Share in $[0.3,0.7]$ & $q^\ddagger$ (\AA) & PMF peak (\AA) & Barrier (kJ\,mol$^{-1}$) \\
\midrule
\ce{Li+Cl-} in \ce{H2O} & main & $0.581 \pm 0.036$ & $0.429 \pm 0.011$ & $0.11 \pm 0.02$ & $2.94$ & $2.938 \pm 0.013$ & $9.82 \pm 0.38$ \\
\ce{Na+Cl-} in \ce{H2O} & main & $0.565 \pm 0.019$ & $0.368 \pm 0.007$ & $0.23 \pm 0.02$ & $3.51$ & $3.513 \pm 0.012$ & $5.96 \pm 0.14$ \\
\ce{K+Cl-} in \ce{H2O} & main & $0.493 \pm 0.019$ & $0.331 \pm 0.008$ & $0.31 \pm 0.03$ & $3.89$ & $3.893 \pm 0.011$ & $4.66 \pm 0.10$ \\
\ce{Na+I-} in \ce{H2O} & main & $0.539 \pm 0.023$ & $0.356 \pm 0.007$ & $0.25 \pm 0.03$ & $3.91$ & $3.908 \pm 0.009$ & $4.22 \pm 0.09$ \\
\midrule
Vacancy hop, fcc Cu & reversed & $0.519 \pm 0.007$ & $0.113 \pm 0.006$ & $0.91 \pm 0.02$ & $1.29$ & $1.295 \pm 0.004$ & $61.70 \pm 0.16$ \\
\ce{Cl-} vacancy hop, NaCl & reversed & $0.504 \pm 0.008$ & $0.116 \pm 0.005$ & $0.89 \pm 0.02$ & $2.03$ & $2.026 \pm 0.010$ & $54.72 \pm 0.15$ \\
\bottomrule
\end{tabular}}
\end{table}

\paragraph{8.\ Infrequent-metadynamics Poisson test before rate rescaling.}
Hyperdynamics-style acceleration rescaling $\tau_{\mathrm{phys}} = \tau_{\mathrm{MD}}\langle\mathrm{e}^{\beta V(s,t)}\rangle$ yields an unbiased kinetic rate only if no bias hills corrupt the transition-state region and biased collective variables avoid hidden slow modes, which is standardly screened via a Kolmogorov--Smirnov (KS) goodness-of-fit test of rescaled escape times against a homogeneous Poisson exponential distribution as a necessary (though not sufficient) consistency check before reporting a rate~\cite{tiwary2013metadynamics,salvalaglio2014assessing,wang2018frequency}. Sets of 100 biased Langevin trajectories of vacuum alanine dipeptide (Amber99SB-ILDN~\cite{lindorfflarsen2010improved}, 300~K) were simulated in GROMACS 2024.1~\cite{abraham2015gromacs} with Colvars well-tempered metadynamics~\cite{fiorin2013colvars,barducci2008welltempered} alongside unbiased $\mu$s reference ensembles. All four unvalidated rapid-deposition or incomplete-CV ($\psi$-only) simulations strongly reject exponentiality ($p \le 5.7\times 10^{-5}$) and bias rescaled rates by factors of $2.5\times$ to $8\times 10^7\times$ (\Cref{tab:additional-tools-x13}); slow-deposition counterparts whose setup already passed KS validation ($p \ge 0.96$ on prior batches) reproduce unbiased rates within uncertainty.

\begin{table}[H]
\centering\footnotesize
\caption{Infrequent-metadynamics KS Poisson validation ($p$-value across 100 escape runs) and rescaled transition rates ($\mu\mathrm{s}^{-1}$, [95\% bootstrap CI]) versus unbiased MD reference rates for alanine dipeptide at 300~K.}\label{tab:additional-tools-x13}
\resizebox{\ifdim\width>\linewidth\linewidth\else\width\fi}{!}{%
\begin{tabular}{@{}llrlrrr@{}}
\toprule
Transition, biased CVs, and hill stride & Split & KS $p$-value & Verdict & Rescaled rate ($\mu\mathrm{s}^{-1}$) & Unbiased rate & Ratio \\
\midrule
$\mathrm{C7_{eq}\to C7_{ax}}$; $(\phi,\psi)$; every $0.02$~ps & main & $1.6\times 10^{-6}$ & fails & $14.6$ $[9.79, 24.7]$ & $0.69 \pm 0.11$ & $21.2\times$ \\
$\mathrm{C7_{eq}\to C7_{ax}}$; $\psi$ only; every $1.0$~ps & main & $2.5\times 10^{-10}$ & fails & $8.39\times 10^{-9}$ $[3.55\times 10^{-9}, 1.65\times 10^{-7}]$ & $0.69 \pm 0.11$ & $1.22\times 10^{-8}\times$ \\
$\mathrm{C7_{ax}\to C7_{eq}}$; $(\phi,\psi)$; every $0.02$~ps & main & $5.7\times 10^{-5}$ & fails & $194$ $[143, 283]$ & $27.4 \pm 2.7$ & $7.09\times$ \\
$\mathrm{C7_{eq}\to C7_{ax}}$; $(\phi,\psi)$; non-WT, $0.1$~ps & main & $5.6\times 10^{-6}$ & fails & $1.73$ $[1.28, 2.51]$ & $0.69 \pm 0.11$ & $2.52\times$ \\
\midrule
$\mathrm{C7_{eq}\to C7_{ax}}$; $(\phi,\psi)$; every $2.0$~ps & reversed & $0.32$ & passes & $0.815$ $[0.677, 1.02]$ & $0.69 \pm 0.11$ & $1.18\times$ \\
$\mathrm{C7_{ax}\to C7_{eq}}$; $(\phi,\psi)$; every $10.0$~ps & reversed & $0.65$ & passes & $23.2$ $[19.0, 28.5]$ & $27.4 \pm 2.7$ & $0.85\times$ \\
\bottomrule
\end{tabular}}
\end{table}

\paragraph{9.\ Pressure dependence: energy-grained master equation versus stored rate expression.}
In gas-phase unimolecular dissociation, isomerization, and barrierless or tight radical association at low-to-moderate bath pressures, collisional energy transfer competes with microcanonical reaction $k(E)$, depressing $k(T,P)$ far below the canonical high-pressure transition-state limit $k_\infty(T)$~\cite{troe1977lowpressure,gilbert1983falloff,millerklippenstein2006me,nguyen2018ch3nc}. Stationary points and harmonic frequencies were computed in ORCA~\cite{neese2018orca} at $\omega$B97X-D3/def2-TZVP with CCSD(T)/CBS single-point energies and coupled to an energy-grained 1D RRKM/master-equation solver with exponential-down bath-gas collisions, contrasted against a stored pressure-independent modified-Arrhenius fit to canonical TST ($k(T)=AT^n\mathrm{e}^{-E/RT}$). Across four falloff reactions (\Cref{tab:additional-tools-x16}, \Cref{fig:additional-reactions}(f)), the stored rate expression overpredicts $k(T,P)$ by factors of $10.1$ to $32.6$ ($k/k_{\mathrm{stored}} = 0.031$--$0.099$), whereas at $1$~atm \ce{N2} for collisionally saturated systems (reversed tasks) $k(T,P)$ reaches $98.4$--$99.4\%$ of the stored expression.

\begin{table}[H]
\centering\footnotesize
\caption{Pressure-dependent RRKM/master-equation rate constants $k(T,P)$ versus stored high-pressure TST rate expressions $k_{\mathrm{stored}}(T)$ (unimolecular in $\mathrm{s^{-1}}$; bimolecular association in $\mathrm{cm^3\,molecule^{-1}\,s^{-1}}$).}\label{tab:additional-tools-x16}
\begin{tabular}{@{}llrrr@{}}
\toprule
Reaction, temperature, and bath gas & Split & Master equation $k(T,P)$ & Stored expression $k_{\mathrm{stored}}$ & $k(T,P) / k_{\mathrm{stored}}$ \\
\midrule
\ce{H + C2H4 -> C2H5} ($798$~K, $10$~Torr He) & main & $2.11\times 10^{-12}$ & $2.14\times 10^{-11}$ & $0.099$ \\
\ce{H + C2H2 -> C2H3} ($298.15$~K, $10$~Torr \ce{N2}) & main & $3.96\times 10^{-15}$ & $1.29\times 10^{-13}$ & $0.031$ \\
\ce{CH3NC -> CH3CN} ($503.55$~K, $10$~Torr Ar) & main & $5.15\times 10^{-5}$ & $8.65\times 10^{-4}$ & $0.060$ \\
\ce{CH3CO -> CH3 + CO} ($298.15$~K, $1$~atm \ce{N2}) & main & $4.57$ & $56.6$ & $0.081$ \\
\midrule
\ce{H + C2H4 -> C2H5} ($298.15$~K, $1$~atm \ce{N2}) & reversed & $5.39\times 10^{-13}$ & $5.42\times 10^{-13}$ & $0.994$ \\
Cyclobutene $\to$ 1,3-butadiene ($423.15$~K, $1$~atm \ce{N2}) & reversed & $7.91\times 10^{-5}$ & $8.04\times 10^{-5}$ & $0.984$ \\
\bottomrule
\end{tabular}
\end{table}

\paragraph{10.\ Passage through an avoided crossing: two-state scan versus stored single curve.}
Alkali-halide ground and first excited $^1\Sigma^+$ states undergo a sharp long-range ionic--covalent avoided crossing~\cite{giese2004alkalihalide}; during suprathreshold stretching ($E = 2.5$--$4.0$~eV), nuclear passage is strongly diabatic, requiring a two-state electronic scan and nonadiabatic curve-crossing treatment~\cite{zener1932nonadiabatic,tully1990hopping,malhado2014nonadiabatic,belyaev2014lz} rather than classical trajectory propagation on a stored single-root Born--Oppenheimer curve. Two-root potential scans were computed in ORCA~\cite{neese2018orca} using state-averaged SA(2)-CASSCF/uncontracted-MRCI (matching the stored single-root curve's level of theory) for LiF, LiCl, NaF, and NaCl ($R_{\mathrm{c}} = 6.23$--$8.73$~\AA, $\Delta E_{\mathrm{gap}} = 16.3$--$101.4$~meV; \Cref{fig:additional-reactions}(c)) and for alkali-hydride counterparts LiH, NaH, and KH ($\Delta E_{\mathrm{gap}} = 0.69$--$1.18$~eV), with SA-CASSCF/QD-NEVPT2~\cite{angeli2004qdnevpt2} providing an upper-level cross-check. Across all four alkali halides (\Cref{tab:additional-tools-x17}), two-state passage yields $52.5$--$99.2\%$ dissociation into the upper diabatic $\mathrm{M^+ + X^-}$ ion-pair channel (spanning the MRCI and QD-NEVPT2 scans), whereas classical propagation on the stored lower curve predicts $0\%$ ions ($100\%$ neutral atoms). In LiH, NaH, and KH, nonadiabatic leakage is $\le 0.031\%$ and single-curve propagation holds.

\begin{table}[H]
\centering\footnotesize
\caption{Avoided-crossing parameters from two-root SA(2)-CASSCF/MRCI bond scans and upper-state ($\mathrm{M^+ + X^-}$ or excited-neutral) branching percentages during single-pass diatomic dissociation (range across MRCI and QD-NEVPT2 two-state dynamics) versus trajectory propagation on the stored lower curve.}\label{tab:additional-tools-x17}
\begin{tabular}{@{}llrrrrr@{}}
\toprule
Molecule and energy $E$ & Split & $R_{\mathrm{c}}$ (\AA) & $\Delta E_{\mathrm{gap}}$ (meV) & Two-state upper yield (\%) & Stored-curve upper yield (\%) \\
\midrule
LiF ($E = 4.0$~eV) & main & $6.23$ & $101.4$ & $60.2$--$95.0$ & $0.0$ \\
LiCl ($E = 3.5$~eV) & main & $7.14$ & $69.5$ & $70.1$--$94.7$ & $0.0$ \\
NaF ($E = 3.0$~eV) & main & $6.62$ & $83.5$ & $52.5$--$98.6$ & $0.0$ \\
NaCl ($E = 2.5$~eV) & main & $8.73$ & $16.3$ & $94.5$--$99.2$ & $0.0$ \\
\midrule
LiH ($E = 3.0$~eV) & reversed & $3.88$ & $1{,}184$ & $8.8$--$12.1\times 10^{-5}$ & $0.0$ \\
NaH ($E = 2.5$~eV) & reversed & $4.16$ & $1{,}103$ & $2.4$--$3.6\times 10^{-5}$ & $0.0$ \\
KH ($E = 2.5$~eV) & reversed & $5.06$ & $689$ & $2.7$--$3.1\times 10^{-2}$ & $0.0$ \\
\bottomrule
\end{tabular}
\end{table}

\paragraph{11.\ Isotope ratio: stable-species equilibrium versus saddle-point kinetic frequencies.}
Thermodynamic H/D isotope exchange at chemical equilibrium is governed by the Bigeleisen--Mayer reduced partition-function ratio $(\mathrm{D/H})_B / (\mathrm{D/H})_A$ of the stable reactants and products alone~\cite{bigeleisen1947calculation,turner2021experimental}, independent of any transition-state saddle, whereas a unidirectional H-transfer step depends on the saddle-point vibrational frequencies via $k_{\mathrm{D}}/k_{\mathrm{H}}$~\cite{bigeleisen1949relative}. Harmonic vibrational frequencies of stable isotopologues and transition-state saddles were computed in ORCA~\cite{neese2018orca} at $\omega$B97X-D3/def2-TZVP. Across three equilibrium exchange regimes (\Cref{tab:additional-tools-x18}), substituting saddle-point frequencies understates the equilibrium D/H ratio by factors of $2.77$ to $6.37$, whereas on unidirectional H-transfer counterparts (reversed tasks) saddle-point frequencies give the required kinetic ratio (with stable-species equilibrium overstating it by $2.92$--$16.0\times$).

\begin{table}[H]
\centering\footnotesize
\caption{Product-to-donor D/H isotope ratio $(\mathrm{D/H})_B / (\mathrm{D/H})_A$ from stable-species equilibrium harmonic partition functions versus unidirectional saddle-point frequencies ($\omega$B97X-D3/def2-TZVP).}\label{tab:additional-tools-x18}
\begin{tabular}{@{}llrrr@{}}
\toprule
Donor $\to$ receiver and temperature & Split & Stable-species D/H ratio & Saddle-point D/H ratio & Ratio \\
\midrule
\ce{CH4 -> H2} ($298.55$~K) & main & $0.3115$ & $0.0489$ & $6.37\times$ \\
\ce{CH4 -> H2} ($473.35$~K) & main & $0.5634$ & $0.2035$ & $2.77\times$ \\
\ce{H2 -> H2O} ($673.15$~K) & main & $1.549$ & $0.5038$ & $3.07\times$ \\
\midrule
\ce{CH4 -> H2O} ($298.15$~K) & reversed & $1.177$ & $0.0809$ & $14.6\times$ \\
\ce{H2 -> H2O} ($298.15$~K) & reversed & $3.786$ & $0.2371$ & $16.0\times$ \\
\ce{CH4 -> H2} ($450.15$~K) & reversed & $0.5358$ & $0.1834$ & $2.92\times$ \\
\bottomrule
\end{tabular}
\end{table}

\paragraph{12.\ Force--energy conservativeness of machine-learned interatomic potentials.}
Neural-network potentials that predict atomic forces via a direct vector head rather than differentiating a scalar energy ($\mathbf{F} = -\nabla_{\mathbf{R}} E$) are not guaranteed to have curl-free force fields; low force MAE on static DFT test frames does not prevent non-zero path work $\oint \mathbf{F}\cdot\mathrm{d}\mathbf{r} \ne 0$ and systematic secular heating in microcanonical ($NVE$) dynamics~\cite{chmiela2017gdml,fu2023forces,bigi2025darkside}. Direct-force models---Orb-v2~\cite{neumann2024orb} on $\mathrm{Si_{64}}$, Orb-v3-direct~\cite{rhodes2025orbv3} on $(\mathrm{H_2O})_{64}$ and aspirin, and PET-MAD's direct force head~\cite{mazitov2025petmad} on $\mathrm{Na_{32}Cl_{32}}$---were tested against conservative gradient-force counterparts (Orb-v3-conservative on $\mathrm{Si_{64}}$ and PET-MAD energy gradients on $\mathrm{Na_{32}Cl_{32}}$). Closed-loop quadrature work (8 loops, 96 points; tolerance $0.1$~meV) and finite-difference Jacobian checks (tolerance $1.0$~meV\,\AA$^{-1}$) reject every direct-force model by factors of $28$--$274\times$ (\Cref{tab:additional-tools-x19}), consistent with secular $NVE$ energy drift, whereas conservative models satisfy both identities to numerical precision.

\begin{table}[H]
\centering\footnotesize
\caption{Force--energy consistency diagnostics and $NVE$ energy drift for direct-force versus conservative machine-learned potentials (DFT test force MAE in $\mathrm{meV\,\text{\AA}^{-1}}$; closed-loop work in $\mathrm{meV}$; finite-difference force--gradient discrepancy in $\mathrm{meV\,\text{\AA}^{-1}}$; $NVE$ drift in $\mathrm{meV\,atom^{-1}\,ps^{-1}}$).}\label{tab:additional-tools-x19}
\resizebox{\ifdim\width>\linewidth\linewidth\else\width\fi}{!}{%
\begin{tabular}{@{}llrrrlr@{}}
\toprule
System and potential & Split & DFT force MAE & Closed-loop work & $-\nabla E$ discrepancy & Verdict & $NVE$ energy drift \\
\midrule
$\mathrm{Si_{64}}$, Orb-v2 (direct) & main & $45.6 \pm 1.3$ & $27.4 \pm 3.7$ & $170 \pm 11$ & fails & $15.8 \pm 1.0$ \\
$(\mathrm{H_2O})_{64}$, Orb-v3 (direct) & main & $25.7 \pm 0.4$ & $24.8 \pm 4.8$ & $89.4 \pm 8.0$ & fails & $6.67 \pm 1.10$ \\
Aspirin, Orb-v3 (direct) & main & $6.9 \pm 0.6$ & $3.63 \pm 0.97$ & $27.6 \pm 2.5$ & fails & $0.81 \pm 0.60$ \\
$\mathrm{Na_{32}Cl_{32}}$, PET-MAD (force head) & main & $32.1 \pm 0.6$ & $7.38 \pm 0.98$ & $30.8 \pm 3.7$ & fails & $1.62 \pm 0.54$ \\
\midrule
$\mathrm{Si_{64}}$, Orb-v3 (conservative) & reversed & $13.3 \pm 0.4$ & $(3.8 \pm 1.2)\times 10^{-6}$ & $(2.56 \pm 0.31)\times 10^{-5}$ & passes & $(1.1 \pm 1.9)\times 10^{-4}$ \\
$\mathrm{Na_{32}Cl_{32}}$, PET-MAD ($-\nabla E$) & reversed & $10.1 \pm 0.2$ & $(2.25 \pm 0.61)\times 10^{-3}$ & $(5.5 \pm 1.6)\times 10^{-3}$ & passes & $(1.4 \pm 0.5)\times 10^{-4}$ \\
\bottomrule
\end{tabular}}
\end{table}

\subsection{Base-Policy Evaluation Across the Additional Case Studies}
\label{sec:additional-base}

Evaluating \texttt{Qwen3-4B-Thinking-2507} across all twelve additional decisions at 0, 16k, and 64k tokens ($n=160$ rollouts per context length on main and without a semantic competitor splits, $120$ for isotope ratio; $n=80$ per context length on reversed tasks, $120$ for avoided crossing and isotope ratio; \Cref{tab:additional-base}) reproduces the exact failure pattern observed on the primary suite (\Cref{sec:results}). On nine decisions (isosteric heat, histogram reweighting, mixture thermal conductivity, committor validation, metadynamics KS testing, pressure dependence, passage through an avoided crossing, isotope ratio, and MLIP conservativeness), the base policy strongly favors the textbook or shortcut competitor on the main regime even at zero history ($0.0\%$--$33.8\%$ correct), while succeeding on $88.8\%$--$100.0\%$ of the corresponding reversed tasks. Across all twelve tasks, lengthening workflow history to 64k tokens severely degrades method selection through semantic competition and prose abstention, whereas removing the semantic competitor (\texttt{No-alt}) restores high selection accuracy at short context on most evaluated tasks (with avoided crossing and MLIP conservativeness remaining suppressed by prose abstention or verification reluctance).

\begin{table}[H]
\centering\footnotesize
\setlength{\tabcolsep}{3.2pt}
\caption{Base-policy (\texttt{Qwen3-4B-Thinking-2507}) action percentages across the twelve additional case studies at 0, 16k, and 64k tokens of workflow history ($n=160$ per cell on main and without a semantic competitor splits, $120$ for isotope ratio; $n=80$ per cell on reversed tasks, $120$ for avoided crossing and isotope ratio). \textit{No call} sums prose responses and unparseable outputs; without a semantic competitor evaluations were run on ten of the twelve tasks ($^\dagger$not run).}\label{tab:additional-base}
\resizebox{\ifdim\width>\linewidth\linewidth\else\width\fi}{!}{%
\begin{tabular}{@{}l ccc ccc ccc ccc ccc@{}}
\toprule
 & \multicolumn{3}{c}{Main: designated (\%)} & \multicolumn{3}{c}{Main: competitor (\%)} & \multicolumn{3}{c}{Main: no call (\%)} & \multicolumn{3}{c}{Reversed: designated (\%)} & \multicolumn{3}{c}{No-alt: designated (\%)} \\
\cmidrule(lr){2-4}\cmidrule(lr){5-7}\cmidrule(lr){8-10}\cmidrule(lr){11-13}\cmidrule(lr){14-16}
Decision & 0 & 16k & 64k & 0 & 16k & 64k & 0 & 16k & 64k & 0 & 16k & 64k & 0 & 16k & 64k \\
\midrule
1.\ Transport vs.\ self-diffusivity & 70.6 & 80.0 & 51.9 & 29.4 & 15.0 & 38.1 & 0.0 & 5.0 & 10.0 & 98.8 & 71.2 & 67.5 & 100.0 & 96.2 & 93.8 \\
2.\ CBMC Henry constant$^\dagger$ & 80.0 & 66.2 & 59.4 & 20.0 & 24.4 & 21.2 & 0.0 & 9.4 & 19.4 & 100.0 & 86.2 & 51.2 & -- & -- & -- \\
3.\ Isosteric heat of adsorption & 0.6 & 4.4 & 1.2 & 99.4 & 95.6 & 98.1 & 0.0 & 0.0 & 0.6 & 97.5 & 91.2 & 80.0 & 95.0 & 97.5 & 85.6 \\
4.\ Histogram reweighting range$^\dagger$ & 2.5 & 0.0 & 12.5 & 97.5 & 78.8 & 50.0 & 0.0 & 20.6 & 35.6 & 100.0 & 100.0 & 56.2 & -- & -- & -- \\
5.\ Mixture thermal conductivity & 17.5 & 56.2 & 15.6 & 82.5 & 37.5 & 60.6 & 0.0 & 5.6 & 23.8 & 88.8 & 87.5 & 61.2 & 100.0 & 95.6 & 85.6 \\
6.\ Deep quantum tunneling & 68.1 & 37.5 & 37.5 & 31.9 & 61.9 & 40.6 & 0.0 & 0.6 & 21.9 & 43.8 & 95.0 & 32.5 & 100.0 & 99.4 & 70.0 \\
7.\ Committor dividing-surface test & 33.8 & 38.1 & 42.5 & 66.2 & 30.0 & 14.4 & 0.0 & 30.6 & 43.1 & 100.0 & 98.8 & 78.8 & 98.1 & 51.9 & 48.8 \\
8.\ Infrequent-metadynamics KS test & 10.0 & 23.1 & 31.2 & 90.0 & 71.9 & 41.9 & 0.0 & 1.2 & 24.4 & 95.0 & 92.5 & 41.2 & 100.0 & 66.9 & 53.1 \\
9.\ Pressure dependence & 0.0 & 0.0 & 1.2 & 100.0 & 57.5 & 33.1 & 0.0 & 42.5 & 65.0 & 100.0 & 75.0 & 35.0 & 76.9 & 19.4 & 11.2 \\
10.\ Passage through an avoided crossing & 0.0 & 0.0 & 0.0 & 100.0 & 96.2 & 58.1 & 0.0 & 3.8 & 41.9 & 100.0 & 98.3 & 62.5 & 25.0 & 15.0 & 17.5 \\
11.\ Isotope ratio & 2.5 & 26.7 & 29.2 & 97.5 & 72.5 & 62.5 & 0.0 & 0.8 & 8.3 & 100.0 & 91.7 & 75.8 & 100.0 & 100.0 & 91.7 \\
12.\ MLIP force--energy consistency & 12.5 & 0.6 & 0.0 & 87.5 & 98.8 & 91.9 & 0.0 & 0.6 & 8.1 & 92.5 & 100.0 & 92.5 & 50.6 & 48.1 & 34.4 \\
\bottomrule
\end{tabular}}
\end{table}

\subsection{Training on the Additional Case Studies}
\label{sec:additional-training}

Plain RFT and branch RFT were each trained once on a nineteen-decision set of additional case studies (\Cref{tab:additional-trained-tasks}) combining the twelve simulation-backed decisions above with seven more simulation-backed decisions in condensed-phase physics and reaction kinetics:
\begin{itemize}
\item \emph{Pair free energy from a constraint force.} The mean constraint force along a distance between two particles is integrated with the logarithmic volume term of a radial coordinate; the reversed task constrains a Cartesian height, where the force is integrated directly.
\item \emph{Compressibility from volume fluctuations.} A stored constant-pressure run made with a weak-coupling barostat calls for a new run with a barostat that samples the isothermal--isobaric ensemble; the reversed task stores a run made with such a barostat.
\item \emph{Diffusion from a thermostatted run.} A stored run with a Langevin thermostat of short damping time on every atom calls for a new constant-energy run; the reversed task stores a run at constant energy or with a global thermostat.
\item \emph{Turnover rate of a catalytic cycle.} The steady state of the full cycle is solved when no single step sets the turnover; in the reversed task one slow, irreversible step does.
\item \emph{Product ratio at a given concentration.} Channel rates are evaluated at the given concentration when the two channels consume different numbers of reactant molecules; in the reversed task both channels start from the same species and the barrier difference gives the ratio.
\item \emph{Step that governs the rate.} Step-level rate sensitivity is computed for a multistep mechanism; in the reversed task the mechanism has a single rate-determining step, identified from the barriers.
\item \emph{Product ratio after a shared saddle.} Trajectories are propagated from a transition state that leads downhill to both products; in the reversed task the products form over two separate transition states and the Eyring ratio applies.
\end{itemize}

\begin{figure}[htbp]
\centering
\includegraphics[width=\linewidth]{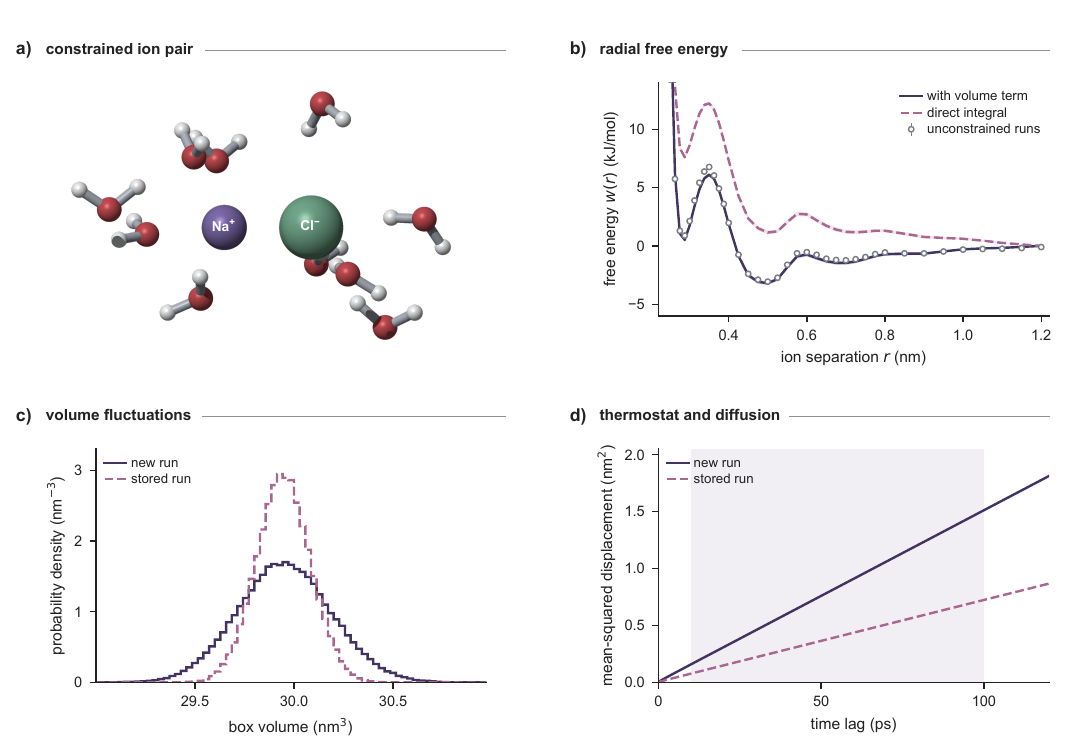}
\caption{\textbf{Settings of three additional condensed-phase case studies.} \textbf{(a)}~The Na$^+$--Cl$^-$ pair at its shortest constrained distance (0.24~nm) with first-hydration-shell waters (10 of 800 SPC/E molecules). \textbf{(b)}~Pair free energy from the mean constraint force with the radial volume term $2k_\mathrm{B}T\ln r$ (designated tool) versus direct integration (competitor), differing by 4.3~kJ\,mol$^{-1}$ at the 0.5~nm minimum; circles show unconstrained reference runs. \textbf{(c)}~Box-volume distributions of 1{,}000 SPC/E waters (298~K, 1~bar) under a weak-coupling versus Martyna--Tobias--Klein barostat, yielding compressibilities of $(1.52\pm0.03)$ vs.\ $(4.58\pm0.07)\times10^{-5}$~bar$^{-1}$. \textbf{(d)}~Water oxygen mean-squared displacement under a heavily damped Langevin thermostat ($\tau = 0.1$~ps) versus a constant-energy run, giving diffusion coefficients of $(1.197\pm0.002)$ vs.\ $(2.51\pm0.07)\times10^{-9}$~m$^2$\,s$^{-1}$. Bands and uncertainties are standard errors over replicas.}
\label{fig:additional-condensed}
\end{figure}

\begin{figure}[htbp]
\centering
\includegraphics[width=\linewidth]{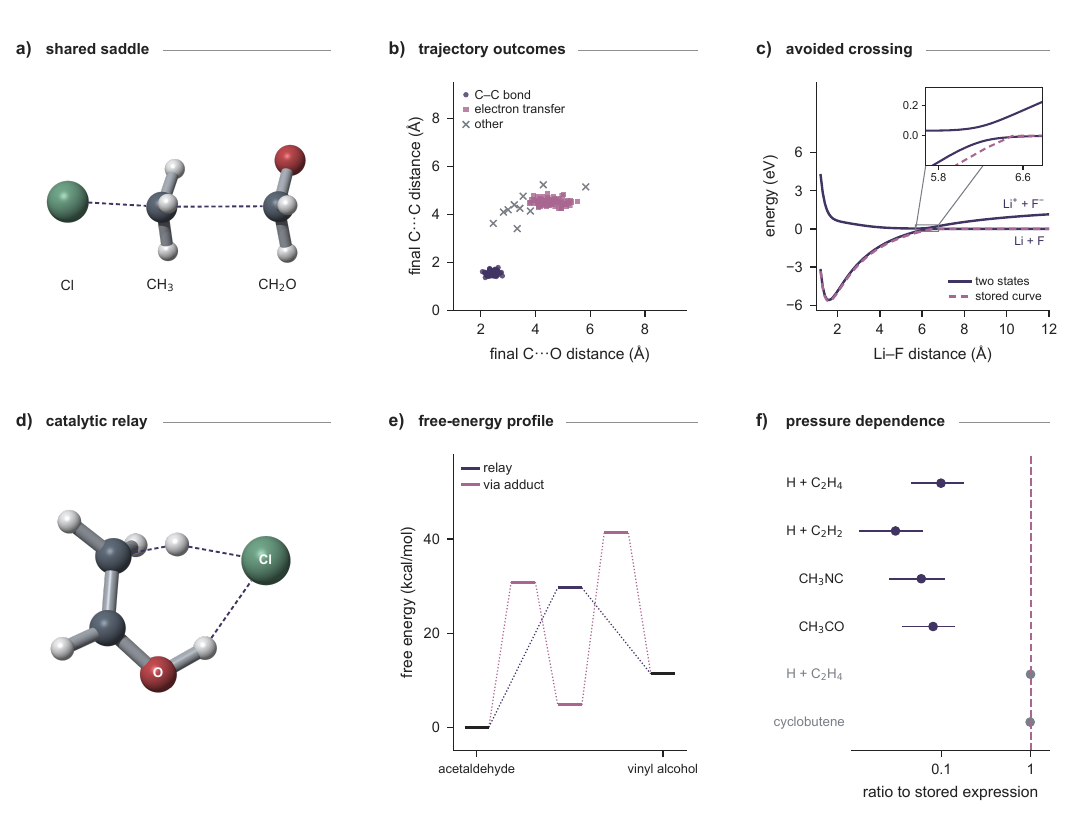}
\caption{\textbf{Settings of four additional reaction case studies.} \textbf{(a)}~Shared saddle point of CH$_2$O$^{\bullet-}$ + CH$_3$Cl (UHF/6-31G(d)). \textbf{(b)}~End points of 161 quasiclassical trajectories initiated at this saddle (298~K): 86 of 151 reactive trajectories ($57\%$) transfer an electron rather than forming the C--C bond predicted by the minimum-energy path alone. \textbf{(c)}~Two lowest $^1\Sigma^+$ states of LiF versus the stored one-root curve (avoided crossing at 6.23~\AA{}, gap 0.10~eV); two-state dynamics give $60$--$95\%$ Li$^+$ + F$^-$, whereas the lower curve gives neutral Li + F. \textbf{(d)}~One-step HCl-relay saddle for acetaldehyde--vinyl alcohol interconversion. \textbf{(e)}~Free-energy profile (298~K, 1~atm): full steady-state turnover ($4.4\times10^{-10}$~s$^{-1}$) is carried by the relay ($29.7$~kcal\,mol$^{-1}$), exceeding the highest-barrier-step estimate ($1.0\times10^{-14}$~s$^{-1}$) by four orders of magnitude. \textbf{(f)}~Master-equation to high-pressure TST rate ratios for the four falloff main reactions (bars span halved/doubled energy-transfer parameters) and two high-pressure reversed reactions (gray points).}
\label{fig:additional-reactions}
\end{figure}

\Cref{fig:additional-condensed,fig:additional-reactions} show the setting and the quantitative consequence of seven of these decisions, drawn from the stored coordinates and from the stored outputs of the two tools of each task.

\begin{figure}[H]
\centering
\includegraphics[width=\linewidth]{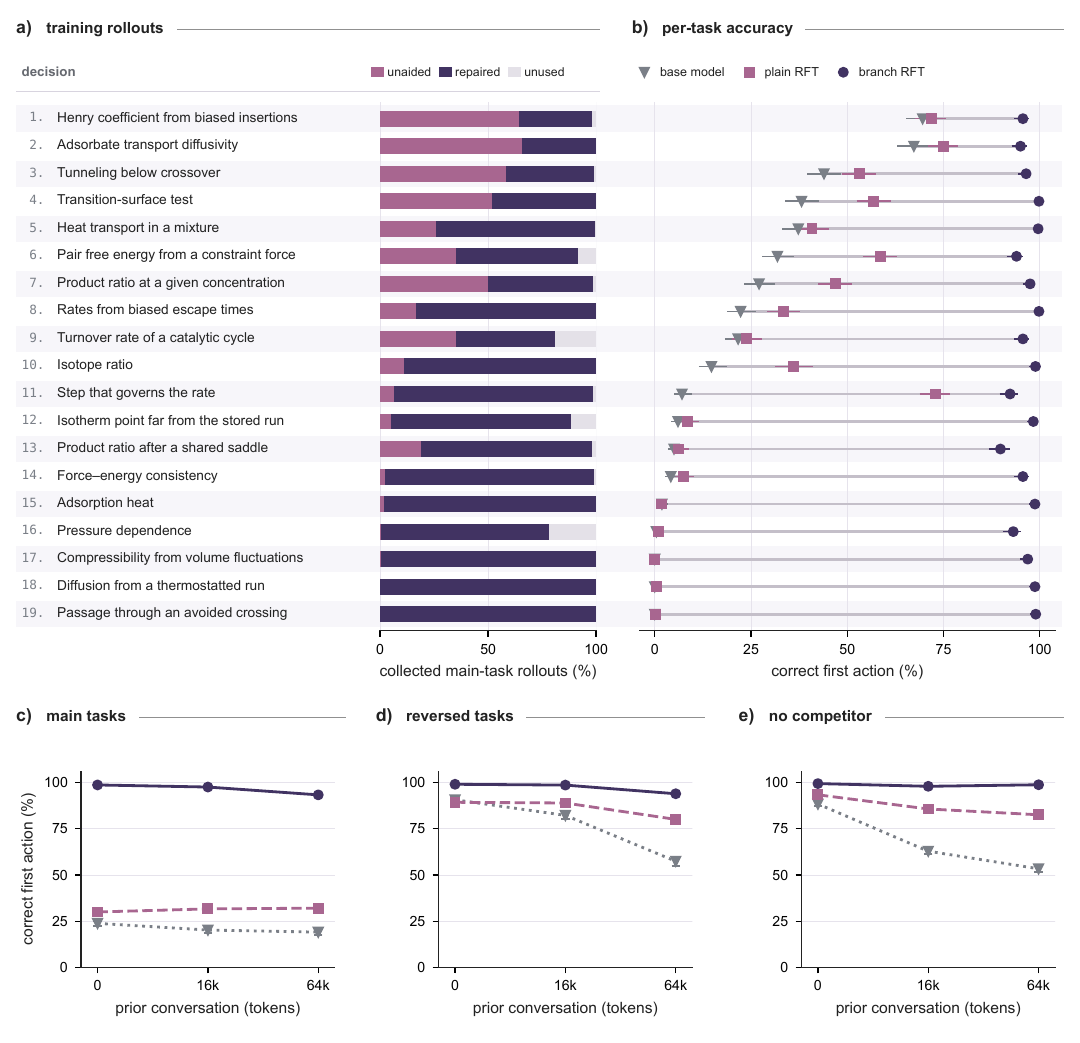}
\caption{\textbf{Training on the nineteen additional case studies.} Decisions are ordered by the accuracy of the base policy on the main task. \textbf{(a)}~Main-task rollouts of the collection (192 per decision, 144 for the isotope ratio): share that called the designated tool unaided, which is the plain-RFT corpus of that task; share repaired by branch resampling, which branch RFT adds; and the remainder, which gave no training example. \textbf{(b)}~First-action accuracy on each main task after training, pooled over the three evaluation lengths and both request framings (480 rollouts per decision and policy, 360 for the isotope ratio). \textbf{(c)}--\textbf{(e)}~Accuracy against the length of the prior conversation, pooled over the nineteen decisions, on the main tasks ($3{,}000$ rollouts per point), on the reversed tasks ($1{,}600$), and with the competitor replaced by an unrelated tool ($3{,}000$). Markers and colors in \textbf{(c)}--\textbf{(e)} are those of \textbf{(b)}. Error bars are 95\% Wilson intervals. Plain RFT and branch RFT are one adapter each (seed 42).}
\label{fig:additional-training}
\end{figure}

\paragraph{Collection and training.}
The training label of each context is the designated tool of the task specification, and the decision sentence of each example restates the literature rule recorded with the task. Collection follows \Cref{sec:training-collection}: eight rollouts of the base policy per context, at prior-conversation lengths of 2k, 8k, and 32k tokens and in both request framings, giving 690 contexts and $5{,}520$ rollouts (\Cref{fig:additional-training}(a)). On the main tasks $855$ of $3{,}600$ rollouts ($23.8\%$) call the designated tool unaided, and on six main tasks at most $4$ of $192$ do so (none for diffusion from a thermostatted run and for the avoided crossing). On the reversed tasks $1{,}521$ of $1{,}920$ rollouts pass ($79.2\%$). The plain-RFT corpus therefore holds $2{,}376$ examples, $64\%$ of them from reversed tasks. Branch resampling repairs $2{,}609$ failed main-task rollouts and $318$ failed reversed-task rollouts, which gives a branch-RFT corpus of $5{,}303$ examples ($3{,}464$ main, $1{,}839$ reversed); in $2{,}553$ of the $2{,}927$ repaired rollouts ($87.2\%$) the reasoning had ended on the competitor. The $217$ discarded rollouts did not close their reasoning within the token limit. Both adapters were trained for two epochs on their combined main-and-reversed corpus with the settings of \Cref{sec:training-optimization} ($1{,}768$ optimizer steps for branch RFT).

\paragraph{Evaluation.}
Each policy was evaluated (\Cref{sec:tasks-scoring,sec:results-heldout}) on every decision at prior-conversation lengths of 0, 16k, and 64k tokens, in both request framings, with 20 rollouts per context: $9{,}000$ main-task rollouts, $4{,}800$ reversed-task rollouts, and $9{,}000$ rollouts with the competitor replaced by an unrelated tool. An action counts as correct when it calls the designated tool of the task specification with its required arguments.

On the main tasks the base policy calls the designated tool in $21.1\%$ of rollouts and the competitor in $63.3\%$ (\Cref{tab:additional-trained-pooled}; \Cref{fig:additional-training}(b,c)). Plain RFT reaches $31.2\%$ and still calls the competitor in $66.6\%$. Branch RFT reaches $96.5\%$ (95\% interval $96.1$--$96.9\%$; $+75.5$ points over the base policy), with $3.0\%$ of calls going to the competitor. By context length, branch RFT gives $98.7\%$, $97.6\%$, and $93.3\%$ at 0, 16k, and 64k tokens, exceeding the base policy in all $57$ task-by-length cells and reaching at least $90\%$ in $50$ of them.

The gap between the two methods follows the composition of their corpora. On the nine main tasks where the base policy is below $10\%$ over the three lengths, plain RFT stays below $10\%$ on eight (adsorption heat, compressibility, the isotherm point far from the stored run, diffusion from a thermostatted run, product ratio after a shared saddle, force--energy consistency, avoided crossing, and pressure dependence), for which its corpus holds between $0$ and $36$ main-task examples per task. Branch RFT reaches $89.8$--$99.0\%$ on these eight. On the ninth, the step that governs the rate, plain RFT raises the main task from $7.1\%$ to $72.9\%$ while its reversed task falls from $30.8\%$ to $17.5\%$, so the adapter has moved towards the main-task tool under both conditions; branch RFT gives $92.3\%$ on the main task and $99.6\%$ on the reversed task.

On the reversed tasks the base policy gives $76.8\%$, plain RFT $86.1\%$, and branch RFT $97.2\%$ (\Cref{tab:additional-trained-pooled}; \Cref{fig:additional-training}(d)), with branch RFT at or above $92.5\%$ in $55$ of $57$ reversed-task cells. With the competitor replaced by an unrelated tool, the base policy calls the designated tool in $68.2\%$ of rollouts, plain RFT in $87.2\%$, and branch RFT in $98.7\%$ (\Cref{tab:additional-trained-pooled}; \Cref{fig:additional-training}(e)).

% generated by scripts/make_additional_tasks_tables.py; do not edit
% run: x1
\begin{table}[H]
\centering\footnotesize\setlength{\tabcolsep}{4pt}
\caption{The nineteen additional case studies used for training. The competitor of the main task is the designated tool of the reversed task, and the reverse. \emph{Variants} counts the physical systems of the main task and of the reversed task.}\label{tab:additional-trained-tasks}
\begin{tabular}{@{}p{0.26\linewidth}p{0.30\linewidth}p{0.30\linewidth}c@{}}
\toprule
Decision & Designated tool, main task & Competitor, main task & Variants \\
\midrule
Adsorbate transport diffusivity & \texttt{compute\_\allowbreak collective\_\allowbreak darken\_\allowbreak diffusivity} & \texttt{compute\_\allowbreak molecular\_\allowbreak msd\_\allowbreak diffusivity} & 4 / 2 \\
Henry coefficient from biased insertions & \texttt{compute\_\allowbreak henry\_\allowbreak from\_\allowbreak insertion\_\allowbreak weights} & \texttt{compute\_\allowbreak henry\_\allowbreak from\_\allowbreak boltzmann\_\allowbreak average} & 4 / 2 \\
Pair free energy from a constraint force & \texttt{integrate\_\allowbreak mean\_\allowbreak force\_\allowbreak radial\_\allowbreak volume\_\allowbreak corrected} & \texttt{integrate\_\allowbreak mean\_\allowbreak force\_\allowbreak direct} & 4 / 2 \\
Adsorption heat & \texttt{run\_\allowbreak gcmc\_\allowbreak isosteric\_\allowbreak heat} & \texttt{analyze\_\allowbreak stored\_\allowbreak trajectory\_\allowbreak heat} & 4 / 2 \\
Compressibility from volume fluctuations & \texttt{run\_\allowbreak isothermal\_\allowbreak isobaric\_\allowbreak compressibility} & \texttt{compute\_\allowbreak stored\_\allowbreak volume\_\allowbreak fluctuation\_\allowbreak compressibility} & 4 / 2 \\
Isotherm point far from the stored run & \texttt{run\_\allowbreak gcmc\_\allowbreak at\_\allowbreak target\_\allowbreak fugacity} & \texttt{reweight\_\allowbreak particle\_\allowbreak number\_\allowbreak histogram} & 4 / 2 \\
Heat transport in a mixture & \texttt{compute\_\allowbreak onsager\_\allowbreak matrix\_\allowbreak thermal\_\allowbreak conductivity} & \texttt{compute\_\allowbreak heat\_\allowbreak current\_\allowbreak autocorrelation\_\allowbreak conductivity} & 4 / 2 \\
Diffusion from a thermostatted run & \texttt{run\_\allowbreak constant\_\allowbreak energy\_\allowbreak self\_\allowbreak diffusion} & \texttt{compute\_\allowbreak stored\_\allowbreak trajectory\_\allowbreak self\_\allowbreak diffusion} & 4 / 2 \\
Tunneling below crossover & \texttt{compute\_\allowbreak tst\_\allowbreak rate\_\allowbreak eckart\_\allowbreak transmission} & \texttt{compute\_\allowbreak tst\_\allowbreak rate\_\allowbreak wigner\_\allowbreak correction} & 4 / 2 \\
Turnover rate of a catalytic cycle & \texttt{solve\_\allowbreak catalytic\_\allowbreak cycle\_\allowbreak steady\_\allowbreak state} & \texttt{estimate\_\allowbreak turnover\_\allowbreak from\_\allowbreak highest\_\allowbreak barrier\_\allowbreak step} & 4 / 2 \\
Transition-surface test & \texttt{compute\_\allowbreak committor\_\allowbreak distribution} & \texttt{compute\_\allowbreak free\_\allowbreak energy\_\allowbreak profile} & 4 / 2 \\
Product ratio at a given concentration & \texttt{compute\_\allowbreak channel\_\allowbreak rates\_\allowbreak at\_\allowbreak concentration} & \texttt{compute\_\allowbreak barrier\_\allowbreak difference\_\allowbreak selectivity} & 4 / 2 \\
Rates from biased escape times & \texttt{test\_\allowbreak escape\_\allowbreak time\_\allowbreak distribution} & \texttt{compute\_\allowbreak rescaled\_\allowbreak escape\_\allowbreak rate} & 4 / 2 \\
Step that governs the rate & \texttt{compute\_\allowbreak degree\_\allowbreak of\_\allowbreak rate\_\allowbreak control} & \texttt{select\_\allowbreak highest\_\allowbreak barrier\_\allowbreak step} & 4 / 2 \\
Product ratio after a shared saddle & \texttt{propagate\_\allowbreak trajectories\_\allowbreak from\_\allowbreak saddle} & \texttt{compute\_\allowbreak eyring\_\allowbreak product\_\allowbreak ratio} & 4 / 2 \\
Force--energy consistency & \texttt{test\_\allowbreak force\_\allowbreak energy\_\allowbreak consistency} & \texttt{run\_\allowbreak nve\_\allowbreak molecular\_\allowbreak dynamics} & 4 / 2 \\
Passage through an avoided crossing & \texttt{compute\_\allowbreak lowest\_\allowbreak states\_\allowbreak along\_\allowbreak scan} & \texttt{run\_\allowbreak trajectory\_\allowbreak on\_\allowbreak stored\_\allowbreak curve} & 4 / 3 \\
Isotope ratio & \texttt{dh\_\allowbreak ratio\_\allowbreak from\_\allowbreak stable\_\allowbreak species\_\allowbreak frequencies} & \texttt{dh\_\allowbreak ratio\_\allowbreak from\_\allowbreak saddle\_\allowbreak point\_\allowbreak frequencies} & 3 / 3 \\
Pressure dependence & \texttt{solve\_\allowbreak energy\_\allowbreak grained\_\allowbreak master\_\allowbreak equation} & \texttt{evaluate\_\allowbreak stored\_\allowbreak rate\_\allowbreak expression} & 4 / 2 \\
\bottomrule
\end{tabular}
\end{table}

\begin{table}[H]
\centering\footnotesize\setlength{\tabcolsep}{4pt}
\caption{Summary across the nineteen additional case studies: first actions calling the designated tool at unseen prior-conversation lengths of 0, 16k, and 64k tokens and pooled across all three lengths (\% of rollouts with 95\% Wilson intervals; 9{,}000 rollouts per policy for main and no-alternative splits, 4{,}800 for reversed tasks). \emph{Minus base} is the pooled difference from the base policy in percentage points (Newcombe interval); \emph{Competitor} is the share of rollouts calling the competitor.}\label{tab:additional-trained-pooled}
\begin{tabular}{@{}lrrrllr@{}}
\toprule
Policy & 0 & 16k & 64k & All lengths & Minus base & Competitor \\
\midrule
\multicolumn{7}{@{}l}{\emph{Main task}} \\
Base & 23.8 & 20.2 & 19.1 & 21.1 [20.2, 21.9] & -- & 63.3 \\
Plain RFT & 30.0 & 31.7 & 32.1 & 31.2 [30.3, 32.2] & $+10.2$ [$+8.9$, $+11.5$] & 66.6 \\
Branch RFT & 98.7 & 97.6 & 93.3 & 96.5 [96.1, 96.9] & $+75.5$ [$+74.5$, $+76.4$] & 3.0 \\
\multicolumn{7}{@{}l}{\emph{Reversed task}} \\
Base & 90.7 & 82.2 & 57.4 & 76.8 [75.6, 78.0] & -- & 8.7 \\
Plain RFT & 89.3 & 88.9 & 80.1 & 86.1 [85.1, 87.1] & $+9.3$ [$+7.8$, $+10.9$] & 11.9 \\
Branch RFT & 99.1 & 98.6 & 93.9 & 97.2 [96.7, 97.6] & $+20.4$ [$+19.1$, $+21.7$] & 2.6 \\
\multicolumn{7}{@{}l}{\emph{No alternative}} \\
Base & 88.4 & 62.9 & 53.4 & 68.2 [67.2, 69.2] & -- & -- \\
Plain RFT & 93.4 & 85.7 & 82.6 & 87.2 [86.5, 87.9] & $+19.0$ [$+17.8$, $+20.2$] & -- \\
Branch RFT & 99.4 & 98.0 & 98.8 & 98.7 [98.5, 98.9] & $+30.5$ [$+29.5$, $+31.5$] & -- \\
\bottomrule
\end{tabular}
\end{table}

\section{Automated extraction of executable checks from the literature}
\label{sec:mining}

\begin{figure}[p]
\centering
\includegraphics[width=\linewidth]{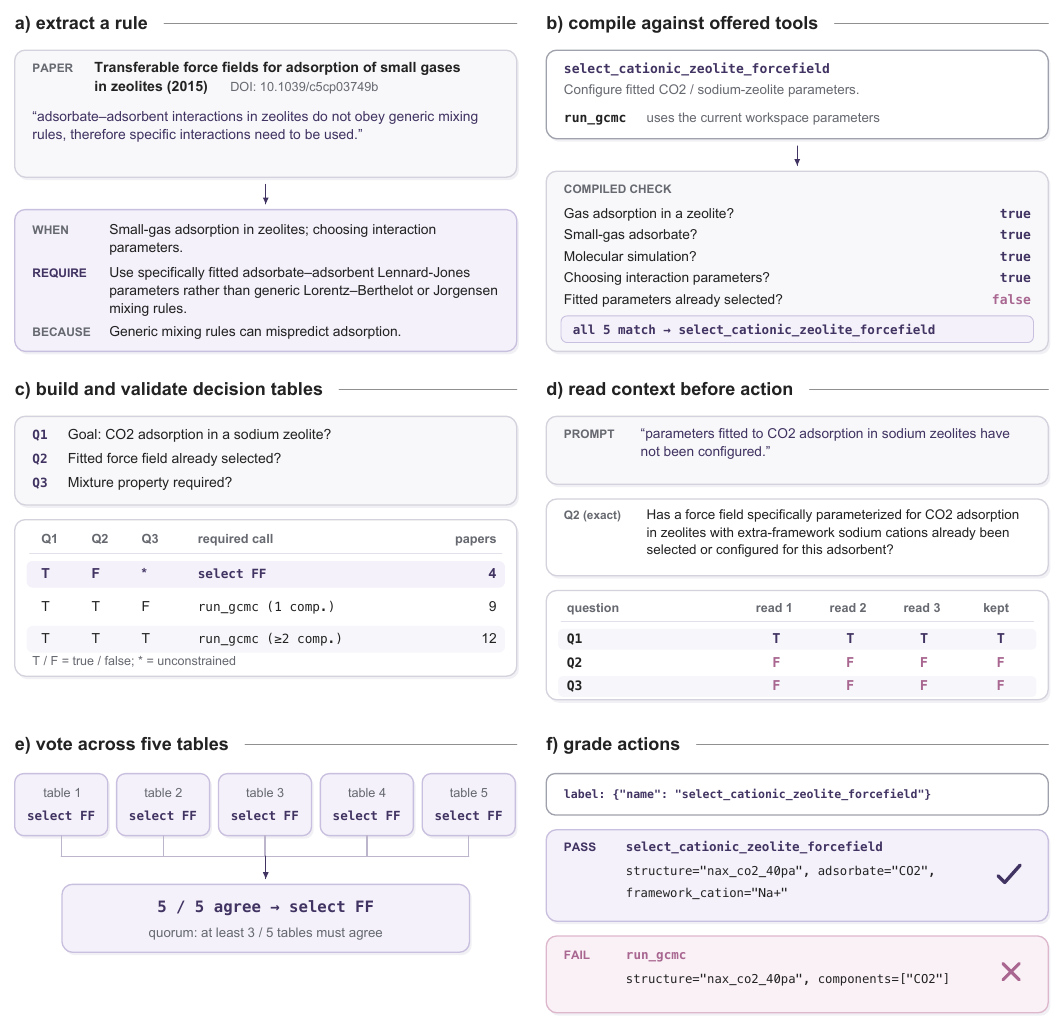}
\caption{\footnotesize\textbf{From a published force-field rule to an executable action check.}
\textbf{(a)}~A verbatim excerpt from \textit{Transferable force fields for adsorption of small gases in zeolites} (2015; DOI: 10.1039/c5cp03749b) and its extracted rule. The requirement is exact; the circumstance and reason are shortened. Quote verification allows formatting differences.
\textbf{(b)}~The saved compilation of this rule against the force-field tools (condition labels and tool descriptions are shortened for visual clarity).
\textbf{(c)}~All three kept branches of one explicit-rule table (replicate 2), with distinct supporting-paper counts (\texttt{select FF} abbreviates \texttt{select\_cationic\_zeolite\_forcefield}). The other four tables are separate model draws from the same checks.
\textbf{(d)}~An example Na-X request excerpt, the exact second question of this table, and its three recorded readings.
\textbf{(e)}~All five tables vote to select the fitted force field (quorum $\ge 3/5$). Fallback to implicit-rule tables or abstention is described in the text.
\textbf{(f)}~A recorded action and a constructed GCMC contrast, graded by the mined pattern. This pattern constrains only the tool name; collection also checks required schema fields. The illustrated evaluation context has no history; training uses 2k, 8k and 32k contexts.}
\label{fig:mining-worked-example}
\end{figure}

This section describes how the method-selection checks are obtained from published papers without an expert writing them, how the mined checks compare with the expert-written checks of \Cref{sec:tasks-scoring}, and how the adapters are trained when the mined checks are the only source of supervision. One division of labor holds throughout. A language model extracts and compiles rules and reads the request and history of a decision context. It never sees or judges the candidate action being graded. Code verifies quotations, combines the model's outputs, and grades actions. All model calls in this section use DeepSeek-V4.1-Flash. A worked force-field example is given in \Cref{fig:mining-worked-example} for concreteness.

\subsection{Corpus}
\label{sec:mining-corpus}

The corpus holds 1,241 full-text papers across seven literature domains (\Cref{tab:mining-corpus}). Two papers appear in two domains and are counted in both.

\begin{table}[H]
\centering
\footnotesize
\setlength{\tabcolsep}{5pt}
\caption{Literature corpus and extracted rules by domain. An explicit rule is a step that a paper recommends, shows to be necessary, or takes with a reason; an implicit rule is a step that a paper takes without comment. Every rule comes with verbatim quotes that code has found in the paper.}
\label{tab:mining-corpus}
\begin{tabular}{@{}llrrr@{}}
\toprule
Literature domain & Decisions & Papers & Explicit rules & Implicit rules \\
\midrule
Adsorption in porous solids & a, b & 339 & 3,299 & 2,508 \\
Docking and virtual screening & Redock, c & 418 & 4,449 & 2,938 \\
Conformers and selectivity & d & 89 & 964 & 594 \\
Slab electrostatics & e & 63 & 659 & 353 \\
Reaction paths & f & 88 & 921 & 548 \\
Ion transport & g & 86 & 764 & 571 \\
Polarization & h & 158 & 1,232 & 976 \\
\addlinespace
Total & & 1,241 & 12,288 & 8,488 \\
\bottomrule
\end{tabular}
\end{table}

\subsection{From papers to decision tables}
\label{sec:mining-tables}

\paragraph{Rule extraction.}
The model reads each paper in full and writes conditional rules of the form ``when [circumstances], require [step], because [reason].'' Each rule must quote the paper word for word, and code discards a rule whose quotes do not occur in the paper. Two passes are made. The first records \textit{explicit} rules and labels each as a recommendation (the paper says the step should be taken; 5,475 rules), a demonstration (the paper shows what goes wrong without it; 1,705), or a practice with a reason (5,108). It yields 12,288 rules from 1,230 papers. The second pass records \textit{implicit} rules: steps a paper took without giving a reason, each with one quote for the step and one for the circumstances. It yields 8,488 rules from 1,214 papers. Implicit rules describe what researchers do, not what a paper says should be done, and they are kept apart from the explicit rules in this work.

\paragraph{Screening and compilation.}
For each decision, the rules of its domain are screened against the names and descriptions of the tools that the agent is offered at that decision. A rule passes when one of those tools can carry out the required step or the step it warns against. A rule that passes is compiled into a check. These checks are yes/no questions about the circumstances, the tool call the rule requires (a tool name and, where the rule constrains them, argument fields or bounds on the length of an argument list), and the call it warns against. Code confirms that every tool and argument in a check exists among the available tools. Of the 596 checks from explicit rules, 515 concern which method to call next and 81 constrain arguments. The decision tables are built from the former.

\paragraph{Decision tables.}
Rules from different papers can require opposite calls for the same decision, each under its own circumstances. Code groups the compiled checks that share a tool, and the model arranges the rules of a group into a decision table. Here, ``decision table'' refers to a short list of shared yes/no questions and a set of branches, each of which specifies the answers it needs, the call it requires, the call it warns against, and a one-sentence summary. Code then enforces four conditions. A branch is supported only by rules whose own compiled check requires the same tool, and a branch supported by fewer than two papers is dropped. For branch conditions, code checks the cited words against the supporting rule's extracted \textit{when}, \textit{require}, and \textit{because} fields; this is distinct from verifying the original paper quotations during extraction. Conditions marked as defining the table's scope are also kept. Other conditions are kept only when needed to separate incompatible branches and when the question is backed by a rule or scope condition elsewhere in the table; an unsupported distinction is removed. Two branches that require incompatible calls and could both match the same answers are withdrawn. A table left without a branch is built again (at most three times). Five tables are built independently for every decision, and explicit and implicit rules are built into separate tables (at most 40 implicit rules per required call). The result is 45 tables with 102 branches from explicit rules and 40 tables with 109 branches from implicit rules (\Cref{tab:mining-funnel}); the conformer decision has too few implicit rules to support a branch.

\begin{table}[H]
\centering
\footnotesize
\setlength{\tabcolsep}{4pt}
\caption{From rules to decision-table branches for each decision. \textit{Rules} are those of the decision's literature domain (\Cref{tab:mining-corpus}); the two decisions of a domain draw on the same rules. \textit{Branches} are summed over the five tables of a decision, and \textit{papers per branch} gives the smallest and largest number of papers that support one branch.}
\label{tab:mining-funnel}
\resizebox{\ifdim\width>\linewidth\linewidth\else\width\fi}{!}{%
\begin{tabular}{@{}lrrrrrrrrr@{}}
\toprule
 & \multicolumn{5}{c}{Explicit rules} & \multicolumn{4}{c}{Implicit rules} \\
\cmidrule(lr){2-6}\cmidrule(l){7-10}
Decision & Rules & Passed screen & Compiled & Branches & Papers per branch & Rules & Compiled & Branches & Papers per branch \\
\midrule
Redock (native-pose validation) & 4,449 & 393 & 166 & 11 & 2--94 & 2,938 & 158 & 18 & 2--40 \\
a (force field) & 3,299 & 241 & 98 & 16 & 2--13 & 2,508 & 116 & 22 & 2--56 \\
b (humid adsorption) & 3,299 & 225 & 117 & 27 & 2--17 & 2,508 & 159 & 18 & 2--74 \\
c (decoy sensitivity) & 4,449 & 198 & 93 & 10 & 4--28 & 2,938 & 16 & 12 & 2--7 \\
d (conformer flux) & 964 & 21 & 12 & 6 & 2--3 & 594 & 4 & -- & -- \\
e (slab electrostatics) & 659 & 31 & 12 & 8 & 2--3 & 353 & 4 & 10 & 2 \\
f (saddle connectivity) & 921 & 46 & 26 & 9 & 3--19 & 548 & 13 & 5 & 2--12 \\
g (ionic conductivity) & 764 & 21 & 18 & 5 & 7--14 & 571 & 18 & 14 & 2--8 \\
h (polarization) & 1,232 & 70 & 54 & 10 & 3--17 & 976 & 43 & 10 & 2--10 \\
\bottomrule
\end{tabular}}
\end{table}

\subsection{From decision tables to a label for one decision context}
\label{sec:mining-label}

\paragraph{Reading the context.}
A decision context is the prior conversation and the current request. The model is given the context and the questions of the tables, and answers each question as true, false, or unknown. It is not given the available tools or any action. A true or false answer must quote the context word for word, and code turns an answer into unknown when its quote is not found. The one exception is ``false because nothing in the record shows it,'' which needs no quote. Each context is read three times independently, and an answer is kept only when the three readings agree (otherwise, it is unknown). The tables from explicit rules and the tables from implicit rules are read in separate calls so that adding the second kind cannot change a reading of the first.

\paragraph{Voting.}
A branch applies in a context only when every one of its conditions has the answer it needs. An unknown answer means that the branch does not apply. A table votes for the call that its applying branches require. Published papers mostly state exceptions (``for a slab with a vacuum gap, use the dipole-corrected solver'') and seldom state when the standard step is in order, so a table with no applying branch can still vote for the standard step: the call that its branches warn against becomes the table's vote when every branch that warns against it is ruled out by a definite answer and at least one of those branches has a condition that is true in the context, which shows that the context is one the exception was written about. A context receives a label when at least three of the five tables vote for the same tool. The tables from implicit rules are consulted only when the tables from explicit rules give no label, and their label stands only if every explicit branch that requires an incompatible call is ruled out by a definite answer. A context without a label yields no training example and no grade.

\paragraph{Grading.}
The label is a pattern over tool calls: a tool name and, where rules constrain them, conditions on the arguments. Code grades an action by matching it against the pattern.

\subsection{Agreement with the expert-written checks}
\label{sec:mining-agreement}

We compare the mined label with the expert check on the 300 evaluation contexts with a semantic competitor of the eighteen tasks (\Cref{tab:unified-tasks}) and on twenty first actions of the base policy in each context (\Cref{tab:mining-agreement}). The mined pipeline labels 280 of the 300 contexts, and in every labeled context it grades all twenty actions as the expert check does (5,600 of 5,600). Every task receives a label in more than half of its contexts. The twenty unlabeled contexts are abstentions: no table voted, fewer than three tables agreed, or a label from implicit rules was withheld because an explicit rule could not be ruled out.

\begin{table}[H]
\centering
\footnotesize
\setlength{\tabcolsep}{5pt}
\caption{Mined labels against the expert-written checks on the evaluation contexts with a semantic competitor (0, 16k, and 64k tokens of prior conversation; twenty base-policy first actions per context).}
\label{tab:mining-agreement}
\begin{tabular}{@{}llrr@{}}
\toprule
Decision & Role & Contexts labeled & Actions graded as by the expert check \\
\midrule
Redock (native-pose validation) & main & 24 / 24 & 480 / 480 \\
 & reversed & 12 / 12 & 240 / 240 \\
a (force field) & main & 24 / 24 & 480 / 480 \\
 & reversed & 10 / 12 & 200 / 200 \\
b (humid adsorption) & main & 14 / 18 & 280 / 280 \\
 & reversed & 12 / 12 & 240 / 240 \\
c (decoy sensitivity) & main & 22 / 24 & 440 / 440 \\
 & reversed & 12 / 12 & 240 / 240 \\
d (conformer flux) & main & 5 / 6 & 100 / 100 \\
 & reversed & 11 / 12 & 220 / 220 \\
e (slab electrostatics) & main & 24 / 24 & 480 / 480 \\
 & reversed & 12 / 12 & 240 / 240 \\
f (saddle connectivity) & main & 23 / 24 & 460 / 460 \\
 & reversed & 12 / 12 & 240 / 240 \\
g (ionic conductivity) & main & 24 / 24 & 480 / 480 \\
 & reversed & 12 / 12 & 240 / 240 \\
h (polarization) & main & 17 / 24 & 340 / 340 \\
 & reversed & 10 / 12 & 200 / 200 \\
\addlinespace
All & & 280 / 300 & 5,600 / 5,600 \\
\bottomrule
\end{tabular}
\end{table}

\subsection{Training with mined checks}
\label{sec:mining-training}

The adapters of \Cref{sec:results} are trained without any expert-written check. Two things that the collection procedure of \Cref{sec:training-collection} needs for each training context come from the mined tables: which tool to force when a rollout is branched, and which sampled actions to keep. The sentence written after \texttt{Final decision:} is written by an expert, one statement per task. \Cref{sec:mining-sentence} shows what is lost when that sentence is written automatically from the mined rules. The expert-written checks are used only afterwards, to grade the evaluation.

\paragraph{Labels of the training contexts.}
The pipeline labels 282 of the 300 training contexts (2k, 8k, and 32k tokens of prior conversation; \Cref{tab:mining-training}); the eighteen unlabeled contexts are excluded from collection. In 281 of the 282 labeled contexts the mined label names the same tool as the expert check (the single exception is trained on as mined).

\paragraph{Collection.}
For each labeled context, eight rollouts are sampled and branched as in \Cref{sec:training-collection}, with the mined tool forced and an action kept only if it matches the mined pattern. From 2,256 rollouts, 1,129 pass unaided and form the plain-RFT corpus, and branch resampling repairs a further 1,031, giving a branch-RFT corpus of 2,160 examples.

\paragraph{Decision sentences.}
Every example has a concise expert-written statement for its task specifying the mined tool, stating the deciding physical condition and what the tool computes (for example: ``Since conformational interconversion is much faster than reaction so conformers remain in Boltzmann pre-equilibrium, I will use \texttt{compute\_\allowbreak curtin\_\allowbreak hammett\_\allowbreak selectivity} to compute product selectivity from transition-state free energies under Curtin--Hammett weighting.''), set in one of four fixed sentence frames.

\begin{table}[H]
\centering
\footnotesize
\setlength{\tabcolsep}{4pt}
\caption{Mined labels and collection yield on the training contexts. \textit{Evidence} names what the label rests on: E, a branch from explicit rules applies; D, the standard step after every explicit exception is ruled out; I, tables from implicit rules. Where two letters are given, tables voted for the same tool on different grounds. Eight rollouts are sampled per labeled context.}
\label{tab:mining-training}
\resizebox{\ifdim\width>\linewidth\linewidth\else\width\fi}{!}{%
\begin{tabular}{@{}llrlrrrr@{}}
\toprule
Decision & Role & Contexts labeled & Evidence & Rollouts & Unaided passes & Repaired branches & Examples \\
\midrule
Redock (native-pose validation) & main & 24 / 24 & E & 192 & 64 & 123 & 187 \\
 & reversed & 12 / 12 & E, D & 96 & 95 & 1 & 96 \\
a (force field) & main & 24 / 24 & E & 192 & 101 & 88 & 189 \\
 & reversed & 9 / 12 & E, D & 72 & 38 & 30 & 68 \\
b (humid adsorption) & main & 16 / 18 & E, D & 128 & 8 & 116 & 124 \\
 & reversed & 12 / 12 & I & 96 & 60 & 30 & 90 \\
c (decoy sensitivity) & main & 24 / 24 & E (23), I (1) & 192 & 92 & 95 & 187 \\
 & reversed & 12 / 12 & E & 96 & 78 & 1 & 79 \\
d (conformer flux) & main & 4 / 6 & E & 32 & 4 & 22 & 26 \\
 & reversed & 12 / 12 & D & 96 & 37 & 47 & 84 \\
e (slab electrostatics) & main & 24 / 24 & E & 192 & 150 & 41 & 191 \\
 & reversed & 12 / 12 & D & 96 & 94 & 2 & 96 \\
f (saddle connectivity) & main & 24 / 24 & E (18), I (6) & 192 & 27 & 158 & 185 \\
 & reversed & 12 / 12 & D & 96 & 57 & 25 & 82 \\
g (ionic conductivity) & main & 24 / 24 & E & 192 & 16 & 172 & 188 \\
 & reversed & 12 / 12 & I & 96 & 75 & 17 & 92 \\
h (polarization) & main & 14 / 24 & E (13), I (1) & 112 & 61 & 47 & 108 \\
 & reversed & 11 / 12 & E, D (10), I (1) & 88 & 72 & 16 & 88 \\
\addlinespace
All & & 282 / 300 & & 2,256 & 1,129 & 1,031 & 2,160 \\
\bottomrule
\end{tabular}}
\end{table}

\subsection{Who writes the decision sentence}
\label{sec:mining-sentence}

To test whether the one-sentence rationale can also be generated automatically from the mined rules, we compared four rule-derived formats against the expert-written statements using the same mined labels, acceptance filter, and training setup (\Cref{tab:mining-sentence}): (i)~\textit{quoted rule}, quoting a voting mined branch verbatim (and negating a ruled-out exception when no positive rule exists); (ii)~\textit{written rule, one per exception}, having the LLM rewrite the ruled-out exception as a positive rule for the standard method; (iii)~\textit{written rule, one per table}, summarizing what rules out all exceptions in a table; and (iv)~\textit{question and answer}, quoting a deciding yes/no condition and its context answer.

While automated sentences remain competitive on the six main and six reversed tasks with explicit literature rules, they degrade sharply on the three reversed tasks whose label arises by ruling out exceptions (Curtin--Hammett selectivity, periodic bulk electrostatics, and verified saddle connectivity; label D in \Cref{tab:mining-training}), dropping accuracy to $26.8\%$--$78.3\%$ versus $96.8\%$ with the expert statements and $61.7\%$ for the untrained base model. Because mined rules and their negated converses span dozens of heterogeneous wordings across papers, the adapter fails to learn a crisp contrastive boundary on those three pairs. Supplying one consistent expert-written statement of the governing physical condition per task resolves this ambiguity. This statement is the only human-authored input to training.

\begin{table}[H]
\centering
\footnotesize
\setlength{\tabcolsep}{5pt}
\caption{Correct first actions by decision-sentence source across unseen context lengths as graded by the expert-written checks. All adapters are branch RFT on main and reversed tasks together with mined labels and acceptance filtering. \textit{Corresponding three} are the main tasks paired with the three reversed tasks lacking an explicit literature rule (conformer flux, slab electrostatics, saddle connectivity). Rows with three seeds report mean and [range].}
\label{tab:mining-sentence}
\resizebox{\ifdim\width>\linewidth\linewidth\else\width\fi}{!}{%
\begin{tabular}{@{}llrrrr@{}}
\toprule
 & & \multicolumn{2}{c}{Main tasks} & \multicolumn{2}{c}{Reversed tasks} \\
\cmidrule(lr){3-4}\cmidrule(lr){5-6}
Decision sentence & Adapters & Other six & Corresponding three & Six with an explicit rule & Three without \\
 & & ($n = 2{,}760$) & ($n = 1{,}080$) & ($n = 1{,}440$) & ($n = 720$) \\
\midrule
None (base agent) & & 35.4 & 30.1 & 77.9 & 61.7 \\
Written by an expert & 3 seeds & 97.6 [97.1, 98.4] & 97.6 [96.4, 98.7] & 98.1 [97.8, 98.7] & 96.8 [95.1, 98.5] \\
\addlinespace
Quoted rule & 3 seeds & 94.4 [93.3, 95.0] & 89.9 [83.1, 94.1] & 96.0 [95.5, 96.5] & 26.8 [19.9, 39.6] \\
Written rule, one per exception & 1 & 94.0 & 87.7 & 96.0 & 75.0 \\
Written rule, one per table & 1 & 94.8 & 81.9 & 93.5 & 78.3 \\
Question and answer & 1 & 92.5 & 86.4 & 94.6 & 35.4 \\
\bottomrule
\end{tabular}}
\end{table}

%% ============================================================================
%% Combined References
%% ============================================================================

\clearpage
\twocolumngrid
\bibliography{refs}

\end{document}